\documentclass[]{oppo}
\usepackage[toc,page,header]{appendix}% \usepackage{minitoc}
\usepackage{amsfonts}       % blackboard math symbols
\usepackage{amsmath}
\usepackage{amssymb}
\usepackage{amsthm}
\usepackage{array}
\usepackage{balance}
\usepackage{booktabs}       % professional-quality tables
\usepackage{colortbl}
\usepackage{enumitem}
\usepackage[T1]{fontenc}    % use 8-bit T1 fonts
\usepackage{graphicx}
\usepackage{hyperref}       % hyperlinks
\usepackage{inconsolata}
\usepackage[utf8]{inputenc} % allow utf-8 input
\usepackage{latexsym}
\usepackage{listings}
\usepackage{longtable}
\usepackage{mathrsfs}
\usepackage{mathtools}
\usepackage{microtype}      % microtypography
\usepackage{MnSymbol}
\usepackage{multicol}
\usepackage{multirow}
\usepackage{natbib}
\usepackage{nicefrac}       % compact symbols for 1/2, etc.
\usepackage{pifont}
\usepackage{pdflscape}
\usepackage{setspace}
\usepackage{stackengine}
\usepackage{subcaption}
\usepackage{url}            % simple URL typesetting
\usepackage{xcolor}
\usepackage{xspace}
\usepackage{fvextra}

\AtBeginDocument{%
  \providecommand\BibTeX{{%
    \normalfont B\kern-0.5em{\scshape i\kern-0.25em b}\kern-0.8em\TeX}}}

\makeatletter
\DeclareRobustCommand\onedot{\futurelet\@let@token\@onedot}
\def\@onedot{\ifx\@let@token.\else.\null\fi}

\newcommand{\owo}[1]{\textsc{OAgents}}

\definecolor{lightgreen}{RGB}{144, 238, 144} 
\definecolor{lightred}{RGB}{255, 105, 97}

\usepackage{tabularx}  
\usepackage{ragged2e}

\usepackage{tcolorbox}
\definecolor{ogray}{RGB}{225, 225, 225}
\definecolor{ogreen}{RGB}{34, 139, 34}

\newtcolorbox{promptbox}[2][Prompt]{
  colback=black!5!white,
  arc=5pt, 
  boxrule=0.5pt,
  fonttitle=\bfseries,
  title=#1, 
  before upper={\small}, fontupper=\fontfamily{ptm}\selectfont,
  colframe=#2, 
  breakable,
}

\usepackage{CJKutf8}
\usepackage{tikz}\usepackage{tcolorbox}% Shared trajectory figure typography and bilingual task strip.
\definecolor{TraceFrame}{HTML}{A4B6C9}
\definecolor{TraceHeader}{HTML}{EEF3F9}
\definecolor{TraceInk}{HTML}{20344E}
\definecolor{TraceGuide}{HTML}{C4D1E3}
\definecolor{TraceClick}{HTML}{9F2458}
\definecolor{TraceClickBackground}{HTML}{F9E9F0}
\newcommand{\colorguitracezh}[1]{\begin{CJK*}{UTF8}{gbsn}#1\end{CJK*}}
\newtcolorbox{colorguitracebox}[1]{%
 colback=white,colframe=ogreen,colbacktitle=ogreen,coltitle=white,
 fonttitle=\bfseries,title={Task\quad\colorguitracezh{#1}},
 boxrule=.5pt,arc=5pt,boxsep=0pt,left=5pt,right=5pt,top=4pt,bottom=5pt,
 toptitle=4pt,bottomtitle=4pt,before skip=0pt,after skip=0pt}
\newcommand{\dtraceclick}[6]{%
 \path[fill=white] (#1,#2) rectangle (#3,#4);%
 \ifnum#6=1\relax \draw[TraceGuide,line width=.32pt] (#1,#5) -- (#3,#5);% 
 \fi
 \node[anchor=west,rounded corners=2pt,inner xsep=2pt,inner ysep=.7pt,font=\sffamily\fontsize{5.5}{6.3}\selectfont,text=TraceClick,fill=TraceClickBackground] at (#1,#5) {Click};% 
}
\newcommand{\dtraceplate}[2][]{%
 \begin{tikzpicture}[baseline=(dtraceimage.south)]
 \node[anchor=south west,inner sep=0pt,outer sep=0pt] (dtraceimage) at (0,0) {\includegraphics[#1]{imgs/evaluation_traces/d1-trace-#2.jpg}};
 \begin{scope}[overlay,x={(dtraceimage.south east)},y={(dtraceimage.north west)}]
 \csname dtraceoverlay@#2\endcsname
 \end{scope}\end{tikzpicture}%
}
\expandafter\def\csname dtraceoverlay@early-stop\endcsname{%
 \dtraceclick{0.10130}{0.97699}{0.13296}{0.99343}{0.98521}{1}%
 \dtraceclick{0.26611}{0.97699}{0.30361}{0.99343}{0.98521}{1}%
 \dtraceclick{0.43093}{0.97699}{0.46259}{0.99343}{0.98521}{1}%
 \dtraceclick{0.76056}{0.97699}{0.79222}{0.99343}{0.98521}{1}%
 \dtraceclick{0.92537}{0.97699}{0.95704}{0.99343}{0.98521}{0}%
 \dtraceclick{0.43093}{0.64366}{0.46259}{0.66009}{0.65188}{1}%
 \dtraceclick{0.76056}{0.64366}{0.79222}{0.66009}{0.65188}{1}%
 \dtraceclick{0.92537}{0.64366}{0.95704}{0.66009}{0.65188}{0}%
 \dtraceclick{0.18370}{0.31033}{0.21537}{0.32676}{0.31854}{1}%
 \dtraceclick{0.34852}{0.31033}{0.38019}{0.32676}{0.31854}{1}%
 \dtraceclick{0.67815}{0.31033}{0.70981}{0.32676}{0.31854}{1}%
}
\expandafter\def\csname dtraceoverlay@late-stop\endcsname{%
 \dtraceclick{0.11778}{0.97699}{0.14944}{0.99343}{0.98521}{1}%
 \dtraceclick{0.51333}{0.97699}{0.54500}{0.99343}{0.98521}{1}%
 \dtraceclick{0.90889}{0.97699}{0.94056}{0.99343}{0.98521}{0}%
 \dtraceclick{0.11778}{0.64366}{0.14944}{0.66009}{0.65188}{1}%
 \dtraceclick{0.31556}{0.64366}{0.34722}{0.66009}{0.65188}{1}%
 \dtraceclick{0.51333}{0.64366}{0.54500}{0.66009}{0.65188}{1}%
 \dtraceclick{0.71111}{0.64366}{0.74278}{0.66009}{0.65188}{1}%
 \dtraceclick{0.90889}{0.64366}{0.94056}{0.66009}{0.65188}{0}%
 \dtraceclick{0.11778}{0.31033}{0.14944}{0.32676}{0.31854}{1}%
 \dtraceclick{0.31556}{0.31033}{0.34722}{0.32676}{0.31854}{1}%
 \dtraceclick{0.51333}{0.31033}{0.54500}{0.32676}{0.31854}{1}%
 \dtraceclick{0.71111}{0.31033}{0.74278}{0.32676}{0.31854}{1}%
 \dtraceclick{0.90889}{0.31033}{0.94056}{0.32676}{0.31854}{0}%
 \fill[TraceInk] (0.985,0.14763) circle[radius=1.25pt];%
 \fill[TraceInk] (0.999,0.14763) circle[radius=1.25pt];%
 \fill[TraceInk] (1.013,0.14763) circle[radius=1.25pt];%
}
\expandafter\def\csname dtraceoverlay@loop\endcsname{%
 \dtraceclick{0.11778}{0.96749}{0.14944}{0.99071}{0.97910}{1}%
 \dtraceclick{0.31556}{0.96749}{0.34722}{0.99071}{0.97910}{1}%
 \dtraceclick{0.51333}{0.96749}{0.54500}{0.99071}{0.97910}{1}%
 \dtraceclick{0.71111}{0.96749}{0.74278}{0.99071}{0.97910}{1}%
 \dtraceclick{0.90889}{0.96749}{0.94056}{0.99071}{0.97910}{0}%
 \dtraceclick{0.11778}{0.46749}{0.14944}{0.49071}{0.47910}{1}%
 \dtraceclick{0.31556}{0.46749}{0.34722}{0.49071}{0.47910}{1}%
 \dtraceclick{0.51333}{0.46749}{0.54500}{0.49071}{0.47910}{1}%
 \dtraceclick{0.71111}{0.46749}{0.74278}{0.49071}{0.47910}{1}%
 \dtraceclick{0.90889}{0.46749}{0.94056}{0.49071}{0.47910}{0}%
}
\expandafter\def\csname dtraceoverlay@missing-user\endcsname{%
 \dtraceclick{0.11778}{0.96749}{0.14944}{0.99071}{0.97910}{1}%
 \dtraceclick{0.31556}{0.96749}{0.35306}{0.99071}{0.97910}{1}%
 \dtraceclick{0.51333}{0.96749}{0.54500}{0.99071}{0.97910}{1}%
 \dtraceclick{0.71111}{0.96749}{0.74278}{0.99071}{0.97910}{1}%
 \dtraceclick{0.90889}{0.96749}{0.94056}{0.99071}{0.97910}{0}%
 \dtraceclick{0.21667}{0.46749}{0.24833}{0.49071}{0.47910}{1}%
 \dtraceclick{0.41444}{0.46749}{0.44611}{0.49071}{0.47910}{1}%
 \dtraceclick{0.61222}{0.46749}{0.64389}{0.49071}{0.47910}{1}%
 \dtraceclick{0.81000}{0.46749}{0.84167}{0.49071}{0.47910}{0}%
}
\expandafter\def\csname dtraceoverlay@wrong-answer\endcsname{%
 \dtraceclick{0.10130}{0.96749}{0.13296}{0.99071}{0.97910}{1}%
 \dtraceclick{0.43093}{0.96749}{0.46259}{0.99071}{0.97910}{1}%
 \dtraceclick{0.59574}{0.96749}{0.62741}{0.99071}{0.97910}{1}%
 \dtraceclick{0.76056}{0.96749}{0.79222}{0.99071}{0.97910}{1}%
 \dtraceclick{0.92537}{0.96749}{0.96287}{0.99071}{0.97910}{0}%
 \dtraceclick{0.18370}{0.46749}{0.22120}{0.49071}{0.47910}{1}%
 \dtraceclick{0.34852}{0.46749}{0.38019}{0.49071}{0.47910}{1}%
 \dtraceclick{0.51333}{0.46749}{0.54500}{0.49071}{0.47910}{1}%
 \dtraceclick{0.67815}{0.46749}{0.70981}{0.49071}{0.47910}{1}%
}
\definecolor{CaseTap}{HTML}{AC1651}
\definecolor{CaseSwipe}{HTML}{166387}
\definecolor{CaseType}{HTML}{725198}
\definecolor{CaseDone}{HTML}{1E7257}
\newcommand{\caseactionbadge}[4]{%
  \node[anchor=east,rounded corners=2pt,inner xsep=2.5pt,inner ysep=1pt,
        font=\sffamily\bfseries\fontsize{6}{7}\selectfont,
        text=#3,fill=#3!7!white,draw=#3!45!white,line width=.3pt] at (#1,#2) {\ifstrequal{#4}{Tap}{Click}{#4}};%
}
\newcommand{\caseactiontap}[3]{%
  \draw[white,line width=2.1pt] (#1,#2) circle[radius=3.15pt];%
  \draw[CaseTap,line width=1pt,#3] (#1,#2) circle[radius=3.15pt];%
  \fill[CaseTap] (#1,#2) circle[radius=.82pt];%
}
\newcommand{\caseactiontype}[3]{%
  \draw[white,line width=2pt,rounded corners=1pt]
    ([xshift=-3.4pt,yshift=-2.35pt]#1,#2) rectangle ([xshift=3.4pt,yshift=2.35pt]#1,#2);%
  \draw[CaseType,line width=.95pt,rounded corners=1pt,#3]
    ([xshift=-3.4pt,yshift=-2.35pt]#1,#2) rectangle ([xshift=3.4pt,yshift=2.35pt]#1,#2);%
  \draw[CaseType,line width=.65pt] ([yshift=-1.15pt]#1,#2) -- ([yshift=1.15pt]#1,#2);%
}
\newcommand{\caseactionswipe}[4]{%
  \draw[white,line width=3pt,line cap=round,->,>=stealth] (#1,#2) -- (#3,#4);%
  \draw[CaseSwipe,line width=1.45pt,line cap=round,->,>=stealth] (#1,#2) -- (#3,#4);%
  \filldraw[fill=white,draw=CaseSwipe,line width=.8pt] (#1,#2) circle[radius=1.55pt];%
}
\newcommand{\caseactionpanel}[2][]{%
  \begin{tikzpicture}[baseline=(caseimage.south)]
    \node[inner sep=0pt,outer sep=0pt,anchor=south west] (caseimage) at (0,0)
      {\includegraphics[#1]{imgs/mock_app/#2.png}};
    \begin{scope}[overlay,x={(caseimage.south east)},y={(caseimage.north west)}]
      \csname caseactions@#2\endcsname
    \end{scope}
  \end{tikzpicture}%
}

\expandafter\def\csname caseactions@didi_026-01\endcsname{%
  \caseactionbadge{0.20820}{0.97635}{CaseTap}{Tap}%
  \caseactiontap{0.09293}{0.59047}{solid}%
  \caseactiontap{0.09620}{0.12757}{densely dashed}%
  \caseactionbadge{0.36276}{0.97635}{CaseTap}{Tap}%
  \caseactiontap{0.26603}{0.69749}{solid}%
  \caseactiontap{0.29798}{0.28597}{densely dashed}%
  \caseactionbadge{0.51732}{0.97635}{CaseTap}{Tap}%
  \caseactiontap{0.45709}{0.67370}{solid}%
  \caseactionbadge{0.67188}{0.97635}{CaseTap}{Tap}%
  \caseactiontap{0.61374}{0.67222}{solid}%
  \caseactiontap{0.61024}{0.19875}{densely dashed}%
  \caseactionbadge{0.82643}{0.97635}{CaseTap}{Tap}%
  \caseactiontap{0.73297}{0.51002}{solid}%
  \caseactiontap{0.73080}{0.03734}{densely dashed}%
  \caseactionbadge{0.98099}{0.97635}{CaseTap}{Tap}%
  \caseactiontap{0.86094}{0.89387}{solid}%
  \caseactiontap{0.86143}{0.42933}{densely dashed}%
}

\expandafter\def\csname caseactions@didi_026-02\endcsname{%
  \caseactionbadge{0.20820}{0.97635}{CaseTap}{Tap}%
  \caseactiontap{0.17771}{0.84723}{solid}%
  \caseactiontap{0.17806}{0.37820}{densely dashed}%
  \caseactionbadge{0.36276}{0.97635}{CaseTap}{Tap}%
  \caseactiontap{0.25600}{0.79447}{solid}%
  \caseactiontap{0.25705}{0.33509}{densely dashed}%
  \caseactionbadge{0.51732}{0.97635}{CaseTap}{Tap}%
  \caseactiontap{0.43960}{0.67203}{solid}%
  \caseactionbadge{0.67188}{0.97635}{CaseTap}{Tap}%
  \caseactiontap{0.59660}{0.79521}{solid}%
  \caseactiontap{0.60269}{0.33710}{densely dashed}%
  \caseactionbadge{0.82643}{0.97635}{CaseType}{Type}%
  \caseactiontype{0.75128}{0.86842}{solid}%
  \caseactiontype{0.73710}{0.40126}{densely dashed}%
}

\expandafter\def\csname caseactions@didi_026-03\endcsname{%
  \caseactionbadge{0.23911}{0.97635}{CaseTap}{Tap}%
  \caseactiontap{0.14862}{0.70362}{solid}%
  \caseactiontap{0.15888}{0.12656}{densely dashed}%
  \caseactionbadge{0.42458}{0.97635}{CaseTap}{Tap}%
  \caseactiontap{0.30307}{0.73056}{solid}%
  \caseactiontap{0.30090}{0.27694}{densely dashed}%
  \caseactionbadge{0.61005}{0.97635}{CaseTap}{Tap}%
  \caseactiontap{0.53402}{0.66739}{solid}%
  \caseactiontap{0.52793}{0.21779}{densely dashed}%
  \caseactionbadge{0.79552}{0.97635}{CaseTap}{Tap}%
  \caseactiontap{0.67541}{0.74449}{solid}%
  \caseactiontap{0.67688}{0.27093}{densely dashed}%
  \caseactionbadge{0.98099}{0.97635}{CaseTap}{Tap}%
  \caseactiontap{0.95218}{0.74263}{solid}%
  \caseactiontap{0.94924}{0.27193}{densely dashed}%
}

\expandafter\def\csname caseactions@tencent-video_027-01\endcsname{%
  \caseactionbadge{0.20820}{0.97635}{CaseTap}{Tap}%
  \caseactiontap{0.15005}{0.86945}{solid}%
  \caseactiontap{0.15557}{0.40539}{densely dashed}%
  \caseactionbadge{0.36276}{0.97635}{CaseTap}{Tap}%
  \caseactiontap{0.27348}{0.73044}{solid}%
  \caseactiontap{0.27369}{0.26382}{densely dashed}%
  \caseactionbadge{0.51732}{0.97635}{CaseTap}{Tap}%
  \caseactiontap{0.46722}{0.87209}{solid}%
  \caseactiontap{0.46404}{0.40438}{densely dashed}%
  \caseactionbadge{0.67188}{0.97635}{CaseTap}{Tap}%
  \caseactiontap{0.60331}{0.81890}{solid}%
  \caseactiontap{0.56363}{0.29031}{densely dashed}%
  \caseactionbadge{0.82643}{0.97635}{CaseTap}{Tap}%
  \caseactiontap{0.77491}{0.51430}{solid}%
  \caseactiontap{0.76165}{0.05402}{densely dashed}%
  \caseactionbadge{0.98099}{0.97635}{CaseTap}{Tap}%
  \caseactiontap{0.89230}{0.69140}{solid}%
  \caseactiontap{0.89256}{0.19355}{densely dashed}%
}

\expandafter\def\csname caseactions@tencent-video_027-02\endcsname{%
  \caseactionbadge{0.20820}{0.97635}{CaseTap}{Tap}%
  \caseactiontap{0.09975}{0.73402}{solid}%
  \caseactiontap{0.09804}{0.35345}{densely dashed}%
  \caseactionbadge{0.36276}{0.97635}{CaseTap}{Tap}%
  \caseactiontap{0.28378}{0.51637}{solid}%
  \caseactiontap{0.29734}{0.05402}{densely dashed}%
  \caseactionbadge{0.51732}{0.97635}{CaseTap}{Tap}%
  \caseactiontap{0.42638}{0.68574}{solid}%
  \caseactiontap{0.42889}{0.16198}{densely dashed}%
  \caseactionbadge{0.67188}{0.97635}{CaseTap}{Tap}%
  \caseactiontap{0.56531}{0.68027}{solid}%
  \caseactiontap{0.56427}{0.22716}{densely dashed}%
  \caseactionbadge{0.82643}{0.97635}{CaseTap}{Tap}%
  \caseactiontap{0.73703}{0.67801}{solid}%
  \caseactiontap{0.73800}{0.19457}{densely dashed}%
  \caseactionbadge{0.98099}{0.97635}{CaseDone}{Done}%
}

\expandafter\def\csname caseactions@weibo_004-01\endcsname{%
  \caseactionbadge{0.20820}{0.97635}{CaseTap}{Tap}%
  \caseactiontap{0.14462}{0.50229}{solid}%
  \caseactiontap{0.14407}{0.03388}{densely dashed}%
  \caseactionbadge{0.36276}{0.97635}{CaseTap}{Tap}%
  \caseactiontap{0.29368}{0.89117}{solid}%
  \caseactiontap{0.28700}{0.44699}{densely dashed}%
  \caseactionbadge{0.51732}{0.97635}{CaseTap}{Tap}%
  \caseactiontap{0.49858}{0.86031}{solid}%
  \caseactiontap{0.50293}{0.42432}{densely dashed}%
  \caseactionbadge{0.67188}{0.97635}{CaseSwipe}{Swipe}%
  \caseactionswipe{0.63651}{0.55088}{0.65648}{0.74808}%
  \caseactionbadge{0.82643}{0.97635}{CaseTap}{Tap}%
  \caseactiontap{0.73606}{0.79000}{solid}%
  \caseactiontap{0.73904}{0.22653}{densely dashed}%
  \caseactionbadge{0.98099}{0.97635}{CaseTap}{Tap}%
  \caseactiontap{0.93200}{0.51430}{solid}%
  \caseactiontap{0.91879}{0.04212}{densely dashed}%
}

\expandafter\def\csname caseactions@weibo_004-02\endcsname{%
  \caseactionbadge{0.20820}{0.97635}{CaseTap}{Tap}%
  \caseactiontap{0.17320}{0.66958}{solid}%
  \caseactiontap{0.16603}{0.20901}{densely dashed}%
  \caseactionbadge{0.36276}{0.97635}{CaseTap}{Tap}%
  \caseactiontap{0.31305}{0.51697}{solid}%
  \caseactiontap{0.29604}{0.04212}{densely dashed}%
  \caseactionbadge{0.51732}{0.97635}{CaseType}{Type}%
  \caseactiontype{0.44788}{0.73360}{solid}%
  \caseactiontype{0.43704}{0.26774}{densely dashed}%
  \caseactionbadge{0.67188}{0.97635}{CaseType}{Type}%
  \caseactiontype{0.60243}{0.73360}{solid}%
  \caseactiontype{0.59999}{0.26774}{densely dashed}%
  \caseactionbadge{0.82643}{0.97635}{CaseDone}{Done}%
}

\usepackage{cleveref}
\theoremstyle{plain}

\theoremstyle{definition}

\theoremstyle{remark}

\usepackage[textsize=tiny]{todonotes}
\usepackage{fontawesome}

\title{
    \textcolor[HTML]{174E3B}{ColorGUI} Technical Report: A Robust Real-Device Mobile GUI Agent Built on Model-Harness Co-Evolution
}

\author{
  \shortstack[c]{%
    {\fontfamily{bytesans}\fontseries{m}\fontsize{18}{20}\selectfont\color{oppogreen}T\kern0.14em O\kern0.14em P\kern0.14em O}\\[2pt]
    {\fontfamily{bytesansmedium}\fontseries{m}\fontsize{7.5}{9}\selectfont\color{black!65}T\kern0.44em E\kern0.44em A\kern0.44em M}\\[8pt]
    {\normalfont \normalsize See \hyperref[sec:contributions]{\textcolor[HTML]{1f6b33}{\textbf{Contributions}}} for author contributions.}%
  }
}

\abstract{
\begingroup\fontsize{10}{10}\selectfont
Building reliable mobile GUI agents for real-world deployment requires not only strong model capabilities but also continuous adaptation to evolving application environments and execution requirements.
We present ColorGUI, a production-oriented mobile GUI agent system built on the co-evolution of the model and Harness.
The Harness coordinates knowledge-conditioned planning, stepwise action generation, and asynchronous memory compression, while automated failure-driven knowledge evolution improves task execution through validated standard operating procedures (SOPs) without updating model parameters.
To maintain alignment between training and deployment, we establish a Harness-aware data flywheel that collects real-device trajectories across more than 100 applications and continuously adapts training data to model and Harness updates.
Our post-training pipeline combines decision-level offline RL, which optimizes the Operator using more than 150K training samples without additional application execution, with online RL, which jointly optimizes the Operator and Compressor through real-device rollouts on approximately 1.5K verifiable tasks across real applications and trace-grounded mock apps.
To assess real-world capabilities and guide system evolution, we construct a user-oriented internal benchmark comprising 1,000 manually authored tasks across more than 80 applications, with multi-dimensional evaluation and structured failure analysis.
Built on a 27B backbone, ColorGUI achieves success rates of 76.7\% on our internal benchmark and 86.32\% on the GUI-only split of MobileWorld without SOP assistance, outperforming all compared models and agents on both benchmarks.
In a separate evaluation on 206 tasks selected through automated failure detection, SOP guidance yields a gain of 4.85 percentage points in success rate.
Asynchronous dual-screenshot memory compression reduces mean step latency by 28.4\%-50.2\% over synchronous execution.
\par\endgroup
\date{\today}
\checkdata[Repo]{\url{https://github.com/MadeAgents/ColorGUI}}
\checkdata[Model]{\url{https://huggingface.co/collections/MadeAgents/colorgui}}
}

\patchcmd{\mymaketitle}{\contributionlist\par}{\contributionlist\par\vskip-10mm}{}{}
\patchcmd{\mymaketitle}{\vskip 6mm\authorlist}{\vskip 3mm\authorlist}{}{}
\patchcmd{\mymaketitle}{\tcbset{bottom=6mm}}{\tcbset{bottom=3mm}}{}{}

\begin{document}
    
    \vspace*{-5mm}
{\enlargethispage{2cm}\setstretch{1.15}\maketitle}\vspace{-6mm}
\noindent\begin{minipage}{\linewidth}
\centering\includegraphics[width=0.95\linewidth]{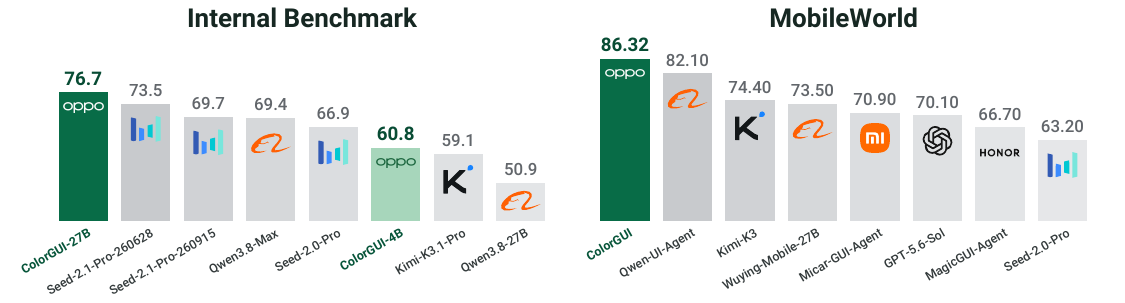}\captionsetup{hypcap=false,skip=0pt}\captionof{figure}{ColorGUI demonstrates leading performance on our internal benchmark and the GUI-only split of MobileWorld.}
\label{fig:benchmark}
\end{minipage}

\clearpage
{\setcounter{tocdepth}{2}
\tableofcontents
\par}
\clearpage
\section*{Notation}
\noindent The following table summarizes the principal notation used in this report.
\par\medskip

\begingroup
\small
\renewcommand{\arraystretch}{1.12}
\setlength{\tabcolsep}{4pt}

\begin{tabularx}{\linewidth}{@{}p{0.29\linewidth}X@{}}
\toprule
\textbf{Symbol} & \textbf{Meaning} \\
\midrule

\multicolumn{2}{@{}l}{\textit{Task Execution and Knowledge}} \\

$x$
& Initial user request or task instruction. \\

$\mathcal A,\,(p_j,v_j)$
& Installed-app inventory; package name and version of app $j$. \\

$P$
& Task-level plan consisting of ordered subgoals. \\

$\mathcal K,\ \mathcal K_x$
& External knowledge base and knowledge retrieved for task $x$. \\

$o_t,\ \mathrm{pkg}_t$
& Current screenshot and active app package at step $t$. \\

$U_t$
& Cumulative supplementary user information at step $t$. \\

$m_t,\ h_t$
& Latest available memory and recent interaction history at step $t$. \\

$\widetilde m_t$
& Candidate memory update proposed by the Compressor. \\

$c_t$
& Operator decision context at step $t$. \\

$y_t,\ \widetilde a_t,\ a_t$
& Operator response, parsed candidate action, and final control action. \\

\midrule
\multicolumn{2}{@{}l}{\textit{Environment and Verification}} \\

$s_0,\ \tau^+,\ \tau^-$
& Initial state and positive and negative interaction traces. \\

% $\mathcal S_{\mathrm{biz}},\ \mathcal S_{\mathrm{nav}}$
% & Persistent application data and navigation state. \\

% $\mathcal S_0$
% & Scenario baseline data restored at reset. \\

% $g,\ g(c)$
% & Current episode counter and the epoch of callback $c$. \\

$\mathcal V$
& Task verifier for initial, positive, and negative cases. \\

$z_i$
& Binary verification result for trajectory $i$. \\

\midrule
\multicolumn{2}{@{}l}{\textit{Policy Optimization}} \\

$\pi_\theta^{\mathrm{plan}},
 \pi_\theta^{\mathrm{mem}},
 \pi_\theta^{\mathrm{op}}$
& Planner, Compressor, and Operator role policies. \\

$G,\ N$
& Offline candidate-group size and online trajectory-group size. \\

$r_i,\ s_i$
& Offline candidate reward and semantic score. \\

$T_i,\ R_i,\ A_i$
& Online trajectory step count, efficiency-aware return, and group-relative advantage. \\

$c,\ \epsilon$
& Online per-step cost and numerical-stability constant. \\

$p,\ q_{\mathrm{keep}}(p),\ q_{\min}$
& Estimated task success rate, task sampling probability, and its minimum value. \\

$A^{\mathrm{op}}_{i,t},\ A^{\mathrm{mem}}_{i,t}$
& Step-level advantages assigned to the Operator and Compressor. \\

$w_{i,t},\ \beta$
& Operator step weight and its late-step weighting strength. \\

$y_k,\ c_k,\ \widehat A_k$
& Training response, context, and adjusted advantage in online RL. \\

$K$
& Number of shortest successful trajectories selected per group for self-imitation. \\

$\mathcal L_{\mathrm{GSPO}}^r,
 \mathcal L_{\mathrm{NLL}}^{\mathrm{op}}$
& Role-specific GSPO loss and Operator self-imitation loss. \\

\midrule
\multicolumn{2}{@{}l}{\textit{Evaluation Metrics}} \\

$m,\ n$
& Total and achieved task checkpoints in Completion. \\

$s^*,\ s$
& Minimum and actual task step counts in Efficiency. \\

\bottomrule
\end{tabularx}
\endgroup

\clearpage

% ----------------------------------------
% Main Body
% ----------------------------------------

\section{Introduction}
\label{sec:introduction}

Graphical user interfaces (GUIs) allow agents to operate mobile applications through the same visual surface as human users.
Vision-language models (VLMs) provide the basis for such interaction by interpreting screenshots and predicting individual actions from natural-language instructions~\citep{seeclick,ui_tars}, but completing long-horizon mobile tasks requires the agent to decompose goals, track progress across screens, verify action outcomes, and recover from errors~\cite{android_world,mobileworld}.
These challenges are further compounded in real-world applications, where unexpected pop-ups, network disruptions, and unintended state transitions can interrupt execution and affect subsequent decisions, making reliable task execution dependent not only on the action model but also on the surrounding execution Harness.
Moreover, applications and the Harness continually evolve after deployment, requiring corresponding updates to the training data and model to maintain alignment between training and deployment.

\begin{figure}[h]
    \centering
    \includegraphics[width=\linewidth]{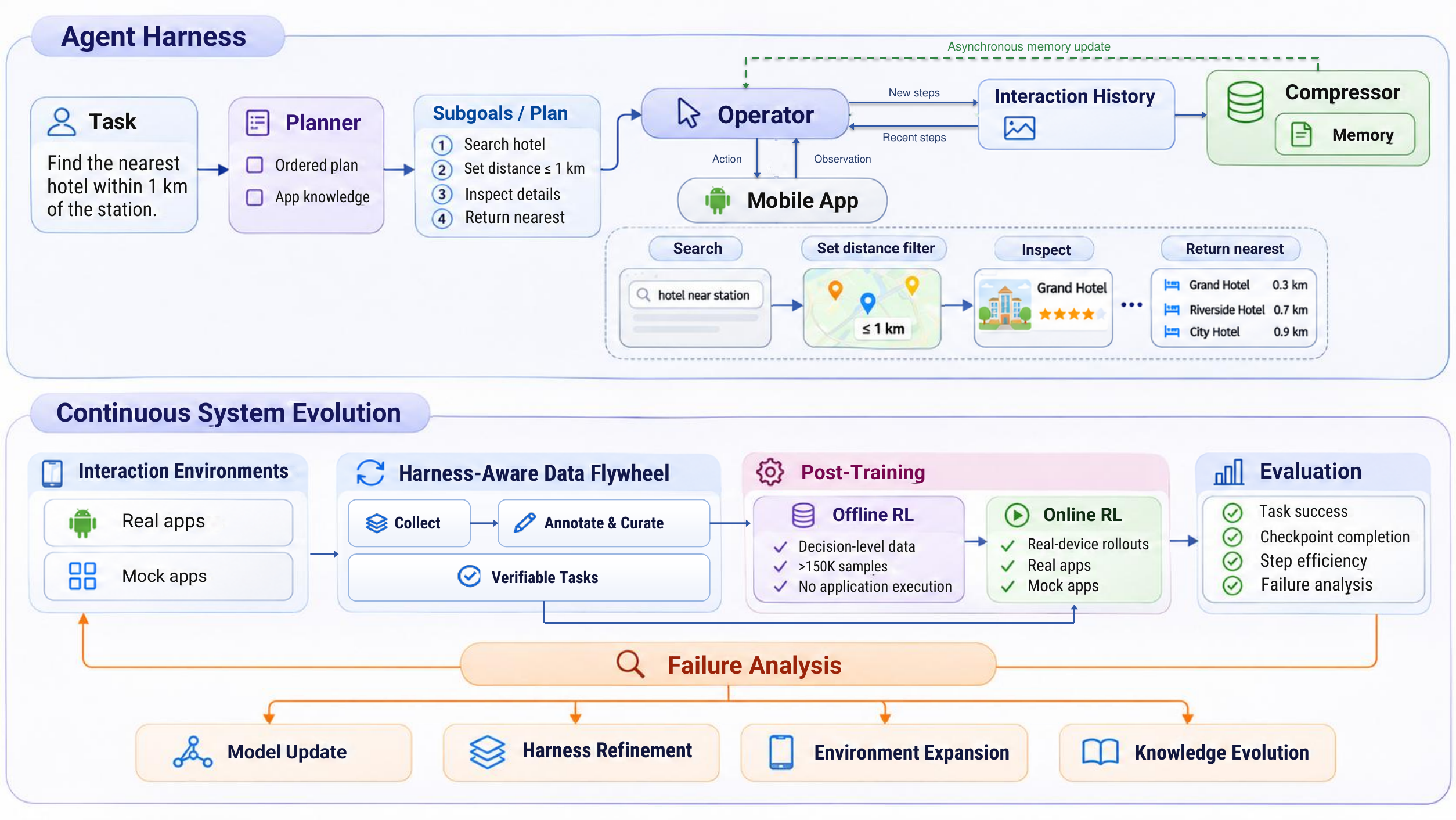}
\caption{Overview of ColorGUI. Top: the Agent Harness coordinates knowledge-conditioned planning, iterative GUI execution, and asynchronous memory compression based on interaction history. Bottom: Harness-aware data collection and verifiable task construction support two-stage post-training, while structured failure analysis guides continuous improvements to the model, Harness, training data, and external knowledge.}
    \label{fig:colorgui-intro}
\end{figure}

We present \textbf{ColorGUI}, a production-oriented mobile GUI agent system built on the co-evolution of the model and Harness.
Rather than developing the runtime, data pipeline, simulation environments, and post-training pipeline in isolation, ColorGUI connects these components through shared execution contexts and feedback signals.
As illustrated in Figure~\ref{fig:colorgui-intro}, real-world execution and evaluation continuously inform model updates, Harness refinement, environment construction, and external knowledge evolution.

\paragraph{Agent framework and knowledge evolution.}
The ColorGUI Harness coordinates three components: a Planner that generates a task plan using retrieved application knowledge at initialization, an Operator that generates GUI actions step by step, and a Compressor that asynchronously summarizes interaction history into memory without blocking the Operator.
In parallel with action generation, a lightweight visual classifier detects screens that require user intervention.
To support task planning and execution, ColorGUI maintains an external knowledge base describing application capabilities, navigation paths, and reusable task procedures.
To continuously refine this knowledge, ColorGUI uses an outcome reward model (ORM) to automatically identify potentially unsuccessful executions and generates candidate task procedures based on the corresponding user requests and existing application knowledge.
Each candidate is evaluated by rerunning tasks with and without the proposed procedure, and only those that pass validation are added to the knowledge base to guide subsequent tasks without further model training.

\paragraph{Execution infrastructure.}
While real applications provide authentic interaction trajectories for offline RL, online RL additionally requires repeatable task execution and reliable outcome verification.
To overcome these limitations in real applications, ColorGUI complements them with controllable mock apps reconstructed from recorded human interactions, supporting online RL and automated evaluation through a unified execution framework.
Since long-horizon rollouts incur substantial execution latency, we further decouple rollout collection from policy optimization during online RL to reduce GPU idle time.

\paragraph{Data flywheel and post-training.}
To maintain alignment between training and deployment, our data flywheel collects real-device trajectories across more than 100 applications using the deployment Harness.
As the Operator improves, it generates higher-quality trajectories for subsequent training, while Harness updates trigger the reconstruction of existing training samples to align the model with the updated execution context.
Using more than 150K decision-level training samples curated from these trajectories, offline RL optimizes individual Operator decisions through reward-based comparisons of candidate responses without additional application execution.
To extend optimization from individual decisions to long-horizon task execution, online RL jointly optimizes the Operator and Compressor through real-device rollouts on approximately 1.5K verifiable tasks across 27 real applications and 12 mock apps.

\paragraph{Real-world evaluation and failure analysis.}
To assess real-world usability, we construct an internal benchmark of 1,000 manually authored tasks across more than 80 applications, including over 100 cross-app tasks.
Through human evaluation on real devices, we measure overall Success Rate, \textit{Completion} through task-specific milestones, and \textit{Efficiency} relative to reference minimum step counts.
Structured failure analysis identifies behavioral weaknesses, including early or late termination, action loops, incorrect answers, and missed user interactions, providing actionable feedback for targeted data augmentation, Harness refinement, and subsequent post-training.

Built on Qwen3.8-27B~\cite{qwen38}, ColorGUI achieves a 76.7\% success rate on our 1,000-task internal benchmark without SOP assistance, outperforming all evaluated baseline models.
ColorGUI also leads all compared agents on the GUI-only split of MobileWorld with 86.32\% success.
Compared with the offline RL checkpoint, online RL improves overall success by 2.2 percentage points, with a substantial gain of 7.93 percentage points on in-domain tasks and a slight decrease of 1.1 percentage points on out-of-domain (OOD) tasks.

\section{Agent Framework}
\label{sec:framework}

\begin{figure}[t]
\centering
\includegraphics[width=\linewidth]{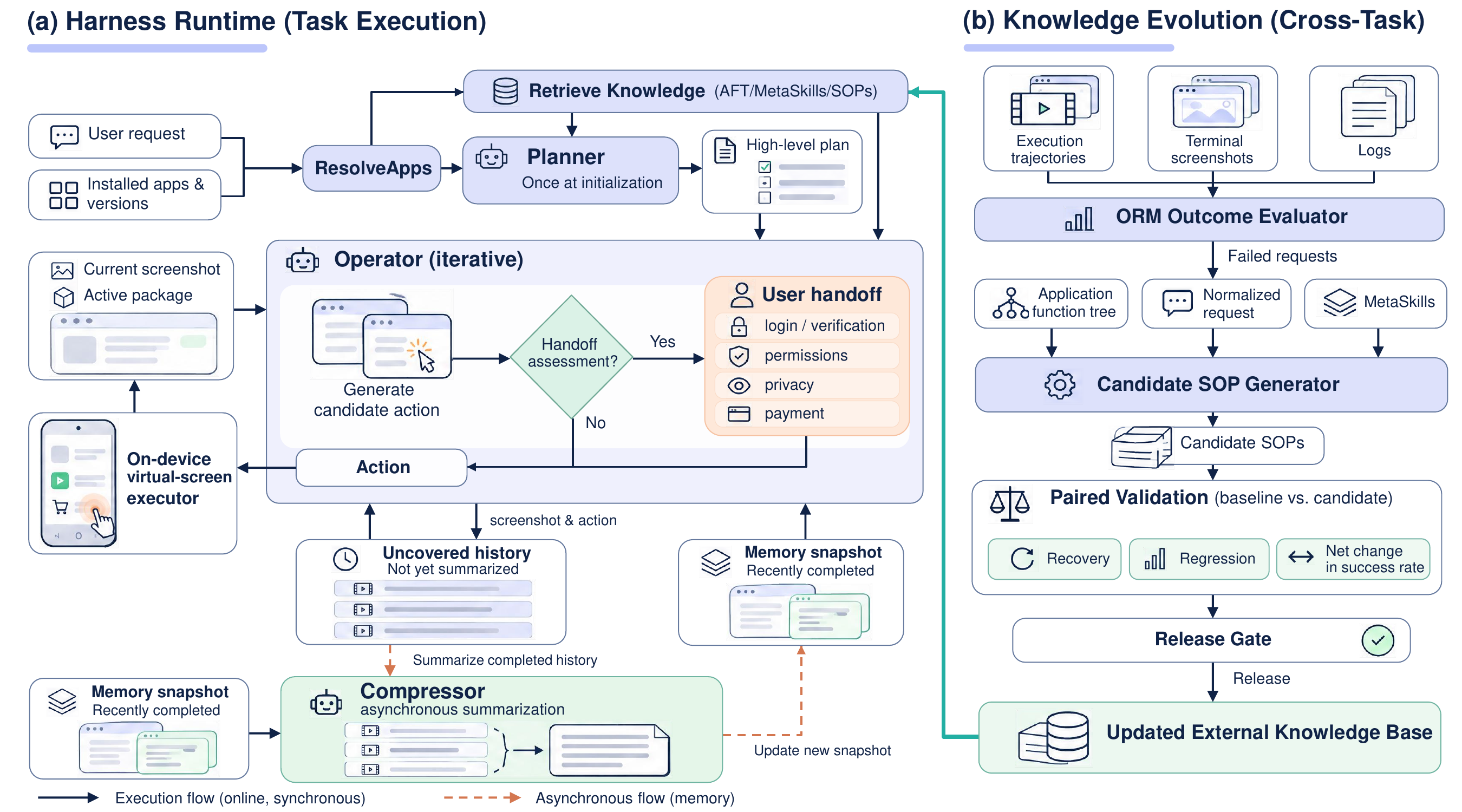}
\caption{Overview of the ColorGUI framework. Left: the Harness combines one-time knowledge-conditioned planning, step-wise Operator action generation with handoff override, and asynchronous memory compression that retains a memory snapshot alongside recent raw steps. Right (\emph{Across tasks}): knowledge evolution uses an ORM to identify tasks predicted to be unsuccessful, standardizes their intents, and generates candidate SOPs using application function trees (AFTs) and reusable interaction guidance (MetaSkills). Candidate SOPs undergo paired validation (with vs.\ without SOP) before being published to the knowledge base.}
\label{fig:framework-overview}
\end{figure}

As illustrated in Figure~\ref{fig:framework-overview}, ColorGUI integrates a Harness for task execution with a knowledge evolution pipeline for cross-task knowledge refinement. 
The Harness coordinates three roles: a Planner that decomposes user requests into subgoals, an Operator that generates GUI actions based on visual observations and task context, and a Compressor that maintains task-local memory throughout execution. 
Beyond individual executions, ColorGUI maintains an external knowledge base containing application knowledge and reusable task-level standard operating procedures (SOPs).
The knowledge evolution pipeline identifies tasks predicted to be unsuccessful and generates candidate SOPs, which undergo execution-based validation before being incorporated into the knowledge base.
The resulting SOPs can then be retrieved for subsequent tasks, enabling the system to improve reusable task guidance without modifying the underlying model parameters.

\subsection{Harness Runtime}
\label{sec:framework-runtime}

\subsubsection{Task Execution Workflow}
\label{sec:framework-overview}

Each task begins with a user request \(x\) and an installed-app inventory \(\mathcal A=\{(p_j,v_j)\}_{j=1}^{m}\), where \(p_j\) and \(v_j\) denote each app's package name and version.
The application information supports knowledge retrieval, which provides the Planner with relevant guidance to generate a task-level plan \(P\).
At step \(t\), the Operator selects an action \(a_t\) based on the current screenshot \(o_t\), the previous screenshot \(\bar{o}_{t-1}\) annotated with the executed action, active app package \(\mathrm{pkg}_t\), plan \(P\), and available interaction context, including task-local memory and cumulative supplementary user information \(U_t\). GUI actions are dispatched to the on-device virtual-screen executor, and the resulting screenshot \(o_{t+1}\) provides feedback for the next decision.
As the interaction history grows, the Compressor asynchronously summarizes earlier interactions into memory, while recent unsummarized history remains available to the Operator. Execution continues with the latest available memory without waiting for each compression update, until the task terminates or requires user handoff.

\subsubsection{Planner: Knowledge-Conditioned Task Decomposition}
\label{sec:framework-planning-execution}

The Planner generates a task-level plan \(P\) once at initialization, using the user request \(x\) and knowledge retrieved from an external knowledge base \(\mathcal K\).
The knowledge base contains application function trees (AFTs) describing app capabilities and navigation paths, MetaSkills providing reusable guidance for local GUI interactions, and SOPs specifying task-level workflows.
To retrieve knowledge relevant to the request and installed app versions, the system performs application resolution, knowledge retrieval, and planning as follows:
\begin{equation}
\begin{aligned}
\mathcal A_x &= \operatorname{ResolveApps}(x,\mathcal A),\\
\mathcal K_x &= \operatorname{Retrieve}(\mathcal K,x,\mathcal A_x),\\
P &= f_{\mathrm{plan}}(x,\mathcal K_x).
\end{aligned}
\label{eq:framework-plan-action}
\end{equation}
Here, \(\operatorname{ResolveApps}\) identifies the required apps and their installed versions, producing \(\mathcal A_x\subseteq\mathcal A\). The retrieval function \texttt{Retrieve} selects the relevant knowledge \(\mathcal K_x\) from \(\mathcal K\), while \(f_{\mathrm{plan}}\) denotes the Planner's generation function, which produces an ordered list of subgoals \(P\).
Knowledge retrieval prioritizes exact SOP matches, falling back to similarity search and semantic filtering when no exact match is found.
Retrieved SOPs must be compatible with the installed app versions, and their task-specific parameters must be adapted to the current request.
When no applicable SOP is available, the Planner constructs the plan using retrieved AFTs, MetaSkills, and its general interaction knowledge.
The resulting plan remains fixed throughout execution, while the Operator adapts individual actions to the observed interface without regenerating \(P\).

\subsubsection{Operator: Stepwise Action Generation}
\label{sec:framework-operator}

\begin{figure}[t]
\centering
\includegraphics[width=\linewidth]{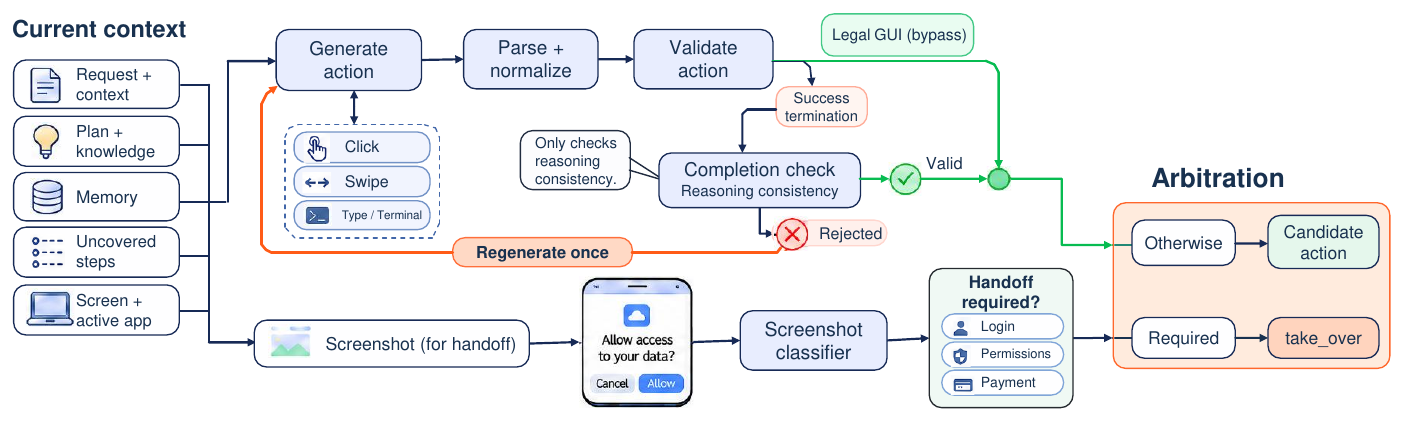}

\caption{Operator control flow.
The Operator generates candidate actions from the interaction context and checks successful termination decisions for reasoning consistency.
In parallel, a lightweight visual classifier detects screens requiring manual user intervention and overrides the candidate action with a user handoff when necessary.
The two paths converge at final arbitration to determine the action returned by the system.}

\label{fig:operator-module-design}
\end{figure}

The Operator generates GUI actions based on the task plan, interaction history, and two consecutive screenshots: the current screenshot \(o_t\) and the previous screenshot \(\bar{o}_{t-1}\) annotated with the executed action.
As illustrated in Figure~\ref{fig:operator-module-design}, a lightweight visual classifier runs in parallel with action generation to detect screens requiring manual user intervention, such as login or verification screens.
When such intervention is required, the system requests the user to take control instead of executing the proposed action. Otherwise, the Operator's action proceeds normally.

\paragraph{Decision Context and Action Generation.}
At step \(t\), the Operator assembles its decision context from the task, plan, retrieved knowledge, memory, interaction history, and consecutive screenshots:
\begin{equation}
\begin{aligned}
c_t &= (x,U_t,P,\mathcal K_x,m_t,h_t,
        \bar{o}_{t-1},o_t,\mathrm{pkg}_t),\\
y_t &\sim \pi_\theta^{\mathrm{op}}(\cdot\mid c_t),\\
\widetilde a_t &= \operatorname{Parse}(y_t).
\end{aligned}
\label{eq:framework-decision-context}
\end{equation}
Here, \(m_t\) denotes the latest available memory snapshot, while \(h_t\) contains previous interactions not yet covered by that snapshot. The screenshots \(o_t\) and \(\bar{o}_{t-1}\) represent the current observation and the previous observation annotated with the executed action, respectively. The Operator policy \(\pi_\theta^{\mathrm{op}}\) generates a response \(y_t\) containing reasoning and a proposed action, which is parsed into the candidate action \(\widetilde a_t\).
If parsing fails, the Operator regenerates the response using parser feedback, up to a predefined retry limit.
Once a valid candidate is obtained, its action type and arguments are normalized and validated, with coordinates mapped to the current screenshot dimensions when applicable. The complete action space is provided in Appendix~\ref{sec:framework-operator-action-space}.

\paragraph{Terminal Decision Verification.}
When the Operator proposes \texttt{terminate} with \(\texttt{status}=\texttt{success}\), a completion checker examines whether the response's reasoning contradicts the termination decision, particularly when required steps remain unfinished.
To prevent premature termination in such cases, the Operator regenerates the response once using the rejected output and corrective feedback, allowing execution to continue if the regenerated action is non-terminal. If the regenerated action remains terminal, the termination proceeds without repeating the completion check.
This mechanism improves the consistency between reasoning and termination decisions, but does not verify actual task success.

\subsubsection{Compressor: Asynchronous Memory Updates}
\label{sec:framework-context-memory}

The Compressor maintains task-local memory by summarizing earlier interactions into confirmed findings, task progress, and pending checks. Unlike the external knowledge base \(\mathcal K\), this memory is specific to the current task.
To avoid blocking the Operator, memory compression runs asynchronously, allowing the Operator to continue generating actions using the latest available memory and recent interaction history.
Once a new summary is ready, it is published together with the last interaction step it covers. Outdated updates are discarded to prevent delayed compression results from overwriting newer memory, while failed updates leave the existing memory unchanged.
The Compressor also revises earlier conclusions when new observations provide confirming or contradictory evidence. The compressed memory format is provided in Appendix~\ref{sec:framework-compressor-memory-format}.

\subsection{Safety Guardrails}
\label{sec:framework-safety-guardrails}
A GUI agent interacts directly with apps on a user's device. A single tap may grant an app access to user data, a single input may submit account credentials or a verification code, and a single confirmation may complete a payment. Even when the user delegates a task to the agent, steps involving sensitive information, permission changes, or payments may still require the user to step in. ColorGUI therefore checks for handoffs along two parallel paths before executing each action, which reduces the risk of a missed handoff.

As shown in Figure~\ref{fig:operator-module-design}, the Operator can propose \texttt{take\_over} when the task context calls for user intervention.
Because the Operator may overlook the need for a handoff while advancing the task, a separate lightweight visual classifier checks the current screenshot in parallel for screens that require user intervention, such as login, identity verification, permission requests, and payment confirmation.
If the classifier detects such a screen, the final control action \(a_t\) is set to \texttt{take\_over}; otherwise, the Operator's candidate action is retained.
Whenever the final action is \texttt{take\_over}, autonomous execution pauses and the user is asked to take control.

\FloatBarrier
\subsection{Knowledge Evolution}
\label{sec:framework-experience-evolution}

Application-specific knowledge, such as where to find a feature or how to carry out a required procedure, may be absent from the model's knowledge, become outdated as apps evolve, or be difficult to infer from the current screenshot~\citep{mobile_agent_e,agent_s,agent_workflow_memory}.
Such knowledge gaps can lead to recurring failures across requests with similar intents.
To address these limitations, ColorGUI maintains an external knowledge base in which AFTs and MetaSkills provide application-specific knowledge, while SOPs provide reusable task-level procedures.
The knowledge evolution pipeline automatically identifies potentially unsuccessful executions and generates candidate SOPs based on existing application knowledge.
Only candidates that pass execution-based validation are incorporated into the knowledge base.
The mechanism leverages prior failures to refine external knowledge, helping the agent address similar user intents without updating the underlying model parameters.

\subsubsection{Supporting Application Knowledge}
\label{sec:framework-application-knowledge}

An AFT organizes an app's capabilities into a text-only hierarchy of feature nodes, descriptions, and navigation paths. AFTs are constructed from human-collected interaction trajectories through model-based induction and normalization, followed by human verification. The resulting knowledge provides structural guidance for task planning and candidate SOP generation. Construction details and examples are provided in Appendix~\ref{sec:framework-function-tree-example}.

MetaSkills provide human-curated guidance for interacting with the interface under specific conditions, such as revealing off-screen options or checking required conditions before extracting information. While AFTs identify relevant app capabilities and navigation paths, MetaSkills complement this structural knowledge with local interaction procedures. Together, they support task execution and candidate SOP generation, as illustrated by the Weibo membership-price example in Appendix~\ref{sec:framework-metaskill-weibo-case}.

\subsubsection{Failure-Driven SOP Refinement}
\label{sec:framework-experience-generation}

A task SOP describes a reusable procedure for a class of user requests, consisting of subtasks, ordered steps, and execution tips.
To identify tasks that may benefit from additional procedural knowledge, the system collects trajectories from Harness executions and uses an ORM to assess their outcomes.
The ORM examines each task's request, terminal screenshots, and execution logs to predict whether the task was completed successfully.
Tasks predicted to be unsuccessful are selected for candidate SOP generation, since these outcomes may indicate gaps in the existing procedural knowledge.

For each selected task \(i\), the original request \(x_i\) is converted into a standardized intent \(\widetilde x_i\), preserving its task constraints and relevant parameters.
Rather than directly learning from the unsuccessful trajectory, we generate a reusable procedure based on the task intent and application knowledge.
Specifically, the system retrieves AFT content \(\mathcal F_i\) and MetaSkill content \(\mathcal M_i\) according to the application's identity and version:
\begin{equation}
\widetilde x_i = \mathcal N(x_i), \qquad
\widetilde w_i = \mathcal G(\widetilde x_i,\mathcal F_i,\mathcal M_i),
\label{eq:framework-candidate-generation}
\end{equation}
where \(\mathcal N\) denotes intent standardization and \(\mathcal G\) denotes SOP generation.
This avoids relying on a potentially incorrect action sequence and allows the candidate SOP to describe a reusable task procedure.
Appendix~\ref{sec:framework-sop-weibo-case} provides an example of intent standardization, candidate SOP generation, and SOP-guided execution.

However, a plausible SOP does not necessarily improve task execution.
We therefore evaluate each candidate by rerunning the same set of tasks with and without the SOP, keeping the model, existing knowledge base, and execution conditions consistent.
Comparing the outcomes allows us to assess whether the SOP recovers previously unsuccessful tasks without introducing regressions.
Only candidates that pass validation are incorporated into the knowledge base, making them available for subsequent compatible tasks.
New execution trajectories then provide further evidence for refining this knowledge.

\section{Infrastructure}
\label{sec:infrastructure}

GUI agent training and evaluation increasingly rely on interaction with executable applications, where agents must observe interfaces, perform actions, and respond to the resulting states over multiple steps.
Supporting these interactions across numerous tasks and devices requires a scalable infrastructure that manages device sessions, coordinates model inference with application execution, and connects trajectory collection with model optimization.
However, long-horizon interactions incur substantial execution latency, slowing rollout collection and potentially leaving policy optimization idle while awaiting training data.
This motivates an asynchronous framework that allows interaction and model optimization to proceed concurrently.

Despite providing authentic interfaces and workflows, real-world applications present practical challenges for large-scale interaction. Account and login requirements, anti-automation mechanisms, and restricted access to backend data complicate repeated task execution and reliable outcome verification. Moreover, persistent application states make it difficult to restore identical conditions across rollouts. To address these limitations, we complement real applications with controllable GUI sandboxes implemented as mock apps, enabling reproducible interactions, explicit state control, and automated task verification.

\begin{figure}[h]
    \centering
    \includegraphics[width=\linewidth]{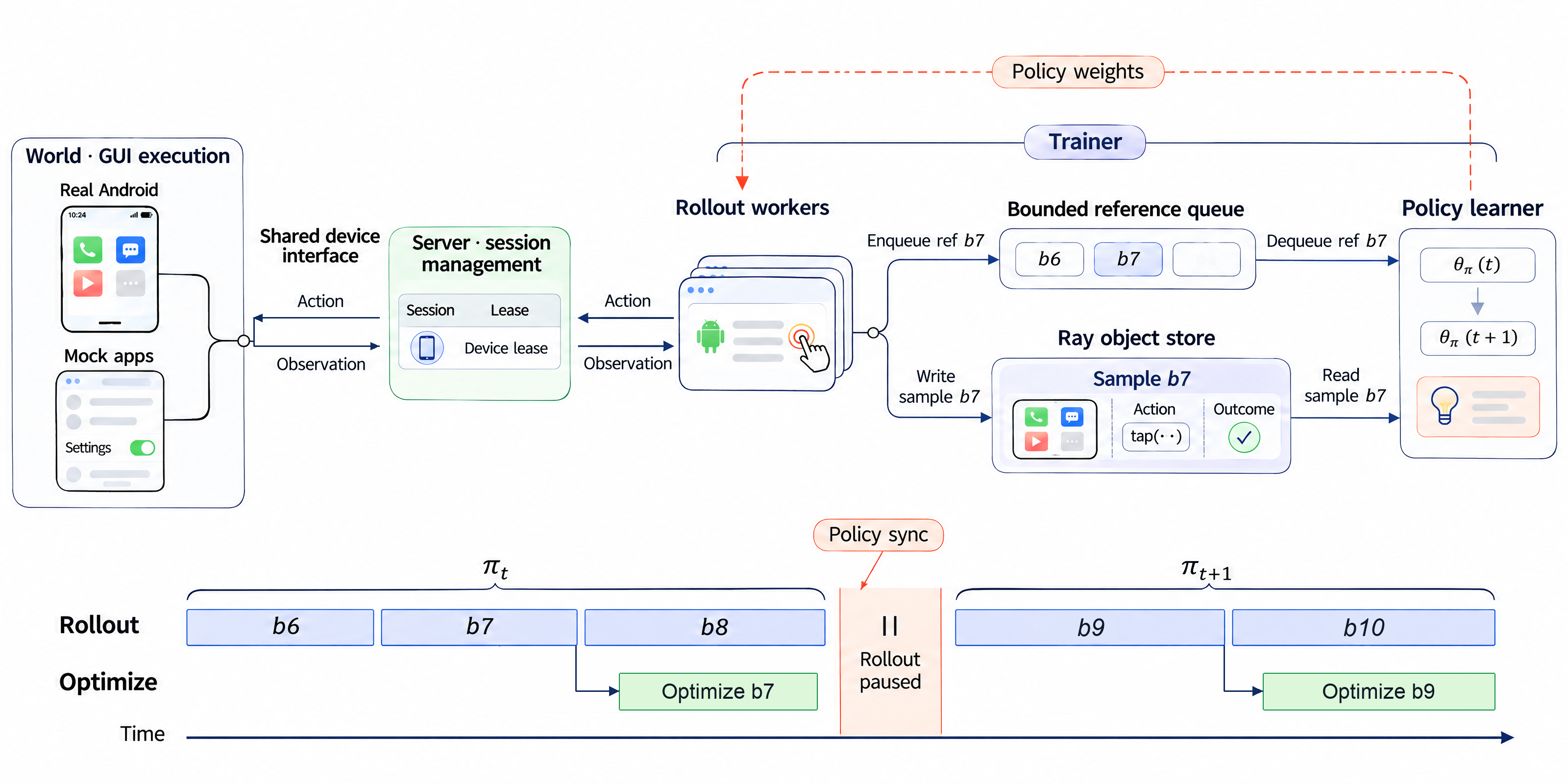}

\caption{Asynchronous online RL framework.
Top: the Trainer coordinates rollout collection and policy optimization, the Server manages device sessions, and the World executes GUI actions on Android devices running real applications and mock apps.
Bottom: rollout workers continuously collect samples using the fixed policy, while the learner performs successive policy updates.
At scheduled synchronization points, rollout collection is paused to synchronize the latest policy weights before resuming.}

\label{fig:infrastructure}
\end{figure}

\subsection{Asynchronous Online RL Framework}
\label{sec:infra_execution}

As illustrated in Figure~\ref{fig:infrastructure}, the framework separates model-side orchestration, device session management, and Android execution into the \textbf{Trainer}, \textbf{Server}, and \textbf{World}, respectively.
The Server manages device allocation and sessions, and exposes a common interface for task initialization, action execution, observation retrieval, and outcome verification.
The World implements device-level operations through Android Debug Bridge (ADB), translating structured actions into touch, input, and navigation events and capturing the resulting screen state.
Within the Trainer, the Rollouter coordinates interaction tasks across environment workers, while optimization workers update the policy using collected trajectories.
Real applications and mock apps running on physical or cloud-hosted Android devices share a unified interface for action execution and observation retrieval.

Each environment worker maintains an exclusive device session managed by the Server, allowing concurrent tasks to execute without interfering with one another. 
Within this session, the worker drives the interaction trajectory by iteratively invoking the policy on the current screenshot \(o_t\), the previous screenshot \(\bar{o}_{t-1}\) annotated with the executed action, and the interaction history. The worker then executes the generated actions through the Server and World and collects the resulting observations until the rollout terminates.
The final observation and execution results are then passed to the corresponding verifier for outcome assessment.

To accommodate heterogeneous execution latency, the Rollouter manages multiple trajectories asynchronously, allowing each environment worker to progress independently without stepwise synchronization. 
Once a trajectory completes and its verification finishes, the worker can immediately begin another task without waiting for other trajectories in the same group.

We further enable asynchronous execution between rollout collection and policy optimization through a bounded message queue. 
The Rollouter generates training samples and pushes them into the queue, while optimization workers consume these samples to update the policy.
This allows rollout collection and policy optimization to overlap, reducing GPU idle time.
Multimodal samples are stored in the Ray object store, while the queue transfers lightweight references to avoid unnecessary data movement. At scheduled synchronization points, rollout generation is paused to update the inference workers with the latest policy weights before collection resumes.

Beyond online RL training, the same infrastructure supports automated evaluation on executable tasks across real applications and mock apps.
Since large-scale human evaluation is time-consuming and costly, we use automatically verifiable tasks to periodically evaluate policy checkpoints during training, enabling efficient progress monitoring and checkpoint selection.
Selected checkpoints then undergo comprehensive human evaluation for final assessment.

\subsection{Trace-Grounded Mock Applications}
\label{sec:controllable_simulation}
\label{sec:simulation_infrastructure}
\label{sec:pillar_mockapp}
\label{sec:infra:mockapp}

Real commercial applications provide authentic interfaces, but login requirements, changes in application data, and limited access to backend states make it difficult to reset tasks or verify their outcomes at scale.
To address these limitations, we build controllable, offline mock applications (\textbf{MockApps}) based on recorded human interaction trajectories.
These trajectories contain screenshots, actions, and interface transitions from real applications, providing references for reconstructing the mock apps' interfaces and interaction behaviors. Qualitative comparisons between real and mock trajectories are shown in Appendix~\ref{sec:app-case-correspondence}.

Each mock app cleanly separates three layers: visual rendering (the interactive UI shown to the agent), navigation state (active pages and temporary overlays), and persistent application data (domain records such as cart entries, follows, posts, or settings). 
During an episode, the policy observes only rendered screenshots and acts through standard GUI gestures, matching real-app execution. 
Meanwhile, the evaluation harness has direct white-box access to persistent application data, providing reliable ground truth for task construction and outcome verification.

Rather than building a separate throwaway app per task, recorded workflows are merged incrementally into a shared application codebase. 
For each new interaction trace, TypeScript abstract syntax tree (AST) alignment identifies reusable components and extends the corresponding views and state transitions while keeping task-specific entity records isolated.
Since changes to shared components may affect existing workflows, reverse-dependency lookup identifies the affected workflows and automatically replays them to detect regressions.

\begin{figure}[t]
\centering
\includegraphics[width=\linewidth]{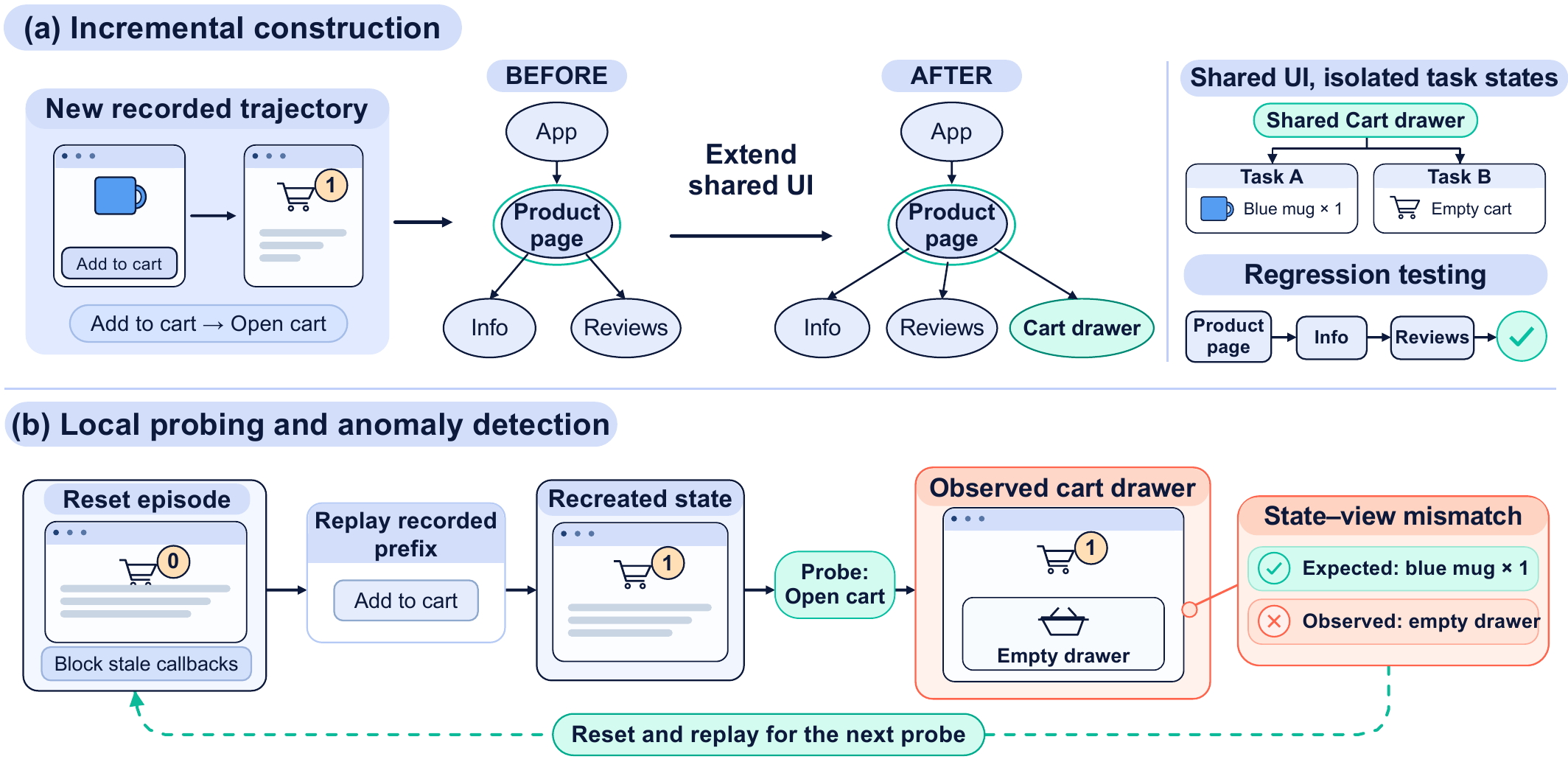}

\caption{Incremental construction and validation of trace-grounded mock apps. (a) A newly recorded trajectory extends the existing mock app with a cart drawer while preserving independent cart states across tasks. Previously supported workflows are replayed to detect regressions. (b) In a separate example, resetting the application and replaying recorded actions restore a reproducible state for local probing. Comparing the underlying application state with the observed UI reveals an inconsistency between the stored cart contents and the empty cart drawer.}

\label{fig:mockapp_ast_epoch_sasbfs}
\end{figure}

To ensure repeatable RL rollouts, each episode begins with a synchronous reset that restores the task's baseline data and initial screen.
The system also prevents delayed operations from previous episodes from modifying the current application state.
Since recorded trajectories cover only a subset of an application's interactions, we further use bounded local probing to detect broken controls, missing data, and navigation issues near recorded paths.
After each probe, the environment is reset and the recorded trajectory prefix is replayed to restore the same starting point for the next probe.
Figure~\ref{fig:mockapp_ast_epoch_sasbfs} summarizes these construction, reset, and probing mechanisms, with implementation details in Appendix~\ref{sec:appendix_sas_bfs}.

\subsection{Grounded Task Synthesis and Verification}
\label{sec:grounded_task_synthesis}
\label{sec:pillar_task_synthesis}

Direct access to persistent application data enables us to construct tasks grounded in actual application states and establish reliable criteria for outcome verification.
In the state-diff-based synthesis pipeline, an exploration worker interacts with an isolated mock app starting from a predefined initial state and compares the persistent application data before and after execution, excluding temporary changes in navigation and overlays.
An observed change, such as adding a product to an empty shopping cart, provides the basis for generating a candidate task instruction and its corresponding verifier.

Each task package generated through this process specifies a task instruction $x$, an initial state $s_0$, a programmatic verifier $\mathcal{V}$, and positive and negative reference trajectories $(\tau^+, \tau^-)$.
Before publication, an automated validation pass executes the package against the target application build and enforces tri-state verification:
\begin{equation}
\mathcal{V}(s_0)=0,\qquad \mathcal{V}(\tau^+(s_0))=1,\qquad \mathcal{V}(\tau^-(s_0))=0,
\label{eq:infra_tri_state}
\end{equation}
where $\tau^-$ represents an alternative trajectory that involves actual UI interactions but does not satisfy the task requirements.
This validation ensures that the verifier rejects both the initial state and unsuccessful executions while accepting successful ones.
Further details of the verification procedure are provided in Appendix~\ref{sec:tri_state_verification}.

\begin{figure}[t]
\centering
\includegraphics[width=\linewidth]{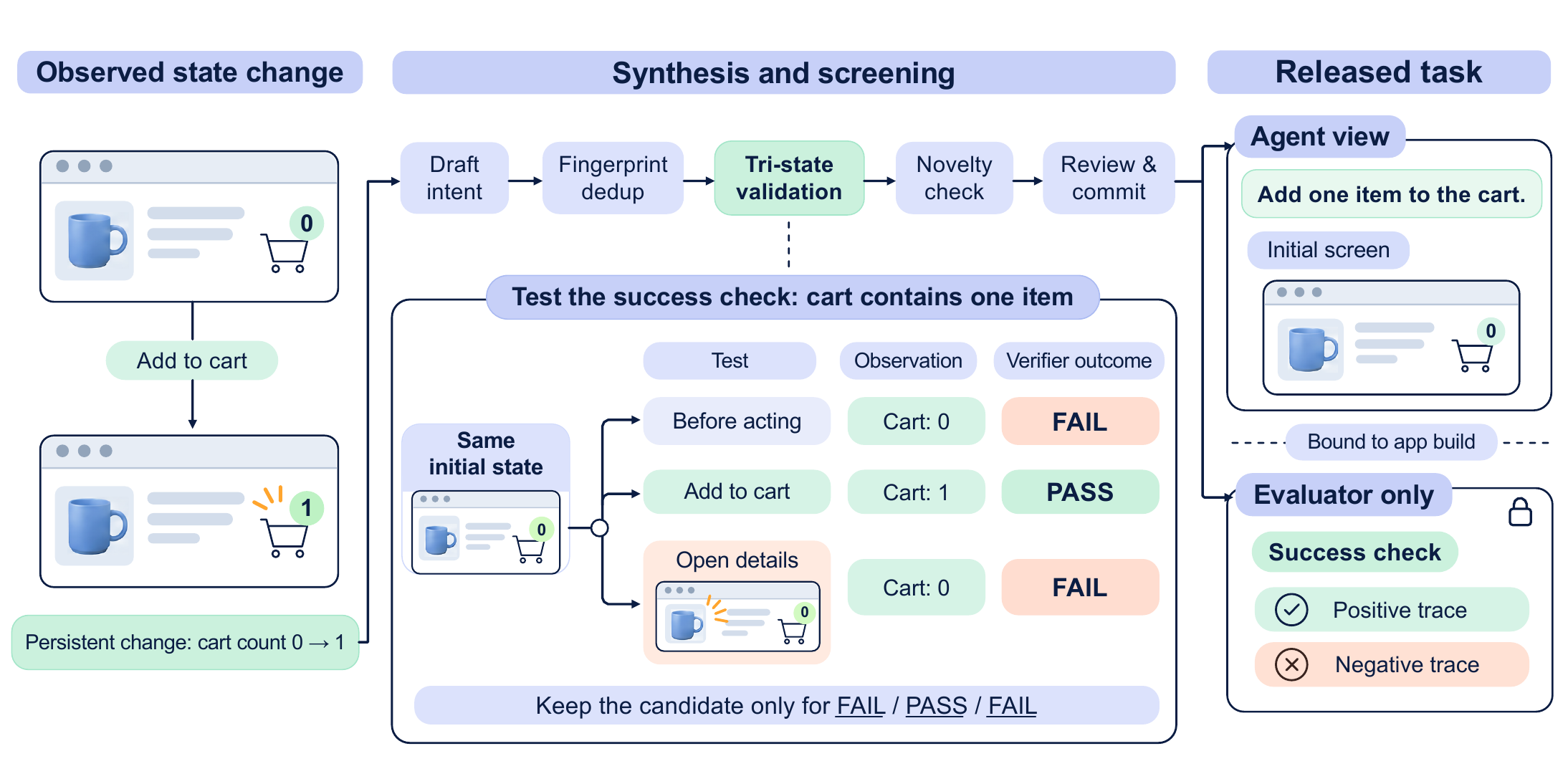}

\caption{Grounded task synthesis and verification in a mock app.
The pipeline generates candidate tasks and verifiers from observed changes in persistent application data, followed by deduplication and tri-state validation.
The verifier must reject the initial state, accept a successful execution, and reject an alternative execution whose final state does not satisfy the task requirements.
Candidates that pass tri-state validation undergo human review before release.
The agent receives the task instruction and initial screen, while the evaluator retains the verifier and reference trajectories.}

\label{fig:grounded_task_funnel}
\end{figure}

Before release, candidate tasks undergo automated screening and human review to ensure task quality and diversity.
Automated screening removes instructions that expose internal application data structures or prescribe specific UI operations, and identifies duplicate tasks based on their verification rules.
Reviewers inspect the instruction, negative trace, and state assertions to confirm natural user intent and persistent-state grounding.
Approved tasks are released with their corresponding application versions.
The policy receives only the task instruction and initial screen, while the verification rules remain private to the evaluation harness.
Figure~\ref{fig:grounded_task_funnel} summarizes this pipeline, and Appendix~\ref{sec:appendix_task_funnel} details the state-diffing and deduplication rules.

\subsection{Unified Multi-Backend Execution for Online RL}
\label{sec:simulation_platform_rl}
\label{sec:pillar_mockyard_rl}

We support online RL training and evaluation across simulated and real applications through three complementary backends, all integrated into the asynchronous framework of Section~\ref{sec:infra_execution}:

\begin{itemize}
    \item \textbf{Headless browser backend:} Mock apps run in isolated browser sessions with sub-millisecond state resets and direct DOM-state inspection, supporting task synthesis, verifier validation, and high-throughput sampling.

    \item \textbf{MockApp Android APK backend:} The same mock apps are deployed as offline Android APKs on physical or cloud-hosted Android devices managed by the Server and World, enabling native mobile rendering and gesture execution.

    \item \textbf{Real-app Android device backend:} Commercial applications run on physical or cloud-hosted Android devices through ADB, providing authentic interactions for online RL training and evaluation.
\end{itemize}

All three backends provide a unified interface for screenshot retrieval and action execution, allowing the Rollouter to interact with both real applications and mock apps without exposing underlying application states to the policy.

Rather than relying on the agent's self-reported completion, the evaluation harness determines task success at the end of each episode by semantically matching QA responses against reference answers or checking the resulting application state for execution tasks.
The resulting binary outcome $z_i\in\{0,1\}$ serves as the basis for trajectory return computation and group-relative policy updates in Section~\ref{sec:online_rl}.
Further implementation details are provided in Appendix~\ref{sec:appendix_platform_rl}.

\section{Post-Training Data Construction}
\label{sec:data_pipeline}

Reliable mobile GUI operation requires domain-specific interaction patterns and Harness-aligned decision contexts that general pretraining alone cannot adequately provide.
To address this gap, we develop a post-training data construction pipeline that combines Harness-aware real-device trajectory collection, semi-automatic step-level annotation, and data curation for SFT and offline RL with verifiable task construction for online RL.

\subsection{Harness-Aware Trajectory Collection}
\label{sec:offline_rl_data}

\subsubsection{Query Pool Construction}

To ensure both task quality and diversity, we start with manually authored seed tasks grounded in real-world application functionalities and leverage LLM-based imitation to expand the query pools at scale.

\paragraph{Seed task authoring.}
Annotators directly explore real applications on physical devices to understand their primary features before authoring single-app and cross-app seed tasks.
To ensure that seed tasks are grounded in actual application capabilities, annotators are strictly prohibited from fabricating unverified goals.
To further standardize task quality, we classify tasks into three attainability levels:
\begin{itemize}
    \item \textbf{Fully attainable:} All task objectives can be achieved through one or more valid execution paths, potentially after satisfying explicit prerequisites.
    \item \textbf{Mostly attainable:} Most objectives are achievable while a minor part remains unattainable or relies on subjective completion criteria.
    \item \textbf{Unattainable:} Major objectives cannot be fulfilled because they fall outside the app's actual capabilities, impose unreasonable fine-grained constraints, or depend on unsatisfiable prerequisites.
\end{itemize}
We select fully attainable and mostly attainable tasks as seed tasks.
Over time, app updates or live environment shifts may also cause previously fully attainable tasks to become mostly attainable or unattainable.

\paragraph{Large-scale task imitation.}
Because manual authoring is costly and limited in throughput, we use proprietary LLMs to expand verified seed tasks into large query pools while preserving task attainability as much as possible.
The imitation process follows two complementary strategies:
\begin{itemize}
    \item \textbf{Condition replacement and deletion:} Seed tasks often specify fine-grained parameters to clarify intent and raise difficulty. During imitation, substituting selected arguments with alternative values broadens entity coverage, while intentionally deleting individual parameters creates underspecified requests that train the agent to ask the user for clarification when needed.
    \item \textbf{Expression style variation:} Manually written seeds tend to be formal, explicit, or even structured as step-like lists of requirements, whereas real users phrase requests informally. We therefore instruct LLMs to rewrite seed queries into natural, everyday conversational language without altering their underlying objectives.
\end{itemize}

\subsubsection{Real-Device Collection and Data Flywheel}

In real-world mobile GUI execution, a user issues a natural-language instruction, and the agent repeatedly observes screenshots, generates reasoning and actions, and executes the actions until it terminates the task or reaches a step limit.
This interaction sequence defines a \emph{trajectory}, which serves as the standard unit for data collection.

\paragraph{Real-world trajectory collection.}
Collecting interaction trajectories from real applications is essential for capturing the diversity and evolving nature of mobile GUI interactions:
\begin{itemize}
    \item \textbf{Operational diversity:} Network fluctuations, CAPTCHAs, verification codes, and dynamic pop-ups introduce diverse interaction scenarios that the agent must handle during real-world execution.
    \item \textbf{UI and workflow timeliness:} Commercial applications continuously update their interface layouts, navigation entries, and interaction flows. Collecting trajectories from real applications helps keep training data aligned with these changes.
\end{itemize}
To support large-scale trajectory collection under authentic operating conditions, we deploy more than 100 real applications across over 20 physical Android devices.
Each device is equipped with a verified eSIM card to support account login and authentication, while selected accounts maintain realistic usage histories required by complex multi-step tasks.

\paragraph{Harness-aware collection and self-evolving data flywheel.}

\begin{figure}[h]
    \centering
    \includegraphics[width=\linewidth]{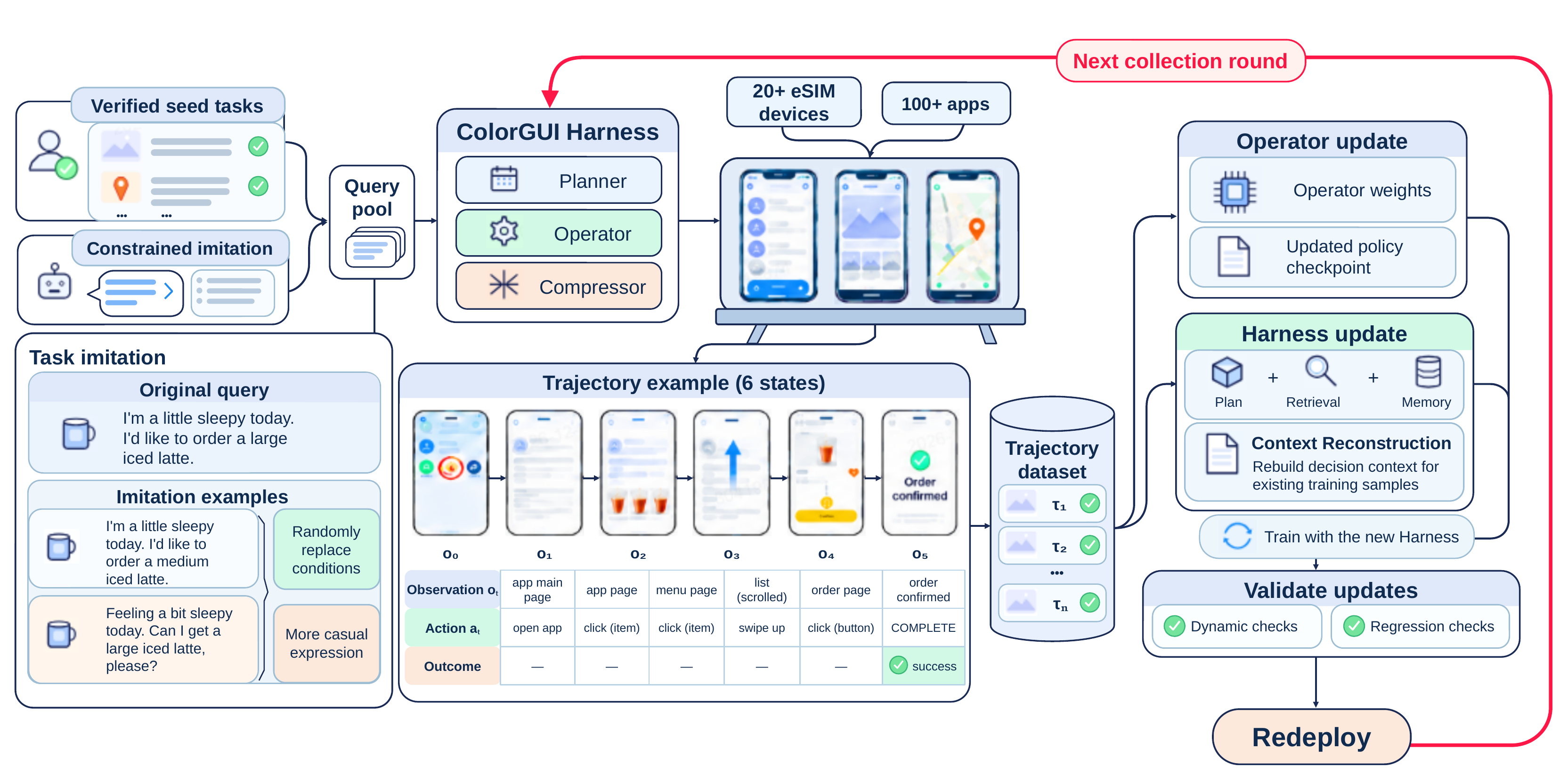}
   
    \caption{Harness-aware trajectory collection and self-evolving data flywheel. Query pools constructed through manual seed authoring and LLM imitation drive trajectory collection on real devices. The collected trajectories support subsequent post-training, while iterative updates to the Operator and Harness enable higher-quality data collection in subsequent rounds.}
    \label{fig:data_collection_flywheel}
\end{figure}

At inference time, the Harness assembles the decision context $c_t$ for the Operator.
To maintain consistency between training and inference, we use the same ColorGUI Harness for trajectory collection, recording the decision context $c_t$, Operator response $y_t$, and final control action $a_t$ at each step.
As the Operator improves, it can solve more challenging tasks and generate higher-quality trajectories.
These trajectories, in turn, provide better training data for further improving the Operator, forming a self-evolving data flywheel as illustrated in Figure~\ref{fig:data_collection_flywheel}.
The flywheel operates through two update paths:
\begin{itemize}
    \item \textbf{Operator update (fixed Harness):} When a new Operator checkpoint passes both dynamic testing and regression testing, it replaces the previous Operator for subsequent trajectory collection.
    \item \textbf{Harness update:} When a new Harness version is released, existing training samples are reconstructed under the updated Harness and used to retrain the Operator. Once the resulting Operator passes dynamic testing and regression testing, the updated Operator and Harness are deployed together for subsequent trajectory collection.
\end{itemize}

\subsection{Semi-Automatic Trajectory Annotation}
\label{sec:data_annotation}

Once trajectories are collected from the query pools, we first categorize them according to their termination conditions: a trajectory is marked terminated if the agent emits a termination signal within the maximum step budget, and budget-exhausted if it reaches the step limit without terminating.
Budget exhaustion primarily arises from three sources:
\begin{itemize}
    \item \textbf{Task difficulty:} The most frequent cause, especially on long-horizon cross-app workflows that exceed the current policy's capability.
    \item \textbf{Environmental factors:} Runtime interface anomalies, third-party anti-automation detection that blocks or logs out accounts for security reasons, or missing task prerequisites.
    \item \textbf{Unattainable imitated tasks:} Even when seed tasks are verified, LLM misunderstandings, ambiguous prompts, or hallucinations during imitation can produce unsolvable queries.
\end{itemize}
In practice, we discard budget-exhausted trajectories to focus annotation efforts on runs that are more likely to provide reliable supervision.

\paragraph{Automatic trajectory filtering.}
To reduce manual annotation cost, we deploy an automatic filtering stage powered by strong proprietary VLM APIs, such as Gemini, Seed, and GPT models, with curated prompts to identify perfect trajectories before human review:
\begin{itemize}
    \item \textbf{Outcome Reward Model:} Evaluates the overall trajectory outcome as a binary signal ($0$ or $1$), checking sub-objective completion, fine-grained constraint satisfaction, and final application state consistency. Because it focuses on overall outcome rather than step efficiency, the ORM tolerates redundant intermediate steps.
    \item \textbf{Process Reward Model:} Applies much stricter step-by-step scrutiny from the start of the trajectory, checking whether the intended UI elements are interacted with accurately, whether search inputs align with memory, and whether each action is reasonable.
The evaluation proceeds until the first incorrect action is identified, which we define as the breakpoint.
\end{itemize}
Every terminated trajectory passes through both models.
Only when the ORM outputs a positive outcome and the PRM finds zero erroneous steps is the trajectory automatically classified as a perfect trajectory, bypassing manual annotation.
The remaining trajectories undergo manual review and correction.

\paragraph{Manual step-level annotation.}
Trajectories that do not pass automatic filtering undergo a three-step annotation procedure:
\begin{enumerate}
    \item \textbf{Step 1: Discarding invalid trajectories.} 
Annotators first discard trajectories that provide little useful training signal, such as those that terminate prematurely due to environmental exceptions or repeated unsuccessful attempts.

\item \textbf{Step 2: Marking breakpoints.}
Annotators inspect each remaining trajectory sequentially from the first step to identify its breakpoint, if any.
Successful trajectories without a breakpoint are considered perfect trajectories, and those containing a breakpoint are considered flawed trajectories.
For flawed trajectories, all steps before the breakpoint are verified as correct, while subsequent steps require further examination due to potential error propagation.

\item \textbf{Step 3: Revising incorrect steps.}
Perfect trajectories and the valid prefixes of flawed trajectories enter the raw training dataset directly.
For flawed trajectories, annotators provide reference actions for the corresponding decision contexts $c_t$ while preserving the original interaction history and observations.
Specifically, we perform two targeted forms of revision:
    \begin{itemize}
    \item Revision of breakpoints: Annotators investigate the breakpoint, often reproducing the interaction history on a real device.
    Among valid alternative actions, annotators select the most convenient and reasonable corrective action to construct failure-localized training examples.
        \item Revision of reflections: Because no agent acts flawlessly at every step, robust deployment requires recovering after errors have already entered the history. Annotators therefore continue reviewing steps after the breakpoint and supply corrective actions conditioned on the erroneous history, enhancing reflection and recovery capabilities.
    \end{itemize}
\end{enumerate}

\begin{figure}[t]
    \centering
    \includegraphics[width=\linewidth]{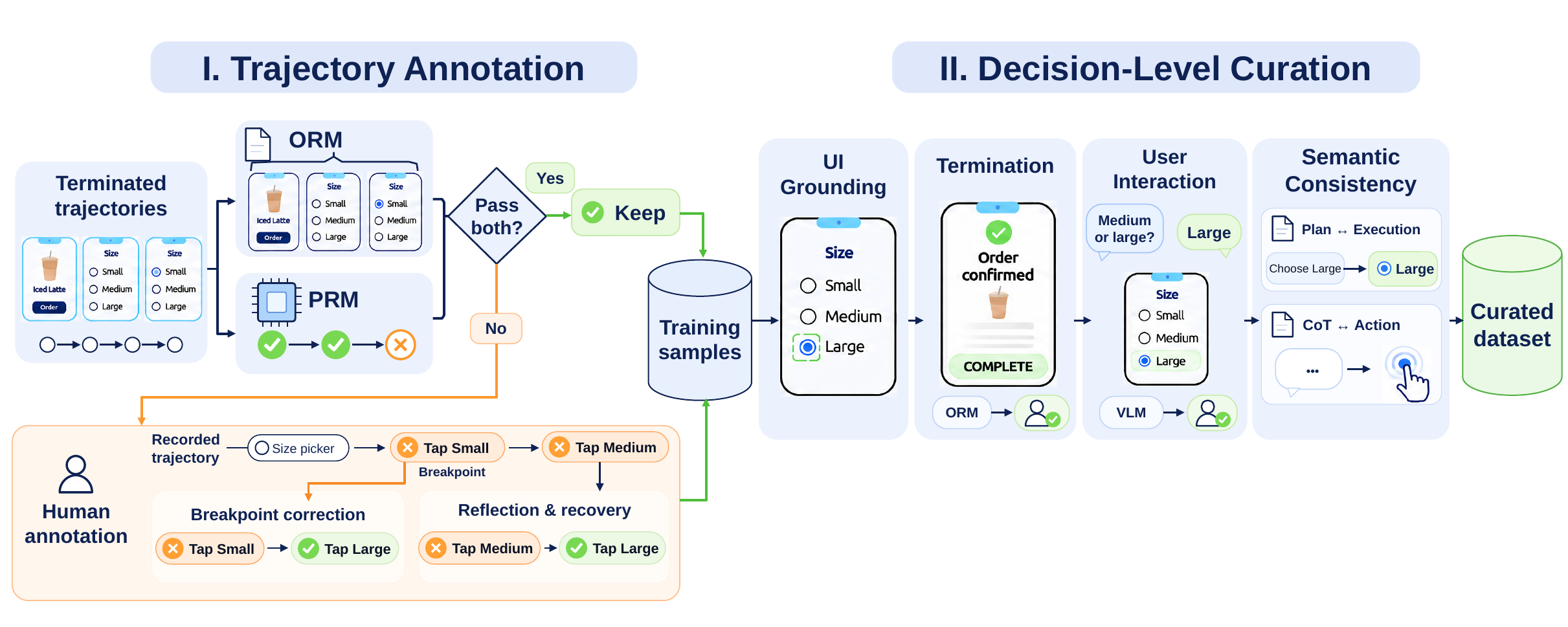}
\caption{Semi-automatic trajectory annotation and decision-level data curation. In the first stage, terminated trajectories undergo automatic filtering and targeted manual annotation to establish step-level supervision. In the second stage, the resulting samples are further curated to enhance grounding supervision, refine critical decisions, and improve semantic consistency.}
    \label{fig:data_annotation_curation}
\end{figure}

We therefore assess both the overall task outcome and the quality of individual steps through a combination of automatic filtering and manual annotation, as illustrated in Figure~\ref{fig:data_annotation_curation}, with concrete annotation examples available in our \href{https://github.com/MadeAgents/ColorGUI}{\textit{Annotation and Evaluation Trajectory Examples}}.

\subsection{Decision-Level Data Curation}
\label{sec:data_curation}

While trajectory annotation establishes reference actions for individual decision contexts $c_t$, these annotations may still provide insufficient supervision for reward computation or contain subtle semantic inconsistencies.
We therefore perform further data curation through UI grounding and deep data cleansing, as illustrated in Figure~\ref{fig:data_annotation_curation}.

\paragraph{UI grounding.}
Consistent with everyday smartphone usage, \texttt{click} is the most frequently invoked action type.
Manual annotation verifies or corrects a click coordinate $(u,v)$, but a single coordinate does not capture the full interactive region of the target UI element, limiting its usefulness for localization rewards during offline RL.
Given each annotated click coordinate $(u,v)$ and its corresponding screenshot $o_t$, we use Qwen3-VL-235B-A22B-Instruct~\cite{qwen3vl} to localize the full effective interactive region and predict its bounding box $[u_1,v_1,u_2,v_2]$.
The predicted bounding box is then rendered onto the original screenshot and subjected to multiple VLM-based visual checks to verify whether it accurately covers the intended interactive region.
The verified bounding boxes provide region-level grounding supervision for the pointing rewards.

\paragraph{Deep data cleansing.}
Even after careful manual annotation, subtle errors can persist due to two factors: (1) annotation inconsistency, where different annotators may disagree on the correctness of actions in ambiguous interaction scenarios, (2) omission of semantic content, where annotators focus primarily on goals, screenshots, and executed actions while overlooking flaws in Harness outputs or CoT reasoning.

Among all action types, task termination and user interaction are particularly critical to reliability and user experience.
Incorrect termination decisions can leave task objectives unmet or introduce unintended state changes after task completion.
Failing to request user interaction when necessary introduces safety risks, whereas requesting it too often interrupts users unnecessarily.
We therefore apply two specialized cleansing procedures:
\begin{itemize}
    \item \textbf{Termination refinement:} Every \texttt{terminate} step, including those added during manual revision, is re-evaluated by a multi-model ORM ensemble using GPT and Gemini models. If any model disagrees with the termination decision, the sample is routed back to annotators for manual verification.
    \item \textbf{User interaction augmentation:} To identify overlooked scenarios requiring user interaction, proprietary VLMs scan other execution steps to determine whether user clarification or manual intervention is needed, such as ambiguous task requirements. Corresponding \texttt{call\_user} or \texttt{take\_over} actions are proposed for manual review.
\end{itemize}

Beyond these specialized procedures, we further examine the semantic consistency of the remaining samples, focusing on two types of contradictions:
\begin{itemize}
    \item \textbf{Plan--execution contradiction:} The executed action conflicts with the task objectives or constraints specified in the plan $P$.
    \item \textbf{CoT--action contradiction:} The CoT conflicts directly with the emitted action. For example, the CoT states an intention to activate the search field while the action clicks the back button.
\end{itemize}

\subsection{Online RL Task Collection and Verification}

\label{sec:online_rl_data}

Unlike offline single-step RL, which optimizes model responses using pre-collected interaction contexts without continuing application execution, online RL requires executable tasks that support multi-step interaction and outcome-based feedback. 
This places additional demands on data construction, requiring verifiable task outcomes and repeatable execution conditions, including reproducible initialization and reliable state restoration, which are difficult to guarantee in real-world applications.

We categorize online RL tasks into three types based on their objectives and ground-truth characteristics: \textit{static QA}, \textit{dynamic QA}, and \textit{execution}. 
Static QA tasks have ground-truth answers that remain stable over a period of time and can therefore be determined before training. 
In contrast, dynamic QA tasks involve answers that change with application data or user activity, requiring ground truth to be determined from the current application state rather than fixed across rollouts.
Execution tasks require agents to perform state-changing operations within the application, with success determined by whether the resulting application state satisfies the requested outcome.
These task types pose different challenges for ground-truth construction and outcome verification.
Even for static QA, maintaining stable ground-truth answers becomes challenging as the task collection expands: suitable questions become harder to construct, and changes in application content or functionality may invalidate existing answers and verifiers. Dynamic QA and execution tasks introduce additional dependencies on application state, requiring access to current data or post-execution outcomes that may not be observable through the GUI alone.

To address these challenges, we construct our online RL dataset using both real applications and controllable mock apps.
As illustrated in Table~\ref{tab:online_rl_task_types}, static QA tasks are collected from both environments, while dynamic QA and execution tasks leverage the controllable application states and verification mechanisms of mock apps described in Section~\ref{sec:infra:mockapp}.
Our current collection comprises approximately 1.5K tasks across 27 real applications and 12 mock apps. The pipeline prioritizes diverse, verifiable interaction scenarios that complement existing training data, and can be progressively expanded as new environments and verifiers become available.

\begin{table}[t]
    \centering
    \small

    \begin{tabularx}{\linewidth}{@{}lccX@{}}
        \toprule
        Task Type & Real Apps & Mock Apps & Example Instruction \\
        \midrule
        Static QA
        & $\checkmark$ & $\checkmark$
        & In 12306, how many steps are listed in the high-speed rail parcel delivery guide? \\
        \addlinespace
        Dynamic QA
        & -- & $\checkmark$
        & On Xiaohongshu, how many comments have I posted in the past 12 hours? \\
        \addlinespace
        Execution
        & -- & $\checkmark$
        & On Xiaohongshu, publish a post with six photos and pin it to my profile. \\
        \bottomrule
    \end{tabularx}
        \caption{Online RL task categories and environment coverage.}
            \label{tab:online_rl_task_types}

\end{table}

Reliable outcome verification is essential for online RL, as the reward must reflect whether the agent successfully completes the task rather than merely producing plausible actions. 
We therefore adopt different verification strategies according to the availability of ground truth. 
For static QA, reference answers are predefined, while for dynamic QA, ground-truth answers are obtained through task-specific queries over the current application state. Both QA types use semantic matching to evaluate agent responses against their respective reference answers. For execution tasks, programmatic verifiers inspect the resulting application state to determine whether the requested outcomes are achieved. Regardless of the task type, the verifier returns a binary outcome $z_i \in \{0,1\}$ for each trajectory $i$, which serves as the basis for trajectory-level reward computation.

\section{Post-Training}

\label{sec:post_training}

Our RL training consists of two complementary stages: offline RL and online RL. Offline RL optimizes the Operator through reward-based comparisons of candidate responses generated from pre-collected interaction contexts, without requiring additional application execution. 
However, as training is limited to the collected contexts, certain interaction scenarios and states encountered during actual execution remain unexplored.
To address this limitation, online RL performs complete task rollouts on real Android devices running both real applications and controllable mock apps, jointly optimizing the Operator and Compressor through trajectory-level feedback for long-horizon task execution.

\begin{figure*}[t]
    \centering
    \includegraphics[width=\textwidth]{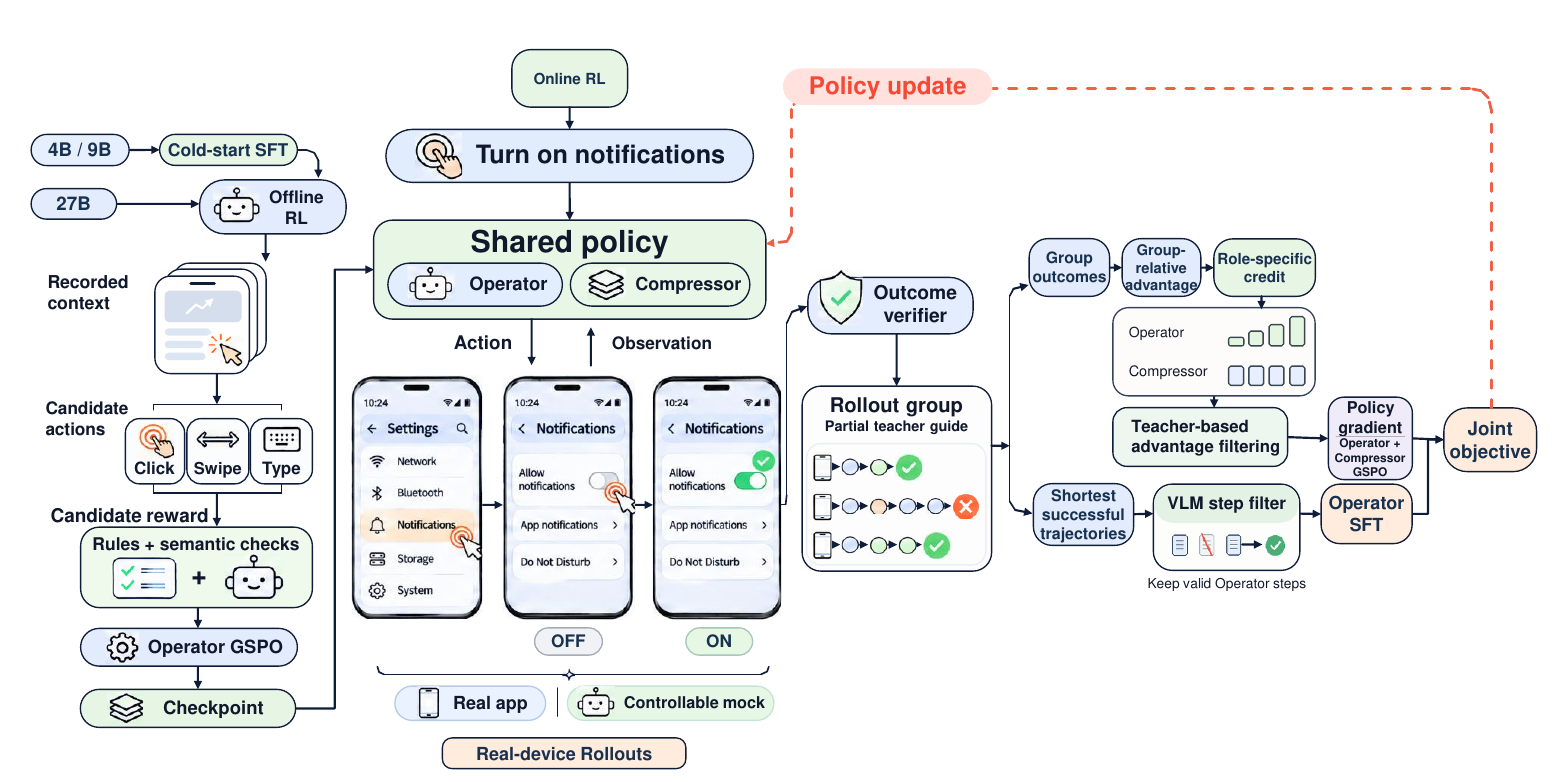}
    \caption{Overall post-training framework of ColorGUI.
    Following initialization based on model capabilities, decision-level offline RL improves the Operator's decision quality using recorded interaction contexts, while online RL jointly optimizes the Operator and Compressor through real-device rollouts and outcome-based feedback to improve long-horizon task execution.}

    \label{fig:post_training_framework}
\end{figure*}

As illustrated in Figure~\ref{fig:post_training_framework}, we adopt different training strategies according to the capabilities of the initial models.
Specifically, smaller models first undergo cold-start SFT to establish basic GUI interaction capabilities and tool-use protocols, while the 27B model directly enters offline RL without this initialization stage.
This distinction is based on the initial capabilities of each model rather than model scale alone.

\subsection{Offline Reinforcement Learning}
\label{sec:offline_rl}

\subsubsection{Overview}

SFT provides an effective initialization for GUI agents by teaching interaction patterns, visual grounding, and tool-use protocols from demonstrations. 
However, maximizing the likelihood of reference responses does not explicitly distinguish the quality of alternative decisions, particularly when multiple actions are acceptable or error recovery is required. 
RL addresses this limitation by optimizing model responses based on reward feedback, but collecting complete interaction trajectories incurs substantial execution costs and requires reliable outcome verification.

We therefore introduce decision-level offline RL to optimize the Operator using recorded interaction contexts collected by the data pipeline in Section~\ref{sec:offline_rl_data}.
For each recorded context, the policy generates multiple candidate responses and learns from their relative quality, assessed through verifiable action rewards and group-wise semantic judgments.
This enables reward-based optimization of individual decisions, avoiding costly app interactions and difficult state restoration.

\subsubsection{Training Samples from the Data Flywheel}

\begin{figure*}[t]
    \centering
    \includegraphics[width=\textwidth]{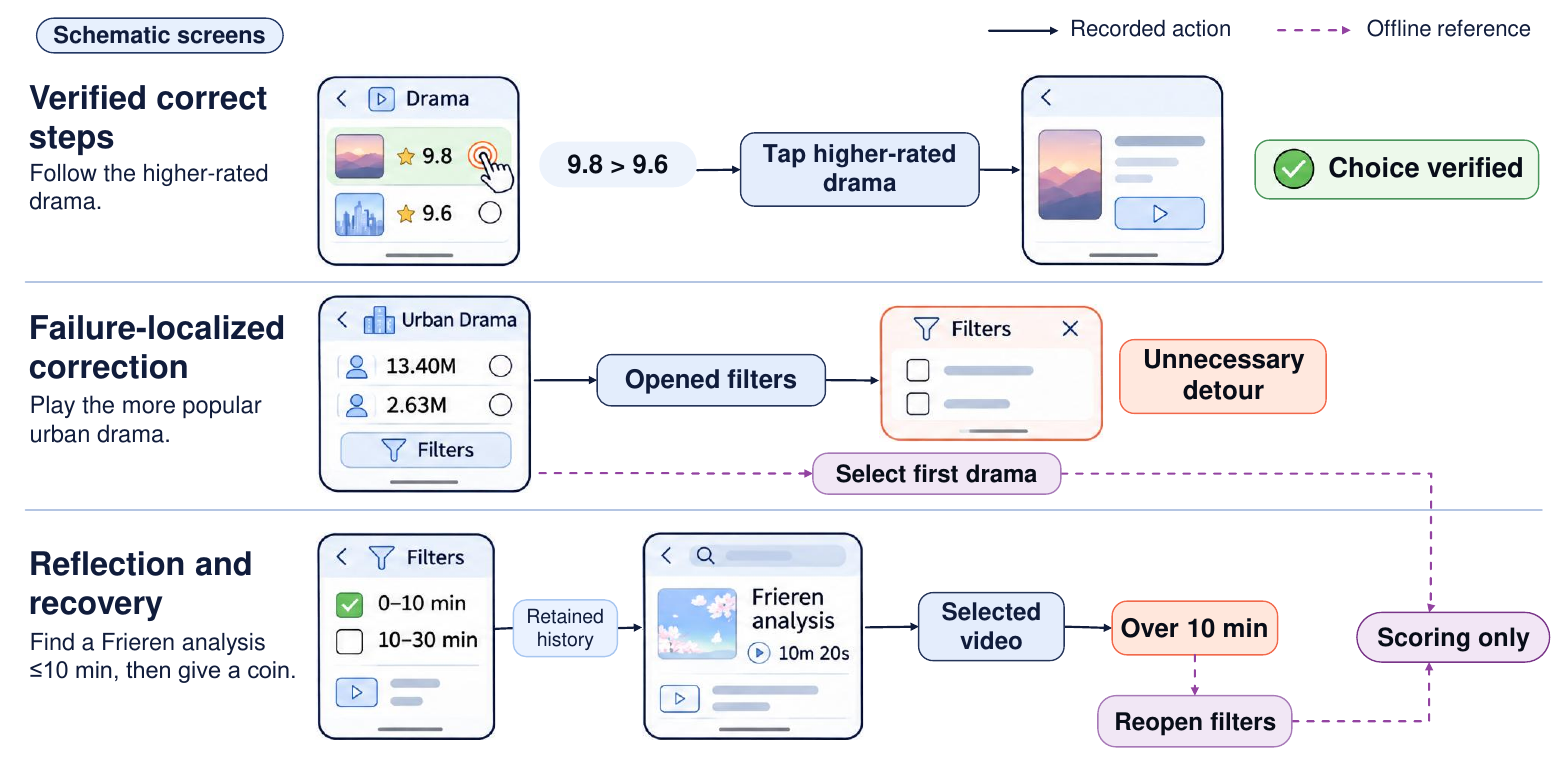}
    \caption{Three types of offline RL training examples derived from annotated GUI trajectories: verified correct steps, failure-localized correction, and reflection and recovery. Solid arrows illustrate recorded interaction paths, while dashed arrows denote reference corrections used only for reward evaluation.}
    \label{fig:offline_rl_samples}
\end{figure*}

The data pipeline described in Section~\ref{sec:data_pipeline} provides decision-level training examples derived from verified steps and annotated corrections of GUI interaction trajectories.
These examples cover three complementary scenarios: normal execution, correction at the point of error, and recovery from erroneous interaction histories, as illustrated in Figure~\ref{fig:offline_rl_samples}.

\paragraph{Verified Correct Steps.}

Verified correct steps are extracted from both perfect trajectories and the correct portions of flawed trajectories. 
Each example pairs the recorded interaction context with an appropriate next action, providing reference supervision for action selection, visual grounding, argument generation, and adherence to the tool protocol.

\paragraph{Failure-localized Examples.}

For flawed trajectories, we use the annotated reference actions at their breakpoints to construct failure-localized examples.
These examples focus on improving decisions at the point where the agent deviates from an appropriate execution path, while preserving verified steps before the error as valid training data. 

\paragraph{Reflection and Recovery Examples.}

Beyond correcting individual mistakes, we construct recovery examples from trajectories in which the agent continues interacting after an incorrect action. 
By preserving the erroneous interaction history and resulting observations, these examples enable the Operator to recognize previous mistakes and select appropriate recovery actions based on the current application state.

\paragraph{Data Quality and Leakage Prevention.}
We exclude examples with corrupted observations, inconsistent temporal ordering, or unreliable action records, while retaining well-documented errors that support correction and recovery training. 
To prevent information leakage, policy inputs contain only information available at the corresponding decision step, whereas reference corrections and retrospective annotations are reserved for reward computation.

\subsubsection{Candidate Generation and Reward Design}

During offline RL, we optimize only the Operator while keeping the Planner, Compressor, and overall Harness structure unchanged. For each recorded decision context $c_t$, the sampling policy generates a group of $G$ candidate responses:

\begin{equation}
y_t^{(i)} \sim \pi_{\theta_{\mathrm{old}}}^{\mathrm{op}}(\cdot \mid c_t),
\qquad i=1,\ldots,G.
\end{equation}

Each candidate response consists of reasoning text and a proposed tool action, with all candidates in the group sharing the same decision context.
Since these actions are not executed in the application, we evaluate their quality using rule-based checks of action correctness and output format, together with group-wise semantic judgments based on the available interaction context and reference annotations.

\paragraph{Rule-based Rewards.}

We first evaluate candidate responses using action-specific verification rules and output-format checks, with the rule-based reward defined as
\begin{equation}
r_{\mathrm{rule},i}
=
0.8\,r_{\mathrm{action},i}
+
0.2\,r_{\mathrm{format},i}.
\label{eq:offline_rule_reward}
\end{equation}
The format reward evaluates whether the generated tool call follows the required output schema, including valid action types and parameter structures, while the action reward measures correctness according to the action type and available reference annotations:
\begin{itemize}
    \item \textbf{Click and long press:}
    whether the predicted position falls within an annotated target region.

    \item \textbf{Text entry:}
    whether the generated text satisfies the input requirement and, when applicable, targets the correct input field.

    \item \textbf{Swipe:}
    whether the predicted direction agrees with the intended interaction.

    \item \textbf{Other tool actions:}
    whether the selected targets, action types, and required arguments satisfy the corresponding reference conditions.
\end{itemize}

For pointing actions, we use annotated target bounding boxes rather than requiring exact coordinate matching, allowing different positions within the same valid interaction region to receive localization credit. 
The localization reward is computed based on distance within the target region, while positions outside it receive no localization credit.
When image scaling augmentation is applied, action coordinates and bounding boxes are transformed consistently to preserve their alignment with the screenshot.

These rule-based checks provide direct supervision for verifiable action properties, but may not fully capture the acceptability of alternative decisions, particularly in recovery scenarios where multiple corrective actions can be valid.

\paragraph{Group-wise Semantic Evaluation.}

To complement rule-based rewards, we employ an LLM judge that evaluates candidate responses jointly, conditioned on the task, interaction history, observations, Plan, Memory, and reference annotations.
Rather than requiring exact agreement with a single reference action, the evaluation allows alternative but valid interaction strategies to receive semantic credit.
The judge assigns each candidate a semantic score $s_i\in[0,1]$ based on the following criteria:

\begin{itemize}
    \item \textbf{Action acceptability:}
    whether the proposed action is appropriate for the current task and interface.

    \item \textbf{Evidence consistency:}
    whether the reasoning and claims about previous execution results are supported by the observed interaction history.

    \item \textbf{Reflection and recovery:}
    whether the response recognizes errors or ineffective repetitions and proposes an appropriate corrective action when necessary.

    \item \textbf{State confirmation:}
    whether claims of task progress or completion are justified by the available observations and execution evidence.
\end{itemize}

\paragraph{Judge Reliability.}

Since LLM-based judgments can be sensitive to candidate ordering and ambiguous evidence, we randomize candidate order across repeated evaluations and validate that each candidate receives a score within the specified range. 
When evaluations are inconsistent or lack sufficient evidence, we attenuate or exclude the semantic feedback rather than treating uncertain judgments as incorrect actions.

\paragraph{Reward Composition.}

We combine rule-based rewards with relative semantic feedback to obtain the final reward for each candidate. Let
\begin{equation}
\bar{s}=\frac{1}{G}\sum_{j=1}^{G}s_j
\end{equation}
denote the mean semantic score within a candidate group. The semantic contribution is computed as a bounded bonus:
\begin{equation}
b_i =
\operatorname{clip}
\left(
\eta(s_i-\bar{s}),
-b_{\max},
b_{\max}
\right),
\label{eq:offline_semantic_bonus}
\end{equation}
where $\eta$ controls the contribution of semantic feedback and $b_{\max}>0$ bounds its magnitude. The final reward is
\begin{equation}
r_i =
r_{\mathrm{rule},i}+b_i.
\label{eq:offline_combined_reward}
\end{equation}

\subsubsection{Policy Optimization with GSPO}

We adopt GSPO~\cite{zheng2025gspo} to optimize the Operator using the combined rewards in Eq.~\ref{eq:offline_combined_reward}.
For each candidate group, rewards are normalized to obtain relative advantages:
\begin{equation}
A_i =
\frac{r_i-\bar{r}}
{\sigma_r+\epsilon_{\mathrm{norm}}},
\label{eq:offline_advantage}
\end{equation}
where $\bar{r}$ and $\sigma_r$ denote the group reward mean and standard deviation, and $\epsilon_{\mathrm{norm}}>0$ ensures numerical stability.
GSPO computes a length-normalized sequence-level importance ratio for each candidate:
\begin{equation}
\rho_i(\theta)
=
\left(
\frac{
\pi_\theta^{\mathrm{op}}(y_t^{(i)}\mid c_t)
}{
\pi_{\theta_{\mathrm{old}}}^{\mathrm{op}}(y_t^{(i)}\mid c_t)
}
\right)^{1/|y_t^{(i)}|},
\label{eq:offline_ratio}
\end{equation}
where $|y_t^{(i)}|$ denotes the response token length, and $\theta_{\mathrm{old}}$ corresponds to the policy that generates the current candidate group rather than the policy that originally collected the GUI trajectory.
The Operator is then optimized by maximizing the clipped objective:
\begin{equation}
\mathcal{J}_{\mathrm{GSPO}}(\theta)
=
\mathbb{E}
\left[
\frac{1}{G}\sum_{i=1}^{G}
\min\left\{
\rho_i(\theta)A_i,\,
\operatorname{clip}
\left(
\rho_i(\theta),
1-\epsilon_{\mathrm{clip}},
1+\epsilon_{\mathrm{clip}}
\right)A_i
\right\}
\right],
\label{eq:offline_gspo}
\end{equation}
where $\epsilon_{\mathrm{clip}}$ specifies the clipping range, and the expectation is over recorded decision contexts and candidate groups sampled from $\pi_{\theta_{\mathrm{old}}}^{\mathrm{op}}$.

\subsection{Online Reinforcement Learning}
\label{sec:online_rl}

While offline RL corrects individual decisions, optimizing long-horizon behaviors such as tracking progress across screens, carrying facts between pages, and deciding when to stop requires learning signals from complete task interactions.
We therefore continue training the policy online on real Android devices, using verified trajectory outcomes to jointly optimize the Operator and Compressor.

% ---------------------------------------------------------------------------
\subsubsection{Rollout with Plans and Visual Memory}
\label{sec:online_rl_rollout}
While online RL follows the core interaction mechanism of the ColorGUI Harness, we introduce training-specific adaptations to facilitate automated verification and improve overall task execution.
For each task $x$, we sample a group of $N$ trajectories using the asynchronous execution infrastructure illustrated in Figure~\ref{fig:infrastructure}.
During every rollout, a single policy $\pi_\theta$ plays three roles, written $\pi_\theta^{\mathrm{plan}}$, $\pi_\theta^{\mathrm{mem}}$, and $\pi_\theta^{\mathrm{op}}$ for the Planner, Compressor, and Operator, respectively:

\begin{align}
P   &= \pi_\theta^{\mathrm{plan}}(x),
\label{eq:plan}\\[4pt]
m_t &=
\begin{cases}
\tilde m_t & \text{if } \tilde m_t \text{ is valid},\\
m_{t-1}    & \text{otherwise},
\end{cases}
\qquad
\tilde m_t\sim\pi_\theta^{\mathrm{mem}}\!\left(\cdot \mid x, P, m_{t-1}, h_t, o_{t-1}, o_t\right),
\label{eq:memory}\\[4pt]
y_t &\sim \pi_\theta^{\mathrm{op}}\!\left(\cdot \mid x, P, \bar o_{t-1}, o_t, h_t, m_t\right).
\label{eq:operator}
\end{align}

As defined in Eq.~\ref{eq:plan}, the Planner greedily decodes an ordered list of subgoals $P$ once per group, providing a shared plan for all $N$ trajectories.
As each trajectory unfolds, the agent observes the current screenshot $o_t$ alongside the previous screenshot $\bar{o}_{t-1}$ annotated with the executed action, while $h_t$ retains a short history of recent thoughts, actions, and notes.
Using this evolving context together with the task, plan, and previous memory $m_{t-1}$, the Compressor proposes an updated memory $\tilde{m}_t$, which becomes $m_t$ only if it passes the validity check defined in Eq.~\ref{eq:memory}, starting from $m_0=\varnothing$.
The Operator then generates a response $y_t$ containing a thought and a proposed action based on the current observations, interaction history, plan, and memory $m_t$, as described in Eq.~\ref{eq:operator}.
Each trajectory of $T$ steps thus produces $T$ Operator responses and $T-1$ Compressor responses for training, while the shared plan serves only as context.

To ensure that memory reflects actual execution rather than the Operator's intentions, the Compressor compares consecutive screenshots $o_{t-1}$ and $o_t$, recording an action as successful and marking a subgoal as completed only when supported by visual evidence.
To facilitate automatic validation of memory updates, online RL adopts a more structured memory format than that used in the deployment Harness, comprising six fields: \emph{screen change}, \emph{result of the last action}, \emph{current state}, \emph{confirmed progress}, \emph{key facts}, and \emph{pending}.
To prevent invalid memory updates from corrupting subsequent decisions, we verify that each candidate memory $\tilde{m}_t$ contains all six fields, satisfies the length limit, and does not copy the Operator's output format.
As defined in Eq.~\ref{eq:memory}, only candidates that pass these checks replace the previous memory.

To improve the Operator's stopping decisions, we occasionally append a completion-check instruction to its prompt at later steps of a rollout.
This encourages the Operator to reassess all task conditions and either terminate or continue working on unmet requirements, providing more opportunities to learn from outcome-based feedback.

% ---------------------------------------------------------------------------
\subsubsection{Outcome Return and Group Selection}
\label{sec:online_rl_return}

Each finished trajectory is checked by the verifier described in
Section~\ref{sec:online_rl_data}, which provides a binary success signal for computing the trajectory return.
Let $z_i\in\{0,1\}$ be the verification result of trajectory $i$, and let $T_i$ be its number of steps.
The trajectory return and the group-relative advantage are
\begin{align}
R_i &= z_i\,(1 - c\,T_i),
\label{eq:return}\\[4pt]
A_i &= \frac{R_i - \operatorname{mean}_{j\le N} R_j}{\operatorname{std}_{j\le N} R_j + \epsilon},
\label{eq:advantage}
\end{align}
where $c$ is a per-step cost and $\epsilon$ is a small constant for numerical stability.
The step cost is charged to successful trajectories only, so it ranks successes by efficiency without favoring a quick wrong answer over a longer attempt.

To focus optimization on groups that distinguish successful and unsuccessful executions, we retain only groups containing both outcomes.
Since long-horizon GUI rollouts are computationally expensive and only mixed groups contribute to training, we prioritize tasks that are more likely to produce both successful and unsuccessful trajectories.
For each task, we initialize its success-rate estimate $p$ from 12 preliminary rollouts and update it using recent rollout outcomes throughout training.
When its turn comes in an epoch, the task is sampled with probability
\begin{equation}
q_{\mathrm{keep}}(p)=\max\!\Bigl(q_{\min},\;
\frac{1-p^{N}-(1-p)^{N}}{1-2^{1-N}}\Bigr),
\label{eq:curriculum}
\end{equation}
where the second term estimates the probability that $N$ independent attempts are neither all successful nor all unsuccessful, normalized by its maximum at $p=1/2$.
Tasks that the policy almost always solves or almost always fails are thus run less often, while the floor $q_{\min}$ keeps every task in the pool.

% ---------------------------------------------------------------------------
\subsubsection{Role-Specific Credit Assignment}
\label{sec:online_rl_credit}

The verifier scores a whole trajectory, whereas the policy is updated on individual responses, so the trajectory advantage $A_i$ must be distributed over the responses that produced it.
Instead of assigning $A_i$ unchanged to every response, we distribute it across the steps of each role:
\begin{align}
A^{\mathrm{op}}_{i,t} &= w_{i,t}\,A_i,
\qquad
w_{i,t}=\frac{\exp\!\bigl(\beta\,t/(T_i-1)\bigr)}{\sum_{u=0}^{T_i-1}\exp\!\bigl(\beta\,u/(T_i-1)\bigr)},
\label{eq:split_op}\\[4pt]
A^{\mathrm{mem}}_{i,t} &= \frac{A_i}{T_i-1},
\label{eq:split_mem}
\end{align}
where $t=0,\ldots,T_i-1$ for the Operator and $t=1,\ldots,T_i-1$ for the Compressor, and $\beta>0$ controls how strongly the Operator weights favor late steps.
For $T_i>1$, the use of relative position $t/(T_i-1)$ ensures that the last Operator step receives $e^{\beta}$ times the weight of the first step, while normalization ensures that the assigned advantages sum to $A_i$ within each role, regardless of trajectory length.
For $T_i=1$, we set $w_{i,0}=1$, and no Compressor response is generated.
Because the $A_i$ of a group sum to zero, the positive and negative Operator advantages are balanced across trajectories before filtering.

For the Operator, late steps receive larger weights because they determine what to answer and when to stop, directly affecting the task outcome.
Successful and failed trajectories of a group often begin with the same actions, so assigning smaller weights to early steps reduces the influence of later decisions on their reinforcement or penalization.
For the Compressor, we distribute the trajectory advantage evenly across memory updates without imposing a preference for later steps.

A successful outcome does not imply that every step is correct, particularly when the policy struggles to interpret visual changes during interaction.
We therefore introduce a stronger VLM as a teacher, leveraging its superior visual understanding while avoiding reliance on its potentially limited GUI operation capabilities.
The teacher provides visual feedback on action outcomes and memory updates rather than directly prescribing GUI actions.
Since teacher assistance is unavailable during evaluation, we randomly select $k$ trajectories per group for teacher supervision, leaving the remaining trajectories unassisted to maintain consistency with the evaluation setting.
Meanwhile, teacher-assisted trajectories achieve a success rate of 68.8\%, compared with 62.1\% for unassisted trajectories within the same groups, providing additional outcome variation for group-relative learning.
For each selected trajectory, the teacher compares consecutive screenshots to identify Operator responses whose observed results differ from their stated intentions, as well as memory updates that omit or alter confirmed facts without visual evidence.
Flagged responses have their positive advantages set to zero, while negative advantages remain unchanged.
The teacher's visual feedback is also incorporated into subsequent Operator and Compressor prompts to guide the remaining interactions, allowing the policy to internalize the teacher's visual understanding through training without relying on teacher assistance during evaluation.

% ---------------------------------------------------------------------------
\subsubsection{Joint Objective with Filtered Self-Imitation}
\label{sec:online_rl_objective}

Each Operator or Compressor response is one training sequence. Let $y_k$ be a response,
$c_k$ its context, and $\hat A_k$ its advantage after the adjustments of
Section~\ref{sec:online_rl_credit}. We optimize both roles with GSPO, which computes one
length-normalized importance ratio for each response and clips it:
\begin{align}
\rho_k(\theta) &= \exp\!\Bigl(\frac{1}{|y_k|}\sum_{j=1}^{|y_k|}
\log\frac{\pi_\theta(y_{k,j}\mid c_k,y_{k,<j})}{\pi_{\theta_{\mathrm{old}}}(y_{k,j}\mid c_k,y_{k,<j})}\Bigr),
\label{eq:ratio}\\[4pt]
\mathcal{L}^{r}_{\mathrm{GSPO}} &= -\frac{1}{|\mathcal{B}_r|}\sum_{k\in\mathcal{B}_r}
\min\!\bigl(\rho_k\hat A_k,\ \operatorname{clip}(\rho_k,1-\epsilon_{\mathrm{clip}},1+\epsilon_{\mathrm{clip}})\,\hat A_k\bigr),
\label{eq:gspo}
\end{align}
where $\mathcal{B}_r$ is the set of responses of role $r\in\{\mathrm{op},\mathrm{mem}\}$ in the
batch and $\epsilon_{\mathrm{clip}}$ is the clipping range.

Since verified successful trajectories are costly to obtain on real devices, we select the $K$ shortest successful trajectories from each group for filtered self-imitation.
A VLM judge then compares the screens
before and after each action and keeps the steps whose action achieved the intent stated in
the response. On the kept Operator responses we apply a token-level negative log-likelihood
loss $\mathcal{L}^{\mathrm{op}}_{\mathrm{NLL}}$. The three terms are optimized in the same
update:
\begin{equation}
\mathcal{L}=\mathcal{L}^{\mathrm{op}}_{\mathrm{GSPO}}
+\lambda_{\mathrm{mem}}\,\mathcal{L}^{\mathrm{mem}}_{\mathrm{GSPO}}
+\lambda_{\mathrm{SFT}}\,\mathcal{L}^{\mathrm{op}}_{\mathrm{NLL}},
\label{eq:online_total}
\end{equation}
where $\lambda_{\mathrm{mem}}$ and $\lambda_{\mathrm{SFT}}$ control the contributions of Compressor optimization and filtered self-imitation, respectively.

\section{Internal Evaluation Benchmark}
\label{sec:internal_evaluation_Benchmark}

To facilitate reproducible execution and automated verification, open-source GUI benchmarks such as AndroidWorld~\cite{android_world} and MobileWorld~\cite{mobileworld} rely on controlled environments with open-source or simplified applications, predefined states, and controlled data.
These environments differ from commercial applications in functional coverage, UI complexity, and interaction patterns, and do not fully capture the continuous evolution of application interfaces and online content.
Evaluation tasks are typically designed around predefined scenarios rather than collected from naturally occurring user requests, with even user interactions in MobileWorld relying on simulated users.

Strong benchmark performance therefore does not necessarily translate into satisfactory real-world user experience.
For example, BlueLM-GUI~\cite{bluelm_gui} reports that PhoneBuddy outperforms Seed2.1-Pro on AndroidWorld but substantially underperforms it on MobileGUI-VBench.
In our own experiments on MobileWorld, iterative Harness refinement alone improves benchmark performance without any model updates.
Our internal testing of agents that rank highly on public benchmarks reveals similar difficulties in handling everyday user requests.
Even with our own trace-grounded mock apps described in Section~\ref{sec:infra:mockapp}, strong performance on automated validation tasks during online RL does not necessarily translate into satisfactory performance in human evaluation on real commercial applications.

Motivated by these observations, we develop an end-to-end, user-oriented internal evaluation benchmark on real devices.
This framework serves two complementary goals: providing a comprehensive assessment of the agent's real-world capabilities across multiple metrics, and exposing concrete behavioral weaknesses that guide iterative improvements across the Harness, data pipeline, and post-training stages.

\subsection{Formulation of Test Tasks and Evaluation Metrics}
\label{sec:eval_metrics}

Following the same real-device verification standards as seed task authoring, all evaluation tasks are manually formulated by experienced annotators.
The benchmark contains \textbf{1,000 tasks}, including \textbf{more than 100 cross-app tasks}, and spans \textbf{over 80 applications}, including \textbf{9 system-level apps}.

\begin{figure}[t]
    \centering
    \includegraphics[width=\linewidth]{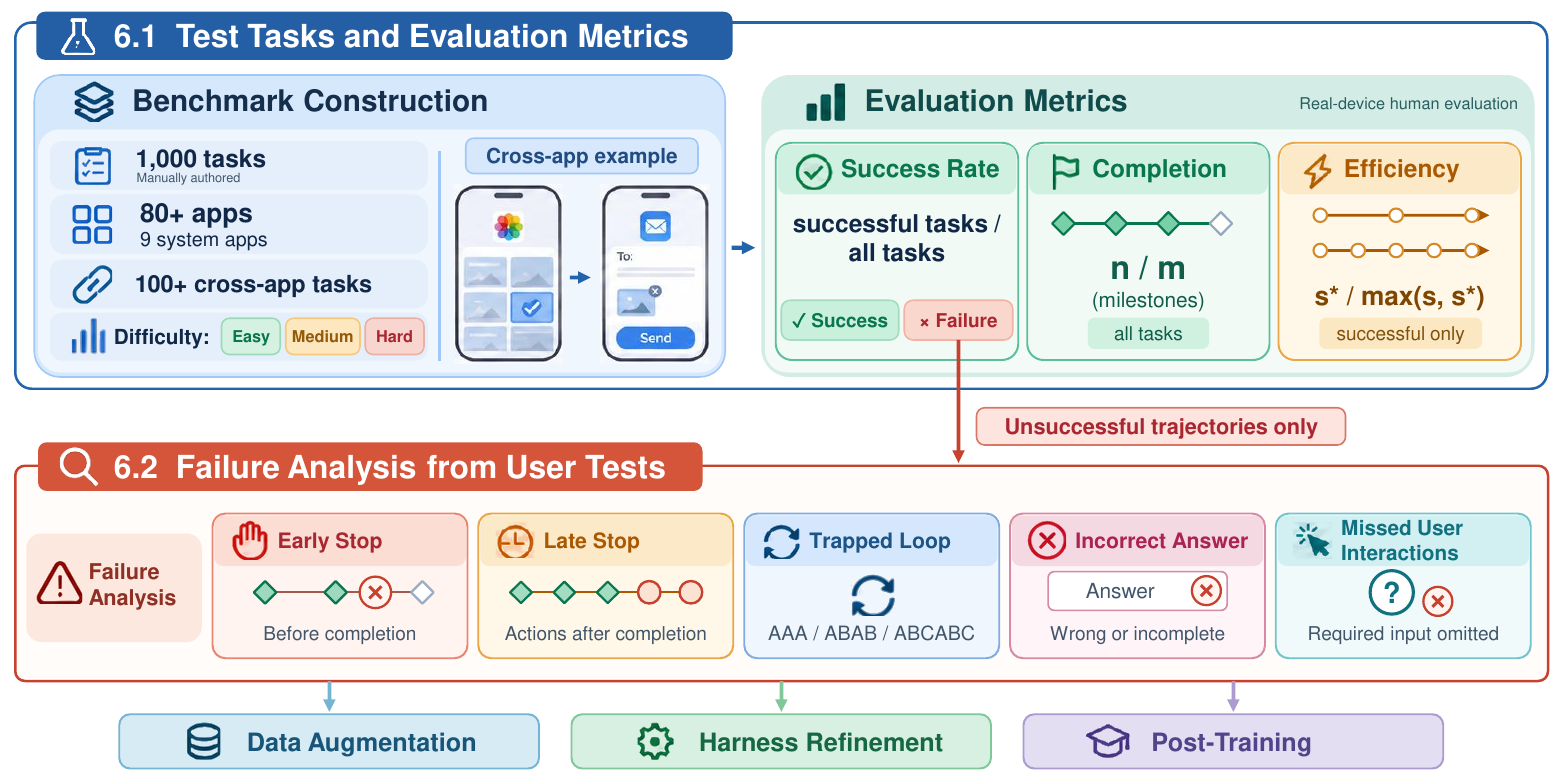}
    \caption{Overview of the internal evaluation benchmark. Diverse real-device tasks are evaluated through Success Rate, Completion, and Efficiency, while structured failure analysis guides iterative improvements to the Harness, data pipeline, and post-training.}
    \label{fig:internal_eval_benchmark}
\end{figure}

To ensure balanced coverage across task complexity, we organize tasks into three difficulty levels: easy, medium, and hard.
The level distribution is carefully controlled so that neither simple single-step tasks nor highly complex workflows dominate the benchmark.
Moreover, because binary task outcomes alone do not capture how far a failed attempt progressed or how directly a successful attempt reached its goal, our benchmark pairs the primary Success Rate metric with two supplementary numerical metrics, as illustrated in Figure~\ref{fig:internal_eval_benchmark}:
\begin{itemize}
\item \textbf{Success Rate:} A task is considered successful only if the agent satisfies all user-requested objectives end-to-end and exhibits none of the failure behaviors described in Section~\ref{sec:eval_failure_analysis}. Success Rate measures the proportion of successful tasks.

    \item \textbf{Completion:} Failed trajectories on the same task often differ substantially in how much progress they make. Annotators therefore define $m$ task-specific milestones representing essential intermediate objectives along the path to completion. Letting $n$ denote the number of milestones achieved by the agent, Completion quantifies partial progress as
    \begin{equation}
        \mathrm{Completion} = \frac{n}{m}.
        \label{eq:eval_completion}
    \end{equation}

    \item \textbf{Efficiency:} Successful trajectories can likewise vary widely in directness: a stronger agent reaches the goal concisely, whereas a weaker one wastes steps on unnecessary exploration or ineffective actions, directly degrading user experience. Annotators determine a reference minimum step count $s^*$ for each task; given the actual step count $s$ taken by the agent, Efficiency is computed as
    \begin{equation}
        \mathrm{Efficiency} = \frac{s^*}{\max(s, s^*)}.
        \label{eq:eval_efficiency}
    \end{equation}
\end{itemize}

Completion is averaged over all evaluation tasks, while Efficiency is averaged only over successful trajectories.
In large-scale real-device evaluations, the actual step count $s$ may be smaller than the reference minimum $s^*$ due to alternative execution paths or changes in application interfaces and online content.
Using $\max(s,s^*)$ in the denominator prevents the Efficiency score from exceeding 1.

\subsection{Failure Analysis from User Tests}
\label{sec:eval_failure_analysis}

While benchmark scores quantitatively track performance gains and regressions across Harness, data, and post-training updates, inspecting actual execution trajectories, especially failed ones, provides direct insight into why the agent fails and where to focus next.
Annotators document the underlying causes of unsuccessful trajectories, focusing on five representative failure categories, as illustrated in the bottom panel of Figure~\ref{fig:internal_eval_benchmark}.
Any trajectory exhibiting one of the following failure behaviors is considered unsuccessful, even if all task objectives are achieved.
Concrete trajectory examples illustrating all five categories are provided in \href{https://github.com/MadeAgents/ColorGUI}{\textit{Annotation and Evaluation Trajectory Examples}}.

\begin{itemize}
    \item \textbf{Early Stop:} The agent terminates prematurely before satisfying all required task objectives, leaving the task incomplete.

\item \textbf{Late Stop:} The agent continues executing unnecessary actions after satisfying all task objectives. These redundant steps reduce execution efficiency and may lead to unintended page redirections.

    \item \textbf{Trapped Loop:} The agent repeatedly executes actions or cycles through recurring application states without making meaningful progress, taking two distinct forms:
    \begin{itemize}
        \item Simple repetition (\texttt{AAA} loop): The agent repeatedly outputs identical actions over consecutive steps, typically when an action fails to trigger the expected UI transition and the agent does not recognize the lack of progress.
    \item \emph{Windowed loop (\texttt{ABAB} / \texttt{ABCABC} loop):} The agent cycles through a fixed sequence of application pages or states, returning to an earlier screen and repeating the same interaction pattern. Compared with simple repetition, windowed loops are generally harder for the agent to escape.
    \end{itemize}

    \item \textbf{Incorrect Answer:} Distinct from execution errors, the agent completes the required interactions and satisfies all predefined milestones, yet returns an inaccurate or incomplete answer due to insufficient entity knowledge, model hallucinations, or misunderstanding of the user's request.

    \item \textbf{Missed User Interactions:} Because real users do not always provide exhaustive instructions, the agent must proactively request clarification when critical fine-grained requirements are ambiguous, and must ask for user preference when the choice among multiple qualified options depends on that preference. Failing to initiate such interactions leads to arbitrary choices and task failure.
\end{itemize}

This structured failure feedback directly guides subsequent iterations through targeted post-training data augmentation, Harness prompt and arbitration refinement, and decision-making improvements, establishing a continuous closed loop between real-world user testing and system development.

Reliable evaluation of real-world tasks remains challenging, as consistent human assessment requires trained annotators and existing automated evaluation methods are not yet sufficiently reliable.
Nevertheless, we release \href{https://github.com/MadeAgents/ColorGUI}{300 tasks} from our internal benchmark to allow the research community to explore real-world mobile GUI interactions and assess their own agents.

\section{Experiments}
\label{sec:experiments}

\subsection{Experimental Setup}
\label{sec:exp_setup}

Our experiments primarily focus on ColorGUI-27B, which adopts Qwen3.8-27B~\cite{qwen38} as its backbone and follows the post-training pipeline described in Section~\ref{sec:post_training}.
We first optimize the Operator directly from the backbone through offline RL using more than 150K decision-level training samples.
Starting from the resulting checkpoint, we then jointly optimize the Operator and Compressor through online RL using approximately 1.5K verifiable tasks across 27 real applications and 12 mock apps.
To transfer GUI capabilities to smaller models, we train ColorGUI-4B based on Qwen3.5-4B through SFT and decision-level offline RL, followed by on-policy distillation~\cite{opd} using a teacher obtained by merging multiple 27B checkpoints from earlier RL runs.
The internal benchmark is constructed separately from the offline and online RL training datasets.

For model-level comparisons, we evaluate ColorGUI and the comparison models on the 1,000-task internal benchmark described in Section~\ref{sec:internal_evaluation_Benchmark} using human assessment.
As the ColorGUI Harness described in Section~\ref{sec:framework} is tailored to Qwen-based models, we evaluate ColorGUI-27B, ColorGUI-4B, Qwen3.8-27B, and Qwen3.8-Max under the same Harness configuration.
For Qwen3.8-Max and the remaining baseline models, we also adopt a basic execution setup in which each model generates actions based on the task instruction, the current screenshot, and its CoT history.
Each Operator model is either deployed using vLLM~\cite{vllm} or accessed directly through its API.
%
% SOPs are used only in the knowledge evolution experiment in Section~\ref{sec:exp_knowledge_evolution} and are disabled in all other model-level evaluations.
SOPs are disabled in all model-level evaluations except the SOP-assisted settings in Sections \ref{sec:exp_knowledge_evolution} and \ref{sec:exp_mobileworld}.

The evaluation involves 11 annotators, each using a dedicated Android device to execute tasks.
Before each task, annotators restore the target applications to their expected initial states and subsequently assess the agent's execution according to the benchmark's evaluation criteria.
Each evaluation round requires approximately 13 hours per annotator.
\begin{table}[t]
    \centering
    \small
    \setlength{\tabcolsep}{4pt}
    \renewcommand{\arraystretch}{1.3}
    \resizebox{\linewidth}{!}{%
    \begin{tabular}{lcccccccc}
        \toprule
        & \multicolumn{3}{c}{Task Performance}
        & \multicolumn{5}{c}{Failure Analysis} \\
        \cmidrule(lr){2-4}
        \cmidrule(lr){5-9}
        Model
        & Success
        & Efficiency
        & Completion
        & Loop
        & Early Stop
        & Late Stop
        & Incorrect Answer
        & Missed User Interactions \\
        \midrule

        \multicolumn{9}{l}{Basic setup} \\

        Qwen3.8-Max
        & 33.30\% & \textbf{0.808} & 0.580
        & 39.0\% & 1.9\% & 5.8\%
        & \textbf{0.7\%} & 1.3\% \\

        Kimi-K3.1-Pro
               & 59.10\% & 0.662 & 0.834 & 8.6\% & 7.3\%& 10.8\% & 23.0\% & 1.5\% \\

        Seed-2.0-pro-260215
        & 66.90\% & 0.765 & 0.789
        & \textbf{0.3\%} & 3.9\% & \textbf{1.8\%}
        & 0.9\% & 1.2\% \\

        Seed-2.1-pro-260628
        & 73.50\% & 0.715 & 0.841
        & 10.9\% & 1.9\% & 7.9\%
        & 1.1\% & 3.4\% \\

        Seed-2.1-pro-260915
        & 69.70\% & 0.675 & 0.835
        & 5.9\% & \textbf{1.3\%} & 12.5\%
        & 1.3\% & 1.3\% \\

        \midrule

        \multicolumn{9}{l}{ColorGUI Harness} \\
        Qwen3.8-27B
        & 50.90\% & 0.759 & 0.695 & 38.1\% & 1.4\% & 4.5\% & 3.7\% & \textbf{0.8\%} \\
        
        Qwen3.8-Max
        & 69.40\% & 0.773 & 0.810
        & 2.3\% & 2.3\% & 3.6\%
        & 3.6\% & 2.0\% \\
        ColorGUI-4B
                & 60.80\% & 0.792 & 0.763 & 21.7\% & 2.0\% & 3.6\% & 7.1\% & 3.1\% \\
     
        ColorGUI-27B
        & \textbf{76.70\%} & 0.784 & \textbf{0.880}
        & 2.1\% & 2.1\% & 3.4\%
        & 10.7\% & 2.6\% \\

        \bottomrule
    \end{tabular}%
    }
    \caption{Human evaluation results on the internal benchmark.
    Bold indicates the best result in each column.
    Failure categories are reported as percentages of failed tasks.
    Efficiency and Completion are normalized scores.}
    \label{tab:exp_main}
\end{table}
\subsection{Main Results}
\label{sec:exp_main}

As shown in Table~\ref{tab:exp_main}, ColorGUI-27B achieves a success rate of 76.7\% on the internal evaluation benchmark, outperforming all evaluated baseline models.
Despite being built on a 27B backbone, it surpasses larger proprietary models in overall task success, highlighting the importance of domain-specific post-training and Harness design for mobile GUI agents.
Its Completion score of 0.880 further indicates strong progress toward user-requested objectives, while an Efficiency score of 0.784 reflects its ability to complete tasks with relatively concise interaction sequences.
ColorGUI-4B also achieves a success rate of 60.8\%, surpassing Qwen3.8-27B under the same Harness configuration despite its substantially smaller model size.
Together, these results demonstrate the competitiveness of ColorGUI in real-world mobile GUI tasks across different model scales.

\begin{table}[t]
    \centering
    \small
    \setlength{\tabcolsep}{4pt}
    \renewcommand{\arraystretch}{1.3}
    \resizebox{\linewidth}{!}{%
    \begin{tabular}{lcccccccccc}
        \toprule
        & \multicolumn{3}{c}{Task Performance}
        & \multicolumn{5}{c}{Failure Analysis}
        & \multicolumn{2}{c}{Success by Domain} \\
        \cmidrule(lr){2-4}
        \cmidrule(lr){5-9}
        \cmidrule(l){10-11}
        Model
        & Success
        & Efficiency
        & Completion
        & Loop
        & Early Stop
        & Late Stop
        & Incorrect Answer
        & Missed User Interactions
        & In-domain
        & Out-of-domain \\
        \midrule

        \multicolumn{11}{l}{Iteration 1} \\

        Offline RL
        & 70.10\% & 0.812 & 0.824
        & \textbf{3.7\%} & \textbf{2.7\%}
        & \textbf{1.7\%} & \textbf{4.0\%}
        & 7.4\% & 69.13\% & \textbf{70.66\%} \\

        + Online RL
        & \textbf{70.90\%} & \textbf{0.825} & \textbf{0.849}
        & 5.8\% & 3.4\% & 8.2\% & 6.2\%
        & \textbf{5.8\%} & \textbf{71.86\%} & 70.35\% \\

        \midrule

        \multicolumn{11}{l}{Iteration 2} \\

        Offline RL
        & 74.50\% & \textbf{0.802} & 0.842
        & 5.5\% & 2.4\%
        & \textbf{2.4\%} & \textbf{4.7\%}
        & 3.1\% & 73.22\% & \textbf{75.24\%} \\

        + Online RL
        & \textbf{76.70\%} & 0.784 & \textbf{0.880}
        & \textbf{2.1\%} & \textbf{2.1\%}
        & 3.4\% & 10.7\%
        & \textbf{2.6\%} & \textbf{81.15\%} & 74.13\% \\

        \bottomrule
    \end{tabular}%
    }
    \caption{Comparison of two online RL training iterations.
    Each iteration starts from its corresponding offline RL checkpoint.
    Bold indicates the better result within each iteration.
    Failure categories are reported as percentages of failed tasks.
    In-domain and Out-of-domain success rates are evaluated over 366 and 634 tasks, respectively.}
    \label{tab:exp_iterations}
\end{table}
\subsection{Online RL Analysis}
\label{sec:exp_online_rl}

As described in Section~\ref{sec:data_pipeline}, our data flywheel continuously expands and refines the training data, enabling iterative improvements to offline RL checkpoints.
To examine the effectiveness of online RL, we compare two training iterations in Table~\ref{tab:exp_iterations}, each initialized from an updated offline checkpoint.
A task is considered in-domain only if all applications required by the task are covered by online RL training, yielding 366 in-domain tasks and 634 OOD tasks.

In the first iteration, online RL improves in-domain success from 69.13\% to 71.86\%, while OOD success decreases slightly from 70.66\% to 70.35\%, resulting in an overall improvement from 70.10\% to 70.90\%.
However, the failure analysis reveals increased difficulties in termination and repetitive loops, particularly late stopping.

To address these issues, the second iteration builds on a stronger offline checkpoint, incorporates screenshots with action overlays into training, and introduces an external VLM teacher to improve visual understanding and progress tracking.
These changes lead to more substantial gains in in-domain success from 73.22\% to 81.15\%, improving overall success from 74.50\% to 76.70\% despite a decline in OOD success.
Although the number of tasks exhibiting repetitive action loops decreases from 14 to 5, the number of incorrect answers increases from 12 to 25, motivating a greater emphasis on answer accuracy in subsequent training iterations.

The substantial in-domain gains highlight the effectiveness of targeted interaction training, while the decline in OOD success motivates broader application coverage.
To this end, we can extend mock app coverage to construct verifiable training tasks in application domains where the agent still exhibits weaknesses.

\subsection{Knowledge Evolution}
\label{sec:exp_knowledge_evolution}

We evaluate failure-driven SOP refinement using trajectories collected during the evaluation of the offline RL checkpoint of ColorGUI-27B from the second training iteration shown in Table~\ref{tab:exp_iterations}.
To automate failure case collection, we use GPT-5.5 as
the ORM to identify 206 potentially unsuccessful tasks
from the 1,000-task internal benchmark.
For each selected task, we use DeepSeek-4.1-Pro~\cite{deepseek4_1}
to generate a candidate SOP following
Section~\ref{sec:framework-experience-generation}.
\par\noindent\begin{minipage}[t]{0.53\linewidth}\vspace{0pt}

We then re-execute these tasks with and without the
corresponding SOPs under the same experimental conditions, using human assessment for both settings.

All 206 tasks are classified as failures by the ORM, but automated judgments are not always accurate and long-horizon GUI task outcomes vary across runs. Aggregate success rates tend to be more stable across large task sets.\end{minipage}\hfill\begin{minipage}[t]{0.43\linewidth}\vspace{0pt}
\centering
\small
\setlength{\tabcolsep}{6pt}

\begin{tabular}{@{}lcc@{}}
\toprule
\textbf{Setting} & \textbf{Successes} & \textbf{Success Rate} \\
\midrule
Without SOP & 84 & 40.78\% \\
With SOP & 94 & 45.63\% \\
\midrule
\(\Delta\) & +10 & +4.85 pp \\
\bottomrule
\end{tabular}\captionsetup{hypcap=false}\captionof{table}{Effect of failure-driven SOP refinement on the 206 tasks classified as failures by the ORM.}
\label{tab:exp_knowledge_evolution}\end{minipage}

As shown in Table~\ref{tab:exp_knowledge_evolution}, adding
SOPs increases the success rate from 40.78\% to 45.63\%,
representing an improvement of 4.85 percentage points.
These results show that automated failure-driven knowledge evolution
can improve task execution on the selected tasks without
further model training.

\subsection{Evaluation on MobileWorld}
\label{sec:exp_mobileworld}

\noindent
\vspace{0pt}
To complement our internal evaluation, we evaluate ColorGUI on the 117 GUI-only tasks of MobileWorld~\cite{mobileworld} with a maximum of 50 steps per task.
These tasks cover single-app and cross-app workflows involving information retrieval and state-changing operations.
As shown in Table~\ref{tab:exp_mobileworld}, ColorGUI achieves a success rate of 86.32\%, outperforming the compared systems reported on the official leaderboard.

\noindent
\begin{minipage}[t]{0.48\linewidth}
\vspace{0pt}

We further evaluate failure-driven SOP refinement on MobileWorld following the procedure described in Section~\ref{sec:framework-experience-generation}.
We use Claude Opus 5.5 as the ORM to identify potentially unsuccessful executions and generate candidate SOPs based on the corresponding task intents and application knowledge. 
With SOP assistance, the success rate further increases from 86.32\% to 92.31\% without updating the underlying model parameters.\subsection{Runtime Performance}\label{sec:exp_runtime}
To evaluate the runtime performance of ColorGUI under concurrent requests, we conduct stress tests on $2\times\mathrm{H20}$ GPUs under varying concurrency levels. While dual-screenshot memory compression provides richer visual evidence for assessing action outcomes, it also introduces additional computational overhead. We examine whether asynchronous execution can mitigate this overhead by comparing three configurations: single-screenshot asynchronous, dual-screenshot synchronous, and dual-screenshot asynchronous memory compression. Step latency measures the agent's decision time, excluding device-side action execution and screenshot acquisition.

As shown in Table~\ref{tab:exp_runtime}, asynchronous dual-screenshot compression reduces mean step latency by 28.4\%-50.2\% compared with its synchronous counterpart across all evaluated concurrency levels. At eight concurrent users, asynchronous execution reduces the mean step latency of dual-screenshot compression from 9.58\,s to 4.77\,s, only 1.32\,s higher than that of asynchronous single-screenshot compression. These results show that asynchronous execution substantially reduces the latency overhead of dual-screenshot compression while retaining richer visual evidence for memory updates.

\end{minipage}\hfill\begin{minipage}[t]{0.49\linewidth}
\begingroup
\vspace{0pt}

    \centering
    % \small
    \setlength{\tabcolsep}{5pt}
    \renewcommand{\arraystretch}{1.15}
    \begin{tabular}{@{}lc@{}}
        \toprule
        Model / Agent & Success Rate \\
        \midrule
        ColorGUI & \textbf{86.32\%} \\
        Qwen-UI-Agent & 82.10\% \\
        seek-use & 77.78\% \\
        Kimi-K3 & 74.40\% \\
        Wuying-Mobile-27B & 73.50\% \\
        Micar-GUI-Agent (Sonnet) & 70.90\% \\
        GPT-5.6-Sol & 70.10\% \\
        MagicGUI-Agent & 66.70\% \\
        KnowAct-GUIClaw & 64.10\% \\
        Seed-2.0-Pro & 63.20\% \\
        \midrule
        ColorGUI + SOP & 92.31\% \\
        \bottomrule
    \end{tabular}
    \captionsetup{hypcap=false}\captionof{table}{Evaluation results on the GUI-only split of MobileWorld.
    Baseline results are obtained from the official leaderboard.
    The final row reports the result of failure-driven SOP refinement without further model training.}
    \label{tab:exp_mobileworld}
\endgroup
\par\medskip
\centering
\small
\setlength{\tabcolsep}{3pt}
\renewcommand{\arraystretch}{1.15}
\begin{tabular}{@{}cccc@{}}
\toprule
Concurrency & \shortstack{Single\\(Async.)} & \shortstack{Dual\\(Sync.)} & \shortstack{Dual\\(Async.)} \\
\midrule
1 & \textbf{1.83} & 4.56 & 2.39 \\
2 & \textbf{1.86} & 4.25 & 2.72 \\
4 & \textbf{2.10} & 4.96 & 3.55 \\
6 & \textbf{2.86} & 8.39 & 4.44 \\
8 & \textbf{3.45} & 9.58 & 4.77 \\
\bottomrule
\end{tabular}\captionsetup{hypcap=false,width=\linewidth}\captionof{table}{Mean step latency (s) under different concurrency levels
    on $2\times\mathrm{H20}$ GPUs. Single and Dual denote the
    number of screenshots processed by the Compressor.
    Async. allows the Operator to proceed without waiting for
    memory updates, while Sync. requires the Operator to wait.}
\label{tab:exp_runtime}

\end{minipage}

\par

\section{Related Work}
\label{sec:related_work}

\subsection{From General-Purpose GUI Agents to Mobile Agents}

The development of GUI agents increasingly shifts from task-specific control policies toward general-purpose models capable of interpreting diverse interfaces and executing user instructions.
Early efforts such as World of Bits~\cite{world_of_bits} explore learning web interaction through keyboard and mouse actions using imitation learning and RL.
With advances in LLMs and VLMs, GUI agents extend to diverse interaction environments, including web browsers, desktop computers, and mobile devices.
In browser environments, SeeAct~\cite{seeact} and WebVoyager~\cite{webvoyager} integrate pretrained models with interaction frameworks to navigate websites, while ColorBrowserAgent~\cite{colorbrowseragent} improves long-horizon web automation through adaptive knowledge evolution and progressive summarization.
For computer use, UFO~\cite{ufo} and Agent S2~\cite{agent_s2} explore structured agent frameworks for GUI task execution, while OpenCUA~\cite{opencua} provides open datasets, models, and training pipelines for computer-use agents.
Commercial systems such as Claude computer use~\cite{claude_computer_use} and OpenAI CUA~\cite{cua} demonstrate the potential of general-purpose models to directly interact with computer interfaces.

The framework-based approach also extends to mobile devices, where pretrained VLMs are coupled with planning and execution mechanisms to complete multi-step application workflows~\cite{appagent,mobile_agent}.
To improve execution reliability, MobileUse~\cite{mobileuse} introduces hierarchical reflection and proactive exploration to support error recovery and adaptation to unfamiliar application states.
Beyond individual task executions, agents can accumulate reusable procedural knowledge by distilling interaction tips and shortcuts from past experience~\cite{mobile_agent_e}, while IFRAgent~\cite{quick_on_the_uptake} extracts SOPs and user preferences from human demonstrations.

While these framework-level mechanisms improve task execution, their effectiveness depends on the underlying model's ability to understand interface states and generate appropriate actions.
Dedicated GUI grounding pretraining~\cite{seeclick} improves visual localization, while models such as UI-TARS~\cite{ui_tars} and GUI-Owl-1.5~\cite{gui_owl_1_5} acquire native GUI interaction capabilities through specialized data construction and model training.
At the intersection of model training and agent framework design, ColorAgent~\cite{coloragent} integrates step-wise RL and self-evolving training with a multi-agent framework for mobile task execution and user interaction.

\subsection{Interactive Learning and Real-Device Training}

Beyond individual action correctness, mobile GUI evaluation increasingly emphasizes long-horizon task execution, including progress tracking and error recovery.
AndroidWorld~\cite{android_world} and MobileWorld~\cite{mobileworld} assess these capabilities through executable application environments and outcome-based verification.
ColorBench~\cite{colorbench} adopts a graph-structured representation of application states and transitions to support multi-path execution and fine-grained evaluation.

The evaluation of long-horizon tasks also motivates training methods that optimize agent behavior over complete interaction trajectories.
DigiRL~\cite{digirl} explores offline-to-online RL in Android environments, while subsequent studies investigate adaptive task sampling, execution efficiency, and temporal credit assignment~\cite{mobilerl,mobilegui_rl,admire}.
Recent advances in multi-turn RL are supported by increasingly scalable rollout infrastructure~\cite{ui_tars_2}, with particular emphasis on real-device interaction in Qwen-UI-Agent~\cite{qwen_ui_agent}, Xiaomi-GUI-0~\cite{xiaomi_gui_0}, BlueLM-GUI~\cite{bluelm_gui}, and PhoneBuddy~\cite{phonebuddy} to reduce the gap between training and deployment.

\subsection{Controllable Environments for Mobile GUI Training}

While real-device interaction provides deployment-relevant experience, scaling RL directly in real-world applications remains challenging.
Application states often depend on remote services, making reliable reset and task verification difficult, while repeated exploration may introduce persistent side effects~\cite{phonebuddy,gui_genesis}.
These limitations motivate controllable environments that enable agents to explore diverse interaction trajectories under reproducible conditions with verifiable task outcomes.

Recent studies construct executable mock applications that preserve task-relevant interactions while exposing application states and reward signals for training.
GUI-GENESIS~\cite{gui_genesis} reconstructs applications as lightweight web environments with programmatic rewards, while PhoneWorld~\cite{phoneworld} constructs runnable Android mock apps from real-app interaction traces with reset mechanisms and automatic task verification.
MAI-Gym~\cite{mai_gym} integrates application and task synthesis with execution-based verification to support scalable RL training.
Recent empirical findings also show that the effectiveness of controllable environments depends on their reward, data, and feature coverage~\cite{mobilegym_lite}.

However, the controllability of mock environments comes with a potential gap between simulated and real-world interactions.
Simplified application logic and limited state coverage may prevent agents from encountering the full complexity of authentic applications, raising concerns about whether improvements learned in mock environments transfer to real-world tasks.
PhoneBuddy~\cite{phonebuddy} combines real-app and mock-app RL, while MAI-Gym~\cite{mai_gym} evaluates the transfer of policies trained in a mock application to its real-world counterpart on a physical device.
These efforts highlight the need to balance scalable, verifiable training with interaction fidelity and real-world generalization.
\section{Conclusion}
\label{sec:conclusion}

We present ColorGUI, a production-oriented mobile GUI agent built on the co-evolution of the model and Harness.
Rather than treating model training and agent development as independent processes, ColorGUI connects real-world execution, trajectory collection, post-training, and evaluation into a continuous improvement loop.
The Harness-aware data flywheel maintains alignment between training and deployment, while structured failure analysis provides actionable feedback for subsequent model and Harness updates.
Beyond model training, automated failure-driven knowledge evolution enables further improvements through reusable SOPs, and asynchronous memory compression mitigates execution latency under concurrent requests.

ColorGUI achieves success rates of 76.7\% on our 1,000-task internal benchmark and 86.32\% on the GUI-only split of MobileWorld without SOP assistance.
Decision-level offline RL optimizes the Operator on recorded interaction contexts, providing a strong foundation for subsequent online RL.
The substantial in-domain gains demonstrate the effectiveness of targeted interaction training, while the decline in OOD success highlights the need for broader application coverage.

The long-term challenge is to extend the agent's capabilities to a broader range of real-world scenarios and sustain them as applications evolve.
Supporting such continuous improvement requires a sustainable evaluation benchmark that reflects real-world user experience and enables fair and consistent comparisons across different agent systems without relying heavily on human assessment.
Two fundamental challenges remain: maintaining the comparability of evaluation results as applications evolve and preventing benchmark-specific Harness optimization from  inflating performance scores.

\newpage
\section*{Contributions}\phantomsection\label{sec:contributions}

\noindent
\begin{minipage}[t]{0.48\textwidth}\textbf{Core Contributors}\par\vspace{8pt}
\begin{itemize}
    \setlength{\itemsep}{6pt}
    \setlength{\itemindent}{-1.5em}
    \item Teng Wang
    \item Qiqiang Lin
    \item Hongjiang Chen
    \item Jinxiang Xia
    \item Jiamu Zhou
\end{itemize}

\vspace{2\baselineskip}\textbf{Corresponding Authors}\par\vspace{8pt}
\begin{itemize}
    \setlength{\itemsep}{6pt}
    \setlength{\itemindent}{-1.5em}
    \item Xingyu Lou
    \item Jun Wang
\end{itemize}
\end{minipage}\hfill
\begin{minipage}[t]{0.48\textwidth}\textbf{Contributors}\par\vspace{8pt}\relax
\begin{itemize}
    \setlength{\itemsep}{6pt}
    \setlength{\itemindent}{-1.5em}
    \item Xiaoyun Mo
    \item Junjie Wu
    \item Jiaye Wang
    \item Yingyun Cui
    \item Heyuan Huang
    \item Jihong Wang
    \item Xiangmou Qu
    \item Jiaxin Yin
    \item Mingzhi Wang
    \item Jiadeng Huang
    \item Yin Zhao
    \item Haoyu Zhang
    \item Weiwen Liu
    \item Zhuosheng Zhang
    \item Weinan Zhang
\end{itemize}
\end{minipage}

\clearpage
\bibliographystyle{unsrtnat}
\bibliography{custom}

\begin{thebibliography}{42}
\providecommand{\natexlab}[1]{#1}
\providecommand{\url}[1]{\texttt{#1}}
\expandafter\ifx\csname urlstyle\endcsname\relax
  \providecommand{\doi}[1]{doi: #1}\else
  \providecommand{\doi}{doi: \begingroup \urlstyle{rm}\Url}\fi

\bibitem[Cheng et~al.(2024)Cheng, Sun, Chu, Xu, Li, Zhang, and Wu]{seeclick}
Kanzhi Cheng, Qiushi Sun, Yougang Chu, Fangzhi Xu, Yantao Li, Jianbing Zhang, and Zhiyong Wu.
\newblock {SeeClick: Harnessing GUI Grounding for Advanced Visual GUI Agents}.
\newblock \emph{arXiv preprint arXiv:2401.10935v2}, 2024.
\newblock \doi{10.48550/arXiv.2401.10935}.
\newblock URL \url{https://arxiv.org/html/2401.10935v2}.

\bibitem[Qin et~al.(2025)Qin, Ye, Fang, Wang, Liang, Tian, Zhang, Li, Li, Huang, et~al.]{ui_tars}
Yujia Qin, Yining Ye, Junjie Fang, Haoming Wang, Shihao Liang, Shizuo Tian, Junda Zhang, Jiahao Li, Yunxin Li, Shijue Huang, et~al.
\newblock {UI-TARS}: Pioneering automated {GUI} interaction with native agents.
\newblock \emph{arXiv preprint arXiv:2501.12326}, 2025.
\newblock \doi{10.48550/arXiv.2501.12326}.
\newblock URL \url{https://arxiv.org/html/2501.12326v1}.

\bibitem[Rawles et~al.(2025)Rawles, Clinckemaillie, Chang, Waltz, Lau, Fair, Li, Bishop, Li, Campbell-Ajala, Toyama, Berry, Tyamagundlu, Lillicrap, and Riva]{android_world}
Chris Rawles, Sarah Clinckemaillie, Yifan Chang, Jonathan Waltz, Gabrielle Lau, Marybeth Fair, Alice Li, William Bishop, Wei Li, Folawiyo Campbell-Ajala, Daniel Toyama, Robert Berry, Divya Tyamagundlu, Timothy Lillicrap, and Oriana Riva.
\newblock {AndroidWorld}: A dynamic benchmarking environment for autonomous agents.
\newblock In \emph{International Conference on Learning Representations}, volume 2025, pages 406--441, 2025.
\newblock URL \url{https://proceedings.iclr.cc/paper_files/paper/2025/hash/01a83bc2f2732a58e6aa731e659e7101-Abstract-Conference.html}.

\bibitem[Kong et~al.(2026)Kong, Zhang, Yang, Gao, Liu, Tong, Cai, Zhou, Zhang, Chen, et~al.]{mobileworld}
Quyu Kong, Xu~Zhang, Zhenyu Yang, Nolan Gao, Chen Liu, Panrong Tong, Chenglin Cai, Hanzhang Zhou, Jianan Zhang, Liangyu Chen, et~al.
\newblock Mobileworld: Benchmarking autonomous mobile agents in agent-user interactive and mcp-augmented environments.
\newblock In \emph{Proceedings of the 64th Annual Meeting of the Association for Computational Linguistics (Volume 1: Long Papers)}, pages 6142--6167, 2026.

\bibitem[Qiu et~al.(2026)Qiu, Wang, Li, Li, Xu, Wang, Zhang, Men, Mao, Zhang, et~al.]{qwen38}
Zihan Qiu, Zekun Wang, Xiao Li, Yanpeng Li, Yang Xu, Yixuan Wang, Huaqing Zhang, Rui Men, Bochao Mao, Chengruidong Zhang, et~al.
\newblock On the design of qwen3. 8-next architecture: Evaluation, efficiency, and training stability.
\newblock \emph{arXiv preprint arXiv:2608.30320}, 2026.

\bibitem[Wang et~al.(2025{\natexlab{a}})Wang, Xu, Wang, Zhang, Yan, Zhang, Huang, and Ji]{mobile_agent_e}
Zhenhailong Wang, Haiyang Xu, Junyang Wang, Xi~Zhang, Ming Yan, Ji~Zhang, Fei Huang, and Heng Ji.
\newblock {Mobile-Agent-E: Self-Evolving Mobile Assistant for Complex Tasks}.
\newblock \emph{arXiv preprint arXiv:2501.11733v2}, 2025{\natexlab{a}}.
\newblock \doi{10.48550/arXiv.2501.11733}.
\newblock URL \url{https://arxiv.org/html/2501.11733v2}.

\bibitem[Agashe et~al.(2024)Agashe, Han, Gan, Yang, Li, and Wang]{agent_s}
Saaket Agashe, Jiuzhou Han, Shuyu Gan, Jiachen Yang, Ang Li, and Xin~Eric Wang.
\newblock {Agent S: An Open Agentic Framework that Uses Computers Like a Human}.
\newblock \emph{arXiv preprint arXiv:2410.08164v1}, 2024.
\newblock \doi{10.48550/arXiv.2410.08164}.
\newblock URL \url{https://arxiv.org/html/2410.08164v1}.

\bibitem[Wang et~al.(2024{\natexlab{a}})Wang, Mao, Fried, and Neubig]{agent_workflow_memory}
Zora~Zhiruo Wang, Jiayuan Mao, Daniel Fried, and Graham Neubig.
\newblock {Agent Workflow Memory}.
\newblock \emph{arXiv preprint arXiv:2409.07429v1}, 2024{\natexlab{a}}.
\newblock \doi{10.48550/arXiv.2409.07429}.
\newblock URL \url{https://arxiv.org/html/2409.07429v1}.

\bibitem[Bai et~al.(2025)Bai, Cai, Chen, Chen, Chen, Cheng, Deng, Ding, Gao, Ge, et~al.]{qwen3vl}
Shuai Bai, Yuxuan Cai, Ruizhe Chen, Keqin Chen, Xionghui Chen, Zesen Cheng, Lianghao Deng, Wei Ding, Chang Gao, Chunjiang Ge, et~al.
\newblock Qwen3-vl technical report.
\newblock \emph{arXiv preprint arXiv:2511.21631}, 2025.

\bibitem[Zheng et~al.(2025)Zheng, Liu, Li, Chen, Yu, Gao, Dang, Liu, Men, Yang, Zhou, and Lin]{zheng2025gspo}
Chujie Zheng, Shixuan Liu, Mingze Li, Xiong-Hui Chen, Bowen Yu, Chang Gao, Kai Dang, Yuqiong Liu, Rui Men, An~Yang, Jingren Zhou, and Junyang Lin.
\newblock Group sequence policy optimization.
\newblock \emph{arXiv preprint arXiv:2507.18071}, 2025.

\bibitem[Ye et~al.(2026)Ye, Han, Wang, Luo, Ding, Zhang, Shen, Zhang, Zhang, Xu, et~al.]{bluelm_gui}
Tong Ye, Kunyang Han, Guozhi Wang, Longqiang Luo, Zhifeng Ding, Yongxiang Zhang, Xiaolei Shen, Yuxuan Zhang, Zhuping Zhang, Tao Xu, et~al.
\newblock Bluelm-gui technical report: A real-device-centric flywheel for self-improving mobile gui agents.
\newblock \emph{arXiv preprint arXiv:2609.12394}, 2026.

\bibitem[Agarwal et~al.(2024)Agarwal, Vieillard, Zhou, Stanczyk, Ramos~Garea, Geist, and Bachem]{opd}
Rishabh Agarwal, Nino Vieillard, Yongchao Zhou, Piotr Stanczyk, Sabela Ramos~Garea, Matthieu Geist, and Olivier Bachem.
\newblock On-policy distillation of language models: Learning from self-generated mistakes.
\newblock In \emph{International Conference on Learning Representations}, volume 2024, pages 21246--21263, 2024.

\bibitem[Kwon et~al.(2023)Kwon, Li, Zhuang, Sheng, Zheng, Yu, Gonzalez, Zhang, and Stoica]{vllm}
Woosuk Kwon, Zhuohan Li, Siyuan Zhuang, Ying Sheng, Lianmin Zheng, Cody~Hao Yu, Joseph Gonzalez, Hao Zhang, and Ion Stoica.
\newblock Efficient memory management for large language model serving with pagedattention.
\newblock In \emph{Proceedings of the 29th symposium on operating systems principles}, pages 611--626, 2023.

\bibitem[Xu et~al.(2026{\natexlab{a}})Xu, Li, Lin, Xue, Xian, Xu, Wu, Zhang, Deng, Yu, et~al.]{deepseek4_1}
Anyi Xu, B~Li, Bangcai Lin, Bing Xue, BingCheng Xian, Bingzheng Xu, Bochao Wu, Bowei Zhang, Boyi Deng, CC~Yu, et~al.
\newblock Deepseek-v4. 1-flash: Pushing the limits of kv cache compression.
\newblock \emph{arXiv preprint arXiv:2609.19969}, 2026{\natexlab{a}}.

\bibitem[Shi et~al.(2017)Shi, Karpathy, Fan, Hernandez, and Liang]{world_of_bits}
Tianlin Shi, Andrej Karpathy, Linxi Fan, Jonathan Hernandez, and Percy Liang.
\newblock World of bits: An open-domain platform for web-based agents.
\newblock In \emph{International Conference on Machine Learning}, pages 3135--3144. PMLR, 2017.

\bibitem[Zheng et~al.(2024)Zheng, Gou, Kil, Sun, and Su]{seeact}
Boyuan Zheng, Boyu Gou, Jihyung Kil, Huan Sun, and Yu~Su.
\newblock Gpt-4v (ision) is a generalist web agent, if grounded.
\newblock \emph{arXiv preprint arXiv:2401.01614}, 2024.

\bibitem[He et~al.(2024)He, Yao, Ma, Yu, Dai, Zhang, Lan, and Yu]{webvoyager}
Hongliang He, Wenlin Yao, Kaixin Ma, Wenhao Yu, Yong Dai, Hongming Zhang, Zhenzhong Lan, and Dong Yu.
\newblock Webvoyager: Building an end-to-end web agent with large multimodal models.
\newblock In \emph{Proceedings of the 62nd Annual Meeting of the Association for Computational Linguistics (Volume 1: Long Papers)}, pages 6864--6890, 2024.

\bibitem[Wang et~al.(2026{\natexlab{a}})Wang, Zhou, Zhang, Wang, Liu, Zhang, Lou, Zhang, Deng, and Wang]{colorbrowseragent}
Jihong Wang, Jiamu Zhou, Weiming Zhang, Teng Wang, Weiwen Liu, Zhuosheng Zhang, Xingyu Lou, Weinan Zhang, Huarong Deng, and Jun Wang.
\newblock Colorbrowseragent: Complex long-horizon browser agent with adaptive knowledge evolution.
\newblock In \emph{Proceedings of the 64th Annual Meeting of the Association for Computational Linguistics (ACL 2026)}, pages 665--680, 2026{\natexlab{a}}.

\bibitem[Zhang et~al.(2025{\natexlab{a}})Zhang, Li, He, Zhang, Qiao, Qin, Ma, Kang, Lin, Rajmohan, et~al.]{ufo}
Chaoyun Zhang, Liqun Li, Shilin He, Xu~Zhang, Bo~Qiao, Si~Qin, Minghua Ma, Yu~Kang, Qingwei Lin, Saravan Rajmohan, et~al.
\newblock Ufo: A ui-focused agent for windows os interaction.
\newblock In \emph{Proceedings of the 2025 Conference of the Nations of the Americas Chapter of the Association for Computational Linguistics: Human Language Technologies (Volume 1: Long Papers)}, pages 597--622, 2025{\natexlab{a}}.

\bibitem[Agashe et~al.(2025)Agashe, Wong, Tu, Yang, Li, and Wang]{agent_s2}
Saaket Agashe, Kyle Wong, Vincent Tu, Jiachen Yang, Ang Li, and Xin~Eric Wang.
\newblock Agent s2: A compositional generalist-specialist framework for computer use agents.
\newblock \emph{arXiv preprint arXiv:2504.00906}, 2025.

\bibitem[Wang et~al.(2026{\natexlab{b}})Wang, Wang, Lu, Yang, Xie, Wang, Deng, Guo, Xu, Wu, et~al.]{opencua}
Xinyuan Wang, Bowen Wang, Dunjie Lu, Junlin Yang, Tianbao Xie, Junli Wang, Jiaqi Deng, Xiaole Guo, Yiheng Xu, Chen Wu, et~al.
\newblock Opencua: Open foundations for computer-use agents.
\newblock \emph{Advances in Neural Information Processing Systems}, 38:\penalty0 139756--139806, 2026{\natexlab{b}}.

\bibitem[{Anthropic}(2024)]{claude_computer_use}
{Anthropic}.
\newblock Developing a computer use model.
\newblock Anthropic Research, October 2024.
\newblock URL \url{https://www.anthropic.com/news/developing-computer-use}.

\bibitem[{OpenAI}(2025)]{cua}
{OpenAI}.
\newblock Computer-using agent.
\newblock OpenAI Research, January 2025.
\newblock URL \url{https://openai.com/index/computer-using-agent/}.

\bibitem[Zhang et~al.(2025{\natexlab{b}})Zhang, Yang, Liu, Li, Han, Chen, Huang, Fu, and Yu]{appagent}
Chi Zhang, Zhao Yang, Jiaxuan Liu, Yanda Li, Yucheng Han, Xin Chen, Zebiao Huang, Bin Fu, and Gang Yu.
\newblock Appagent: Multimodal agents as smartphone users.
\newblock In \emph{Proceedings of the 2025 CHI conference on human factors in computing systems}, pages 1--20, 2025{\natexlab{b}}.

\bibitem[Wang et~al.(2024{\natexlab{b}})Wang, Xu, Ye, Yan, Shen, Zhang, Huang, and Sang]{mobile_agent}
Junyang Wang, Haiyang Xu, Jiabo Ye, Ming Yan, Weizhou Shen, Ji~Zhang, Fei Huang, and Jitao Sang.
\newblock Mobile-agent: Autonomous multi-modal mobile device agent with visual perception.
\newblock \emph{arXiv preprint arXiv:2401.16158}, 2024{\natexlab{b}}.

\bibitem[Li et~al.(2026)Li, Qu, Zhou, Wen, Du, Lou, Peng, Wang, and Zhang]{mobileuse}
Ning Li, Xiangmou Qu, Jiamu Zhou, Muning Wen, Kounianhua Du, Xingyu Lou, Qiuying Peng, Jun Wang, and Weinan Zhang.
\newblock Mobileuse: A hierarchical reflection-driven gui agent for autonomous mobile operation.
\newblock \emph{Advances in Neural Information Processing Systems}, 38:\penalty0 40361--40388, 2026.

\bibitem[Wu et~al.(2025)Wu, Huang, Yang, Song, Lou, Liu, Zhang, Wang, and Zhang]{quick_on_the_uptake}
Zheng Wu, Heyuan Huang, Yanjia Yang, Yuanyi Song, Xingyu Lou, Weiwen Liu, Weinan Zhang, Jun Wang, and Zhuosheng Zhang.
\newblock Quick on the uptake: Eliciting implicit intents from human demonstrations for personalized mobile-use agents.
\newblock \emph{arXiv preprint arXiv:2508.08645}, 2025.

\bibitem[Xu et~al.(2026{\natexlab{b}})Xu, Zhang, Liu, Wang, Zhu, Zhou, Hu, Gao, Cao, Wang, et~al.]{gui_owl_1_5}
Haiyang Xu, Xi~Zhang, Haowei Liu, Junyang Wang, Zhaozai Zhu, Shengjie Zhou, Xuhao Hu, Feiyu Gao, Junjie Cao, Zihua Wang, et~al.
\newblock Mobile-agent-v3. 5: Multi-platform fundamental gui agents.
\newblock \emph{arXiv preprint arXiv:2602.16855}, 2026{\natexlab{b}}.

\bibitem[Li et~al.(2025)Li, Lin, Wu, Mo, Zhang, Zhao, Qu, Zhou, Wang, Zheng, et~al.]{coloragent}
Ning Li, Qiqiang Lin, Zheng Wu, Xiaoyun Mo, Weiming Zhang, Yin Zhao, Xiangmou Qu, Jiamu Zhou, Jun Wang, Congmin Zheng, et~al.
\newblock Coloragent: Building a robust, personalized, and interactive os agent.
\newblock \emph{arXiv preprint arXiv:2510.19386}, 2025.

\bibitem[Song et~al.(2026)Song, Huang, Lin, Zhao, Qu, Wang, Lou, Liu, Zhang, Wang, et~al.]{colorbench}
Yuanyi Song, Heyuan Huang, Qiqiang Lin, Yin Zhao, Xiangmou Qu, Jun Wang, Xingyu Lou, Weiwen Liu, Zhuosheng Zhang, Jun Wang, et~al.
\newblock Colorbench: Benchmarking mobile agents with graph-structured framework for complex long-horizon tasks.
\newblock In \emph{Proceedings of the ACM Web Conference 2026}, pages 7024--7035, 2026.

\bibitem[Bai et~al.(2024)Bai, Zhou, Cemri, Pan, Suhr, Levine, and Kumar]{digirl}
Hao Bai, Yifei Zhou, Mert Cemri, Jiayi Pan, Alane Suhr, Sergey Levine, and Aviral Kumar.
\newblock Digirl: Training in-the-wild device-control agents with autonomous reinforcement learning.
\newblock \emph{Advances in Neural Information Processing Systems}, 37:\penalty0 12461--12495, 2024.

\bibitem[Xu et~al.(2026{\natexlab{c}})Xu, Liu, Liu, Fu, Huang, Zhang, Jing, Zhang, Wang, Dong, et~al.]{mobilerl}
Yifan Xu, Xiao Liu, Xinghan Liu, Jiaqi Fu, Jiayu Huang, Hanchen Zhang, Bohao Jing, Shudan Zhang, Yuting Wang, Yuxiao Dong, et~al.
\newblock Mobilerl: Online agentic reinforcement learning for mobile gui agents.
\newblock In \emph{International Conference on Learning Representations}, volume 2026, pages 35282--35315, 2026{\natexlab{c}}.

\bibitem[Shi et~al.(2025)Shi, Yu, Li, Wang, Zhang, Liu, Mi, and Yu]{mobilegui_rl}
Yucheng Shi, Wenhao Yu, Zaitang Li, Yonglin Wang, Hongming Zhang, Ninghao Liu, Haitao Mi, and Dong Yu.
\newblock Mobilegui-rl: Advancing mobile gui agent through reinforcement learning in online environment.
\newblock \emph{arXiv preprint arXiv:2507.05720}, 2025.

\bibitem[Zheng et~al.(2026)Zheng, Mo, Ma, Lin, Zhao, Zhu, Lou, Wang, Wang, Liu, et~al.]{admire}
Congmin Zheng, Xiaoyun Mo, Xinbei Ma, Qiqiang Lin, Yin Zhao, Jiachen Zhu, Xingyu Lou, Jun Wang, Zhaoxiang Wang, Weiwen Liu, et~al.
\newblock Adaptive milestone reward for gui agents.
\newblock \emph{arXiv preprint arXiv:2602.11524}, 2026.

\bibitem[Wang et~al.(2025{\natexlab{b}})Wang, Zou, Song, Feng, Fang, Lu, Liu, Luo, Liang, Huang, et~al.]{ui_tars_2}
Haoming Wang, Haoyang Zou, Huatong Song, Jiazhan Feng, Junjie Fang, Junting Lu, Longxiang Liu, Qinyu Luo, Shihao Liang, Shijue Huang, et~al.
\newblock Ui-tars-2 technical report: Advancing gui agent with multi-turn reinforcement learning.
\newblock \emph{arXiv preprint arXiv:2509.02544}, 2025{\natexlab{b}}.

\bibitem[Zhou et~al.(2026)Zhou, Tong, Zhang, Kong, Cai, Xia, Zhang, Zhang, Li, Chen, et~al.]{qwen_ui_agent}
Hanzhang Zhou, Panrong Tong, Xu~Zhang, Quyu Kong, Chenglin Cai, Tianyu Xia, Gongjie Zhang, Jianan Zhang, Long Li, Long Chen, et~al.
\newblock Qwen-ui-agent technical report: Toward next-generation real-world centric foundation gui agents.
\newblock \emph{arXiv preprint arXiv:2607.28227}, 2026.

\bibitem[Cao et~al.(2026{\natexlab{a}})Cao, Duan, Fu, Gao, Lian, Liu, Liu, Qu, Wu, Yu, et~al.]{xiaomi_gui_0}
Wanxia Cao, Chengzhen Duan, Pei Fu, Pengzhi Gao, Niu Lian, Fazhan Liu, Hui Liu, Heng Qu, Qinzhuo Wu, Zhehao Yu, et~al.
\newblock Xiaomi-gui-0 technical report.
\newblock \emph{arXiv preprint arXiv:2606.31410}, 2026{\natexlab{a}}.

\bibitem[Tang et~al.(2026{\natexlab{a}})Tang, Lai, Lyu, Wang, Bai, Li, Guo, Shen, Liu, Li, et~al.]{phonebuddy}
Zhengyang Tang, Xin Lai, Pengyuan Lyu, Xinyuan Wang, Tianyi Bai, Chenxin Li, Yiduo Guo, Huawen Shen, Yuxuan Liu, Junyi Li, et~al.
\newblock Phonebuddy: Training open models for agentic phone use.
\newblock \emph{arXiv e-prints}, pages arXiv--2606, 2026{\natexlab{a}}.

\bibitem[Cao et~al.(2026{\natexlab{b}})Cao, Ran, Wu, Guo, Chen, Li, Cao, Zhi, Yu, Li, et~al.]{gui_genesis}
Yuan Cao, Dezhi Ran, Mengzhou Wu, Yuzhe Guo, Xin Chen, Ang Li, Gang Cao, Gong Zhi, Hao Yu, Linyi Li, et~al.
\newblock Gui-genesis: Automated synthesis of efficient environments with verifiable rewards for gui agent post-training.
\newblock \emph{arXiv preprint arXiv:2602.14093}, 2026{\natexlab{b}}.

\bibitem[Tang et~al.(2026{\natexlab{b}})Tang, Liu, Lai, Li, Lyu, Guo, Fang, Ding, Zhang, Wang, et~al.]{phoneworld}
Zhengyang Tang, Yuxuan Liu, Xin Lai, Junyi Li, Pengyuan Lyu, Yiduo Guo, Zhengyao Fang, Yang Ding, Yi~Zhang, Weinong Wang, et~al.
\newblock Phoneworld: Scaling phone-use agent environments.
\newblock \emph{arXiv preprint arXiv:2605.29486}, 2026{\natexlab{b}}.

\bibitem[Tong et~al.(2026)Tong, Kong, Li, Xia, Zhou, Wang, Cai, Li, Chen, Zhang, et~al.]{mai_gym}
Panrong Tong, Quyu Kong, Pengxiang Li, Tianyu Xia, Hanzhang Zhou, Lei Wang, Chenglin Cai, Long Li, Long Chen, Jianan Zhang, et~al.
\newblock Mai-gym: An open all-in-one platform for gui agent evaluation and rl training across mobile and computer environments.
\newblock \emph{arXiv preprint arXiv:2610.20939}, 2026.

\bibitem[Wang et~al.(2026{\natexlab{c}})Wang, Wang, Lou, Guo, Wang, Liu, Zhang, and Lin]{mobilegym_lite}
Jingxing Wang, Teng Wang, Xingyu Lou, Zihan Guo, Jun Wang, Weiwen Liu, Weinan Zhang, and Jianghao Lin.
\newblock How complete must an environment be to train a capable gui agent?
\newblock \emph{arXiv preprint arXiv:2611.23946}, 2026{\natexlab{c}}.

\end{thebibliography}

% ----------------------------------------
% Appendix
% ----------------------------------------
\addtocontents{toc}{\protect\setcounter{tocdepth}{1}}

\appendix
\onecolumn
% ==============================================================================
% APPENDIX A: Infrastructure and Simulation Specifications
% ==============================================================================

\section{Infrastructure and Simulation Details}
\label{sec:simulation_appendix}

This appendix provides additional technical details supporting Section~\ref{sec:infrastructure}, including a comparison of mobile GUI interaction environments, mock app state isolation and local probing, grounded task synthesis and verification, and unified multi-backend execution for online RL.
We also provide representative trajectory comparisons between real applications and their reconstructed mock apps.

\subsection{Comparison of Mobile GUI Interaction Environments}
\label{sec:appendix_paradigms}

Table~\ref{tab:paradigm_comparison} compares four types of mobile GUI interaction environments for GUI agent training and evaluation.
ColorGUI combines trace-grounded mock apps with real applications, enabling online RL to benefit from reproducible state resets and programmatic outcome verification while preserving authentic real-world interactions.

\begin{table}[t]
\centering
\small
\setlength{\tabcolsep}{4pt}
\renewcommand{\arraystretch}{1.10}
\begin{tabularx}{\linewidth}{@{}
>{\RaggedRight\arraybackslash}p{0.21\linewidth}
>{\RaggedRight\arraybackslash}p{0.13\linewidth}
>{\RaggedRight\arraybackslash}p{0.18\linewidth}
>{\RaggedRight\arraybackslash}p{0.16\linewidth}
>{\RaggedRight\arraybackslash}X
@{}}
\toprule
\textbf{Paradigm}
& \textbf{Behavior Source}
& \textbf{State Access \& Reset}
& \textbf{Verification}
& \textbf{Implication for Online RL} \\
\midrule

PRD-driven APKs
& Specs and static screens
& Partial state; app restart in seconds
& Hand-written task scripts
& High engineering cost for each added task. \\
\addlinespace[4pt]

Static page graphs
& Page snapshots
& Routing only; fast pointer reset
& Path or node matching
& Cannot represent dynamic input, filtering, or persistent state. \\
\addlinespace[4pt]

\textbf{Commercial apps}
& Real apps on devices
& Unobservable backend; slow and fragile reset
& Visual evaluation or semantic answer matching
& Authentic interactions, but limited state controllability and verification. \\
\addlinespace[4pt]

\textbf{Trace-grounded mock apps}
& Recorded human traces
& Decoupled persistent state; reproducible reset
& Programmatic state checks and semantic answer matching
& Reproducible execution and automated outcome verification. \\
\bottomrule
\end{tabularx}
\caption{Comparison of representative mobile GUI interaction environments for GUI agent training and evaluation. Bold indicates the environment types used by ColorGUI.}
\label{tab:paradigm_comparison}
\end{table}

\subsection{Mock App State Isolation, Reset, and Probing}
\label{sec:appendix_sas_bfs}

\paragraph{Runtime state and episode-guarded reset.}
Each mock app maintains persistent application data and navigation state.
To ensure independent and repeatable rollouts, each synchronous reset restores a deep copy of the scenario's baseline data, clears browser storage and session caches, and resets the navigation stack and viewport focus to the initial screen.
However, delayed operations triggered before the reset may still modify the restored application state.
To prevent such interference, each mock app maintains an episode counter that increments at every reset, allowing delayed operations to update the application state only within their originating episode.

\paragraph{Incremental construction and regression checks.}
Rather than reconstructing a separate mock app for each recorded human interaction trajectory, we incrementally extend the existing application.
To reuse existing components, a TypeScript AST analyzer matches the recorded views with the existing component tree and identifies the deepest shared parent component.
The existing components are reused, and only the UI controls and interaction logic required by the new trajectory are added or extended.
Although different trajectories may share the same UI components, their task-specific data, such as products, posts, and contacts, are stored under distinct IDs in a shared catalog to prevent data overwriting.
Since modifications to shared components may affect previously supported workflows, we use reverse-dependency analysis to identify affected workflows and replay their reference trajectories to check for regressions before merging the changes.

\paragraph{Bounded local probing.}
Since recorded human interaction trajectories cover only a subset of available UI controls, the reconstructed mock apps may contain defects in interactions outside the recorded paths.
To detect such defects, we use component ASTs to identify available UI controls at each step of a recorded trajectory and perform single-step probes on controls not exercised by the recorded action.
After each probe, we reset the mock app and replay the recorded trajectory prefix to restore the same application state before testing another control.
Detected defects are classified into six categories for targeted repair: unresponsive controls, views without an exit, missing data for related entities, inconsistencies between application state and UI, runtime crashes, and layout defects.

\subsection{Task Screening and Verification Rules}
\label{sec:appendix_task_funnel}

\paragraph{Persistent state comparison and candidate task generation.}
To construct tasks grounded in actual application behavior, we compare persistent application data before and after an exploration trajectory in an isolated mock app.
To focus on meaningful changes in persistent application data, we exclude temporary UI information, such as the current page, navigation history, pop-up windows, and temporary on-screen messages, along with other predefined data fields that are not considered for task generation.
Based on the observed state changes, we generate a natural-language task instruction and a corresponding verifier that checks whether the required application data equals or contains the expected values.
Each candidate task also includes its functional category, initial state constraints, and positive and negative reference trajectories for subsequent validation.

\phantomsection\label{sec:tri_state_verification}
\paragraph{Rule filtering, deduplication, and tri-state validation.}
We first examine the generated verification rules to exclude those that rely on temporary UI information rather than persistent application data.
To reduce repetitive tasks, we ignore entity-specific identifiers in the verification rules so that tasks such as collecting different products share the same verification structure, while tasks involving different application functions remain distinguishable.
We then compute fingerprints from the normalized data fields and their comparison operators to identify structurally equivalent tasks.
The remaining candidates undergo tri-state validation on the corresponding version of the mock app:
\begin{equation}
\mathcal{V}(s_0)=0,\qquad
\mathcal{V}(\tau^+(s_0))=1,\qquad
\mathcal{V}(\tau^-(s_0))=0.
\label{eq:tri_state_verification}
\end{equation}
To avoid trivial negative cases, we additionally require the negative reference trajectory to produce observable UI feedback.

\paragraph{Human review and task release.}
Candidates that pass tri-state validation undergo human review to ensure that the generated instructions reflect natural user requests and that the negative reference trajectories involve meaningful UI interactions.
Reviewers also check whether the verifier correctly determines task success based on persistent application data.
Only candidates that pass these checks are released with their corresponding application versions.
At initialization, the policy receives only the task instruction and initial screen, while the verification rules remain private to the evaluation harness.

\subsection{Unified Multi-Backend Execution and Outcome Verification}
\label{sec:appendix_platform_rl}

\paragraph{Unified multi-backend interface.}
The three backends share a unified interface for screenshot retrieval and action execution but differ in their underlying runtime implementations.
In the \textbf{headless browser backend}, mock apps run in isolated browser sessions with in-memory state resets, and UI updates are synchronized after each action to ensure that subsequent screenshots reflect the resulting application state.
Both the \textbf{mock app Android APK backend} and the \textbf{real-app Android device backend} use the Server and World described in Section~\ref{sec:infra_execution} to execute tasks on Android devices, with the former running mock apps packaged as offline APKs and the latter running real applications.

\paragraph{Outcome verification for online RL.}
For QA tasks, the evaluation harness determines task success through semantic matching between the agent's answer and a reference answer, which is predefined for static QA and obtained from the current application state for dynamic QA.
For execution tasks in mock apps, the verifier checks whether the requested operations are performed and whether the resulting persistent application data satisfy the task requirements.
For each trajectory $i$, the verifier returns a binary outcome $z_i \in \{0,1\}$, which is used to compute the return defined in Eq.~\eqref{eq:return}.
\subsection{Representative Real and Mock App Task Comparisons}
\label{sec:app-case-correspondence}We present three representative cases from Weather, Calendar, and Photos to illustrate the visual and interaction fidelity of our trace-grounded mock apps.
Each case compares the recorded human interaction trajectory in the real application with the corresponding execution in the reconstructed mock app, with the real-app screenshots shown above the mock app screenshots.

\begin{figure}[!htbp]
  \centering
  \begin{colorguitracebox}{下周我要带团队去成都出差顺便搞个团建, 帮我查下那边下周每天的温度和空气质量, 看看哪天去周边爬山最合适, 还有紫外线强不强, 需不需要提醒大家带防晒霜?}
    {\small The paired Weather screens follow the steps used to inspect the conditions for the hike.\par}
  \end{colorguitracebox}
  \smallskip
  \includegraphics[width=.91\linewidth,height=.66\textheight,keepaspectratio]{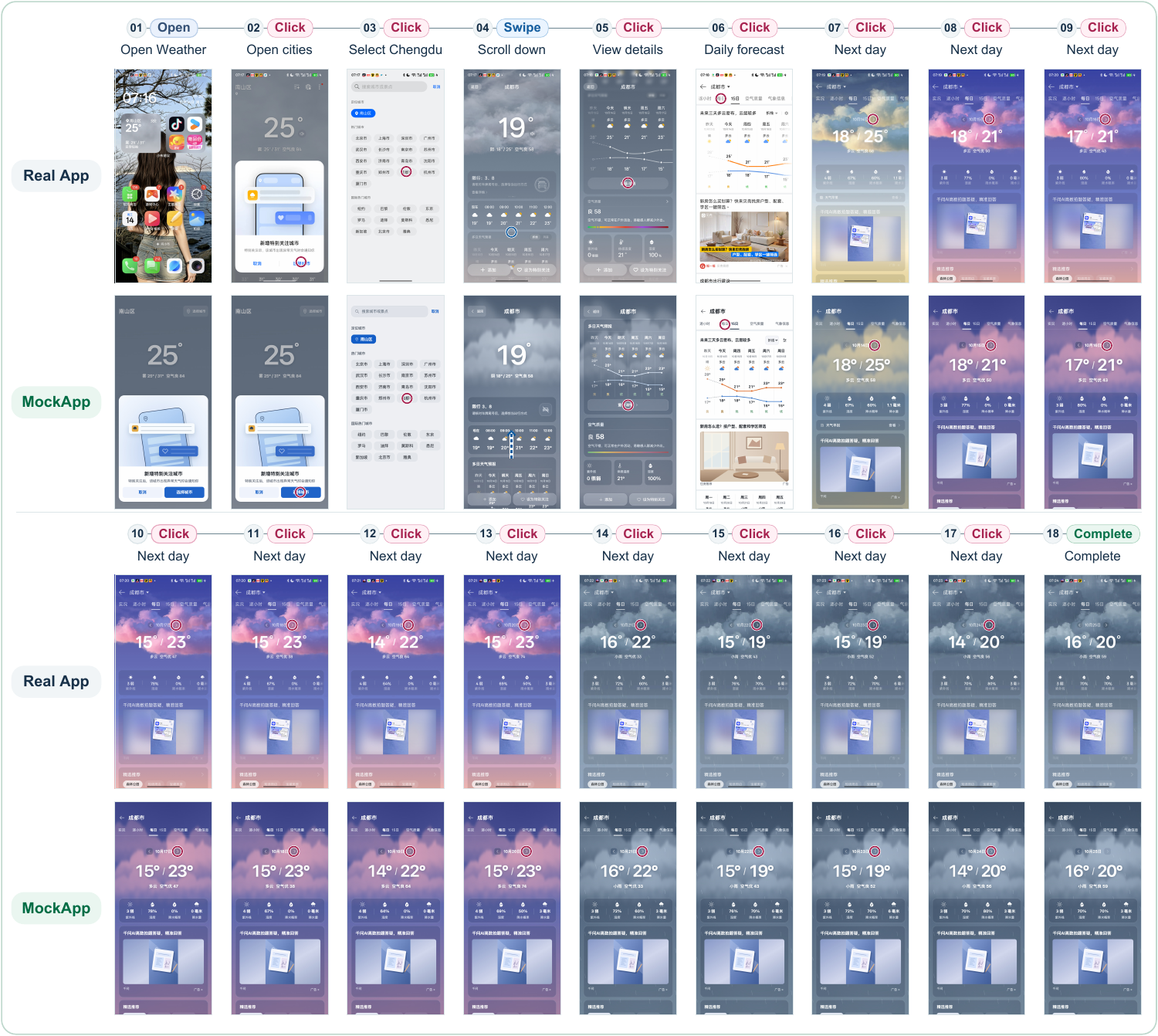}
\caption{Step-by-step comparison of the real app (top) and the reconstructed mock app (bottom) for the Weather task, covering steps 1--18.}
  \label{fig:case-coloros-weather}
\end{figure}

\begin{figure}[!htbp]
  \centering
  \begin{colorguitracebox}{帮我新建一个下周一的日历日程，标题为``预订去杭州的机票'', 地点必须设置为``萧山机场'', 必须添加``提前10分钟''和``提前1小时''两个提醒, 切记不要设为全天.}
    {\small The paired Calendar screens illustrate event creation and reminder selection.\par}
  \end{colorguitracebox}
  \smallskip
  \includegraphics[width=.91\linewidth,height=.64\textheight,keepaspectratio]{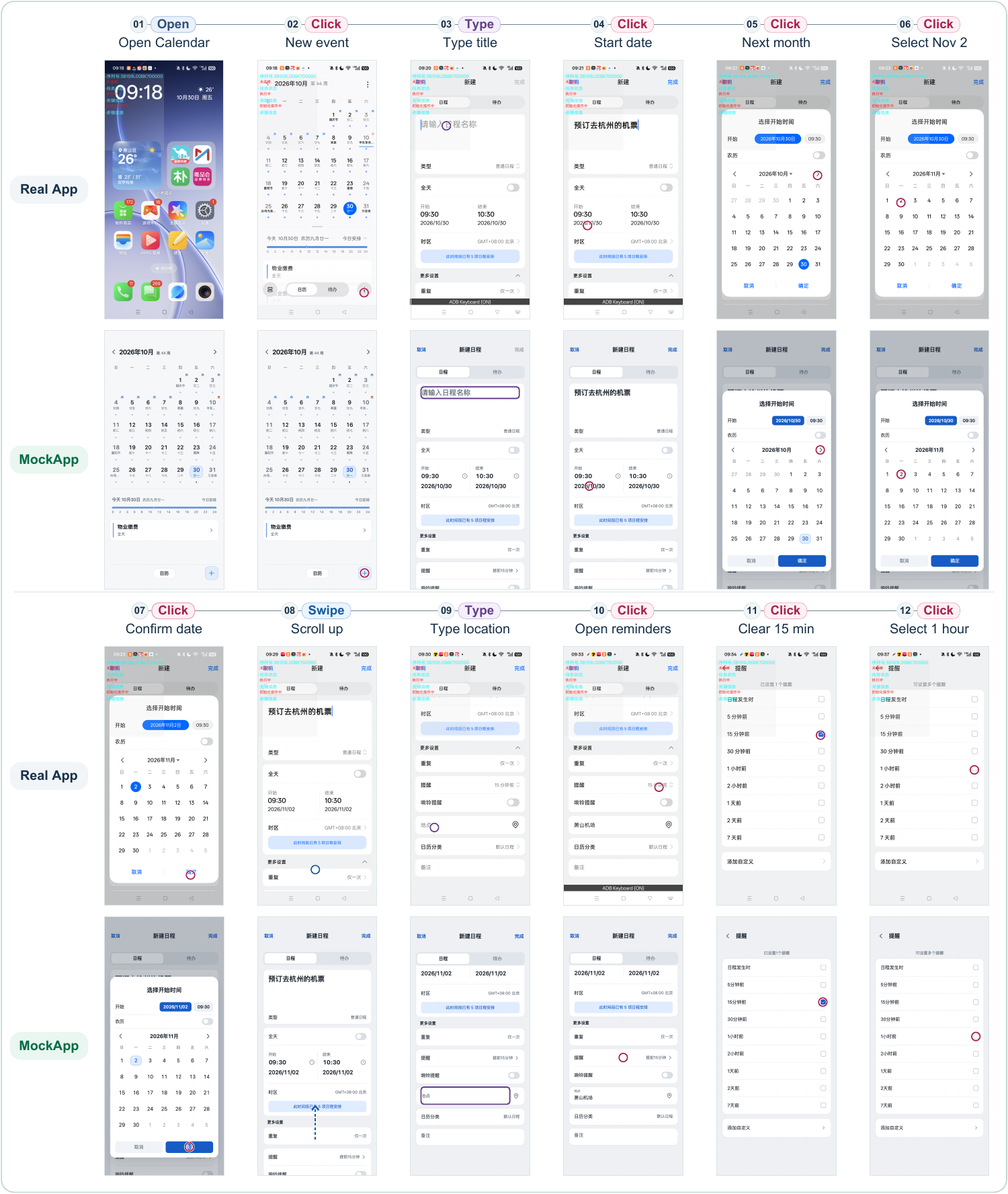}
\caption{Step-by-step comparison of the real app (top) and the reconstructed mock app (bottom) for the Calendar task, covering steps 1--12.}
  \label{fig:case-coloros-calendar}
\end{figure}

\begin{figure}[!htbp]
  \centering
  \includegraphics[width=.91\linewidth,height=.75\textheight,keepaspectratio]{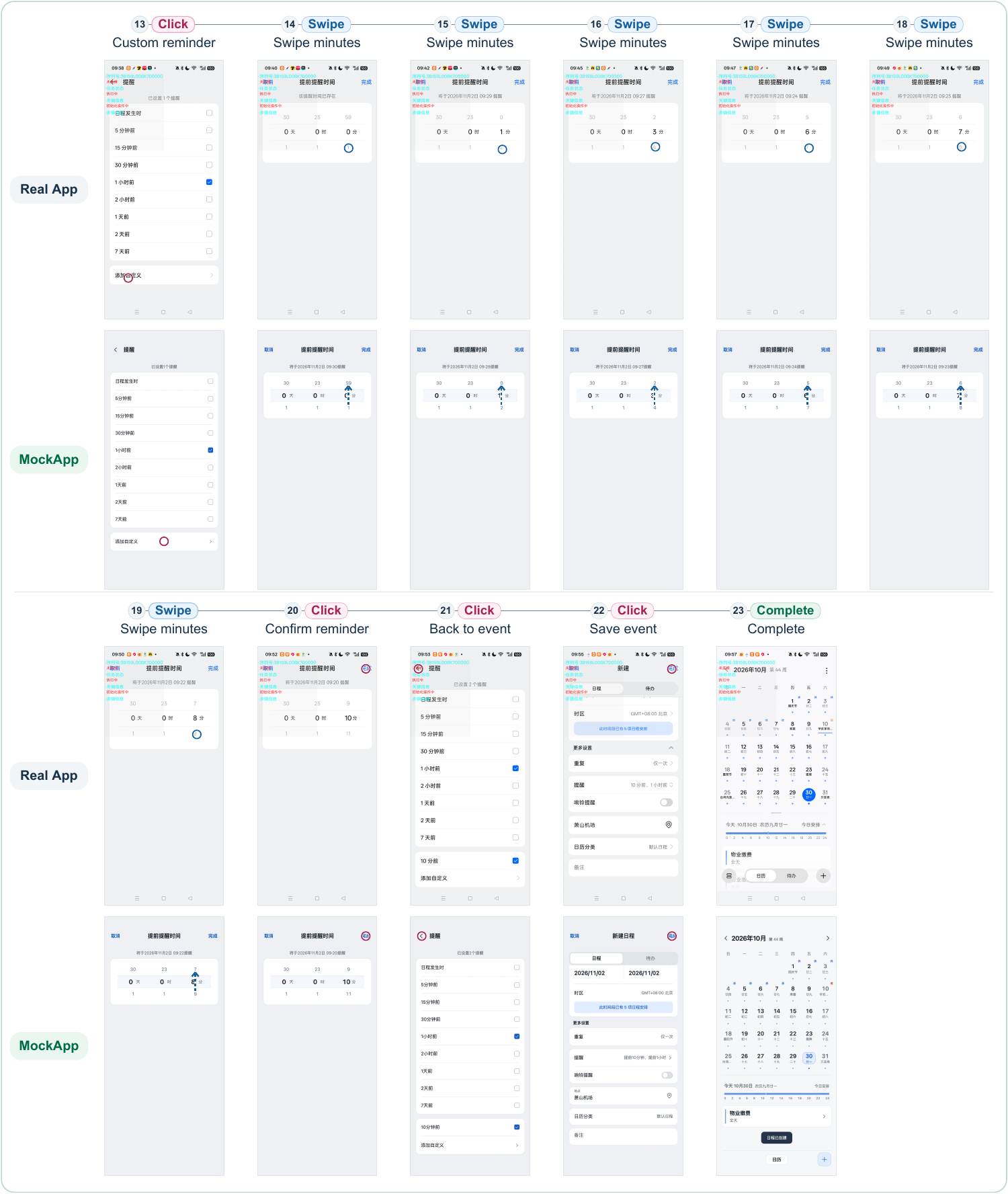}
  \caption{Calendar: paired steps 13--23, continuing the recorded and reconstructed progressions in chronological order.}
  \label{fig:case-coloros-calendar-continued}
\end{figure}

\begin{figure}[!htbp]
  \centering
  \begin{colorguitracebox}{马上要交年会回顾素材了, 帮我在相册里建个叫年会精选的相册, 把相册前5张图片移进去, 顺便把第三张设置成这个相册的封面.}
    {\small The paired Photos screens illustrate album creation, content relocation, and album cover selection.\par}
  \end{colorguitracebox}
  \smallskip
  \includegraphics[width=.91\linewidth,height=.66\textheight,keepaspectratio]{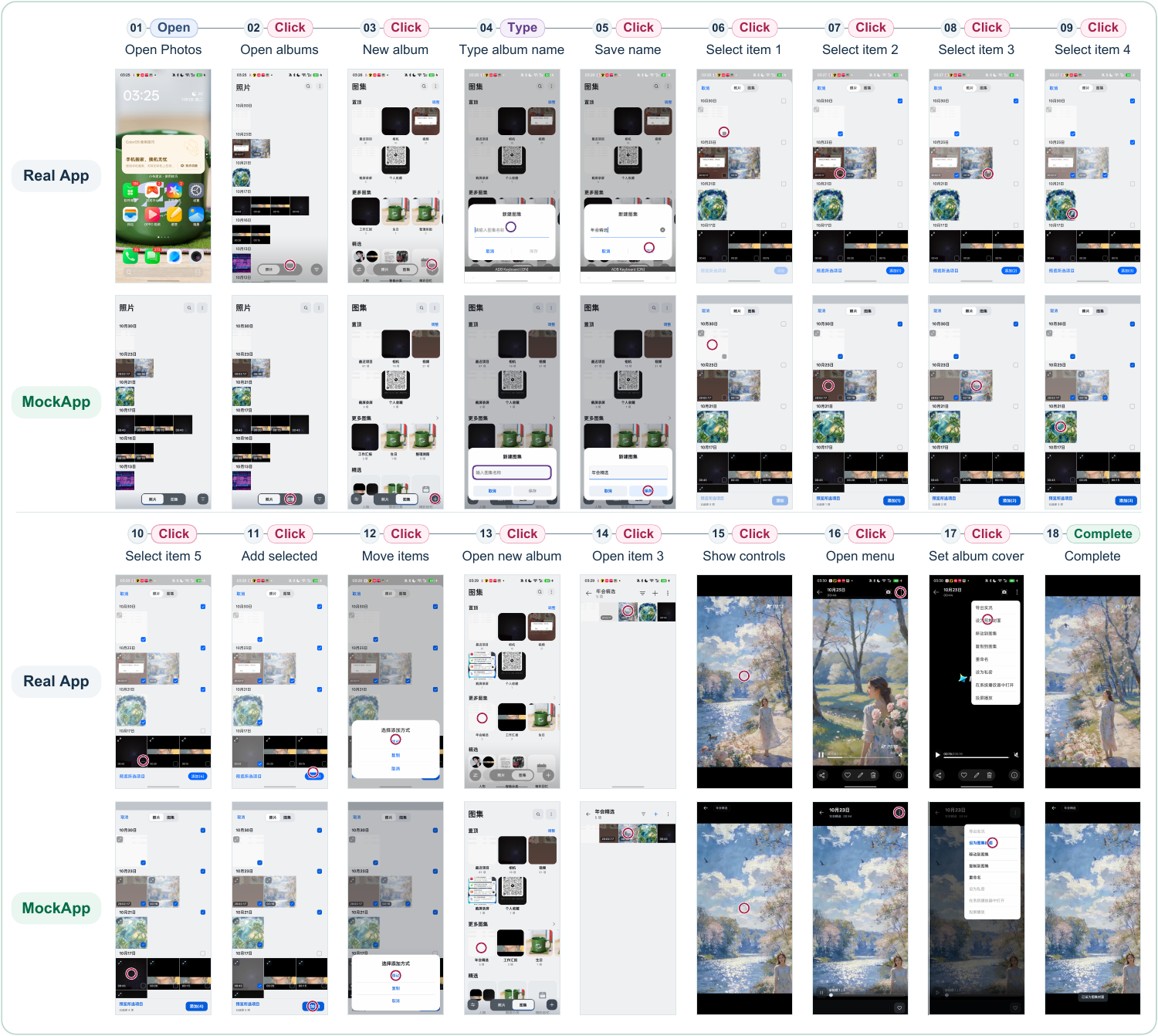}
\caption{Step-by-step comparison of the real app (top) and the reconstructed mock app (bottom) for the Photos task, covering steps 1--18.}
  \label{fig:case-coloros-photos}
\end{figure}

\clearpage

% !TeX root = ../main.tex
\section{Agent Framework and Knowledge Evolution Details}
\label{sec:framework-appendix}

This appendix provides additional details on the Operator action space, the Compressor memory format, and the construction and use of application knowledge described in Section~\ref{sec:framework}.

\subsection{Operator Action Space}
\label{sec:framework-operator-action-space}

Table~\ref{tab:framework-operator-action-space} lists the available actions, their arguments, and their functions.
For actions that specify screen coordinates, the Harness maps the coordinates to the current screenshot dimensions before execution.

\begin{table}[!htb]
\centering
\small
\setlength{\tabcolsep}{4pt}
\renewcommand{\arraystretch}{1.15}

\begin{tabularx}{\linewidth}{@{}>{\RaggedRight\arraybackslash}p{0.19\linewidth}>{\RaggedRight\arraybackslash}p{0.29\linewidth}>{\RaggedRight\arraybackslash}X@{}}
\toprule
\textbf{Action} & \textbf{Arguments} & \textbf{Function} \\
\midrule
\texttt{click} & \texttt{coordinate} \(=[u,v]\) & Click the specified screen point. \\
\texttt{double\_click} & \texttt{coordinate} \(=[u,v]\) & Double-click the specified point for operations such as zooming or selection. \\
\texttt{long\_press} & \texttt{coordinate} \(=[u,v]\) & Long-press the specified point. \\
\texttt{type} & \texttt{coordinate}, \texttt{text} & Activate the input field at the coordinate and enter the supplied text. \\
\texttt{swipe} & \texttt{coordinate}, \texttt{coordinate2} & Swipe from the start coordinate to the end coordinate. \\
\texttt{open} & \texttt{text} (application name) & Open the specified application directly. \\
\texttt{system\_button} & \texttt{button}; \texttt{Back}, \texttt{Home}, \texttt{Menu}, or \texttt{Enter} & Invoke a system control, such as returning to the previous page or opening the Home or Menu interface. \\
\texttt{wait} & \texttt{duration} (optional; default \(1\,\mathrm{s}\)) & Wait for the specified duration during page loading, a response, or a countdown instead of repeating an action. \\
\texttt{screenshot} & None & Execute a user-requested device screenshot and save it to the album; this is distinct from protocol-driven observation capture. \\
\midrule
\texttt{answer} & \texttt{text} & Return a user-facing response to the request. \\
\texttt{terminate} & \texttt{status} \(\in\{\texttt{success},\texttt{failure}\}\) & End the execution loop with the specified termination status. \\
\texttt{call\_user} & \texttt{text} & Ask the user for a choice or supplementary information required to continue the task. \\
\texttt{take\_over} & \texttt{text} (handoff instruction) & Suspend autonomous execution and request manual user takeover. \\
\bottomrule\end{tabularx}\caption{Operator action space used by ColorGUI.}
\label{tab:framework-operator-action-space}
\end{table}

The \texttt{take\_over} action can be proposed by the Operator or triggered independently by the parallel visual classifier.
If the classifier detects that manual user intervention is required, the Harness sets the final action to \texttt{take\_over}, regardless of the Operator's proposed action.
In contrast, \texttt{call\_user} requests additional information or clarification without requiring the user to take control of the device.

\subsection{Compressor Memory Format}
\label{sec:framework-compressor-memory-format}

In the deployment Harness, the Compressor generates a plain-text memory summary using the following format:

\begin{quote}
\noindent\texttt{[Task Status]}\\
\textbullet\ Record up to three concise facts needed for subsequent decisions, including confirmed task progress, relevant constraints, and verified application states.
Record action outcomes as facts only when supported by the available screenshots or explicit tool results.
If the latest action is necessary for task completion but its outcome remains unknown, write \texttt{Outcome Pending Verification}.
Write \texttt{None} if there is no relevant information to retain.\\[4pt]
\noindent\texttt{[Deviation Reminder]}\\
\textbullet\ If the Operator is clearly working toward the wrong goal, remind it of the relevant user requirement.
Include at most one reminder and omit this section if no deviation is confirmed.
\end{quote}

\subsection{Application Function Tree Construction and Weibo Example}
\label{sec:framework-function-tree-example}

\begin{figure}[t]
\centering
\includegraphics[width=\textwidth]{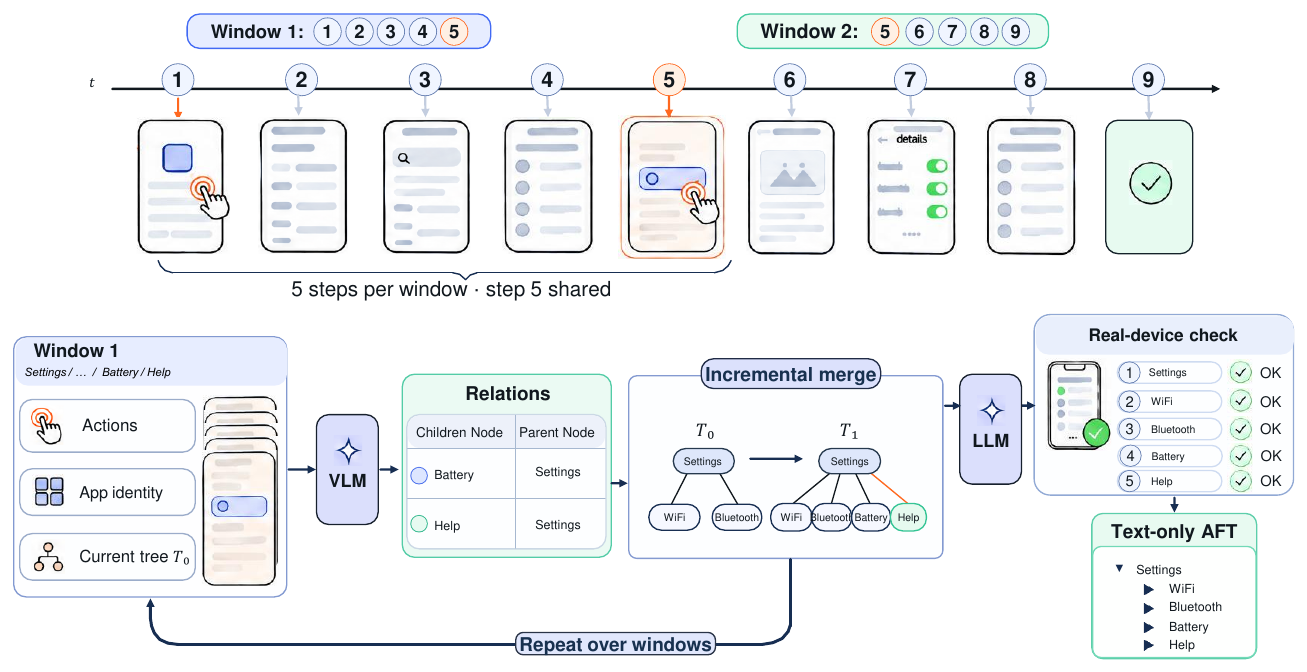}
\caption{Semi-automated AFT construction.
Top: human interaction trajectories are divided into five-step windows with one-step overlap.
Bottom: a VLM extracts feature nodes and hierarchical relationships from each window to update the existing AFT, which is then used to process the next window.
After all windows are processed, duplicate feature names are merged and the navigation paths are verified on real devices to produce the final text-only AFT.}
\label{fig:function-tree-construction}
\end{figure}

As illustrated in Figure~\ref{fig:function-tree-construction}, human annotators first record interaction trajectories covering key application screens, navigation paths, and feature entry points.
We divide each trajectory into five-step windows with one-step overlap and process them sequentially.
For each window, a VLM uses the recorded screenshots, actions, application identity, and the current AFT to identify feature nodes and their hierarchical relationships.
The extracted nodes and relationships are incorporated into the AFT, and the updated tree is used to process the next window, repeating this process until all windows have been processed.

After all trajectories have been processed, an LLM refines the AFT by removing instance-specific information such as product names, merging duplicate nodes, and completing missing feature descriptions.
Human annotators then verify the AFT on real devices to ensure that the retained functions are stable and their navigation paths are executable and useful for SOP generation.
Through this process, we construct text-only AFTs for 143 applications, comprising a total of 64,132 feature nodes.

Table~\ref{tab:framework-weibo-function-tree} shows three representative branches of the Weibo AFT: rankings, local content, and channel navigation.
Each node contains a feature name and description, with an \texttt{operable} attribute indicating whether the feature supports user interaction or only displays information.
The feature names and descriptions are translated from Chinese into English.
\begin{table}[t]
\centering
\small
\setlength{\tabcolsep}{5pt}
\renewcommand{\arraystretch}{1.10}

\begin{tabularx}{\linewidth}{@{}
>{\RaggedRight\arraybackslash}p{0.29\linewidth}
>{\RaggedRight\arraybackslash}X
>{\RaggedRight\arraybackslash}p{0.22\linewidth}
@{}}
\toprule
\textbf{Function node} & \textbf{Description} & \textbf{Node type} \\
\midrule
\textbf{Weibo} & Main AFT of the Weibo app & Operable function \\
\hspace*{1em}Home & Browse feeds, including recommendations, followed accounts, and trending topics & Operable function \\
\hspace*{2em}Recommendations & View recommended content & Operable function \\
\hspace*{3em}Rankings & View ranking lists across categories & Operable function \\
\hspace*{4em}24-Hour Ranking & View content trending over the past 24 hours & Operable function \\
\hspace*{4em}Weekly Ranking & View this week's trending content & Operable function \\
\hspace*{4em}\(\cdots\) & Other ranking nodes omitted & -- \\
\hspace*{3em}Local & View local recommendations & Operable function \\
\hspace*{4em}Nearby & View nearby location-based recommendations & Operable function \\
\hspace*{4em}\(\cdots\) & Other local-content nodes omitted & -- \\
\hspace*{3em}Channel Navigation & View and manage channels & Operable function \\
\hspace*{4em}My Channels & View my channels & Non-operable display area \\
\hspace*{4em}\(\cdots\) & Other channel-navigation nodes omitted & -- \\
\hspace*{3em}\(\cdots\) & Other recommendation channels omitted & -- \\
\hspace*{2em}\(\cdots\) & Other home-screen nodes omitted & -- \\
\hspace*{1em}\(\cdots\) & Other top-level branches omitted & -- \\
\bottomrule
\end{tabularx}
\caption{An excerpt of the Weibo AFT. Indentation denotes hierarchy, and \(\cdots\) denotes omitted branches.}
\label{tab:framework-weibo-function-tree}
\end{table}

\subsection{A MetaSkill for Weibo Membership-Price Queries}
\label{sec:framework-metaskill-weibo-case}

MetaSkills are constructed by human annotators who explore real applications and summarize reusable interaction techniques that are not explicitly captured by AFTs.
The following example illustrates how a MetaSkill provides guidance for checking prices across different Weibo membership packages and billing modes.

\begin{quote}
\textbf{Title:} How to Check Prices for Different Membership Packages and Billing Modes\\
\textbf{Trigger keywords:} Membership, VIP, SVIP, VVIP\\[4pt]
On the ``Me'' page, open the membership center and select ``Join Membership.'' Locate the VIP, SVIP, and VVIP sections and switch to the corresponding membership tab to inspect package prices, including monthly, auto-renewing monthly, and auto-renewing annual plans. If the target package or billing mode is not visible, swipe left or right across the billing-mode cards to reveal additional options.
\end{quote}

\subsection{SOP Generation and Execution for a Weibo Annual-Price Query}
\label{sec:framework-sop-weibo-case}

We use a Weibo membership-price query to illustrate how a user request is standardized and how the retrieved application knowledge supports SOP generation and task execution.

\begin{quote}
\textbf{User query:} I want to buy a membership. Go to the membership area on Weibo's ``Me'' page and check the auto-renewing annual prices for VIP, SVIP, and VVIP.\\[4pt]
\textbf{Standardized intent:} Check the auto-renewing annual subscription prices for VIP, SVIP, and VVIP in the membership area accessible from Weibo's ``Me'' page.
\end{quote}

Based on the standardized intent, the system retrieves relevant AFT and MetaSkill content to generate the following candidate SOP.
The AFT provides information on application functions and navigation paths, while the MetaSkill in Appendix~\ref{sec:framework-metaskill-weibo-case} provides guidance on switching membership tabs and swiping across price cards.
The \href{https://github.com/MadeAgents/ColorGUI}{prompts} used for intent standardization and SOP generation are publicly available.
The generated candidate SOP is presented below, consisting of subtasks, ordered steps, and execution tips.

\begin{quote}
\noindent\textbf{Subtasks}
\begin{enumerate}[leftmargin=1.5em,nosep]
\item Open Weibo and navigate to the ``Me'' page. Click the membership-exclusive or membership-information area to enter the membership center.
\item From the membership center, open the ``Join Membership'' page and locate the VIP, SVIP, and VVIP sections.
\item Select VIP, SVIP, and VVIP in turn, swiping through the price cards to inspect their auto-renewing annual prices.
\end{enumerate}

\noindent\textbf{Ordered steps}
\begin{enumerate}[leftmargin=1.5em,nosep]
\item Open Weibo and navigate to the ``Me'' page.
\item Below the profile picture or personal information, click the membership-exclusive or membership-information area to enter the membership center.
\item Select ``Join Membership'' to open the membership prices and packages page.
\item Locate the VIP, SVIP, and VVIP sections or their corresponding membership tabs.
\item Switch to the VIP tab. Swipe left or right across the price cards to find the auto-renewing annual plan and inspect its price.
\item Switch to the SVIP tab. Swipe left or right across the price cards to find the auto-renewing annual plan and inspect its price.
\item Switch to the VVIP tab. Swipe left or right across the price cards to find the auto-renewing annual plan and inspect its price.
\end{enumerate}

\noindent\textbf{Execution tips}
\begin{itemize}[leftmargin=1.5em,nosep]
\item The membership entry is located in the membership-exclusive or membership-information area below the profile picture or personal information on the ``Me'' page.
\item An auto-renewing annual plan differs from a fixed 12-month package; verify the billing-mode label before reading the price.
\item If the auto-renewing annual card is not immediately visible, swipe left or right across the billing-mode cards to reveal additional options.
\end{itemize}
\end{quote}

\begin{figure}[t]
\centering
\includegraphics[width=\textwidth]{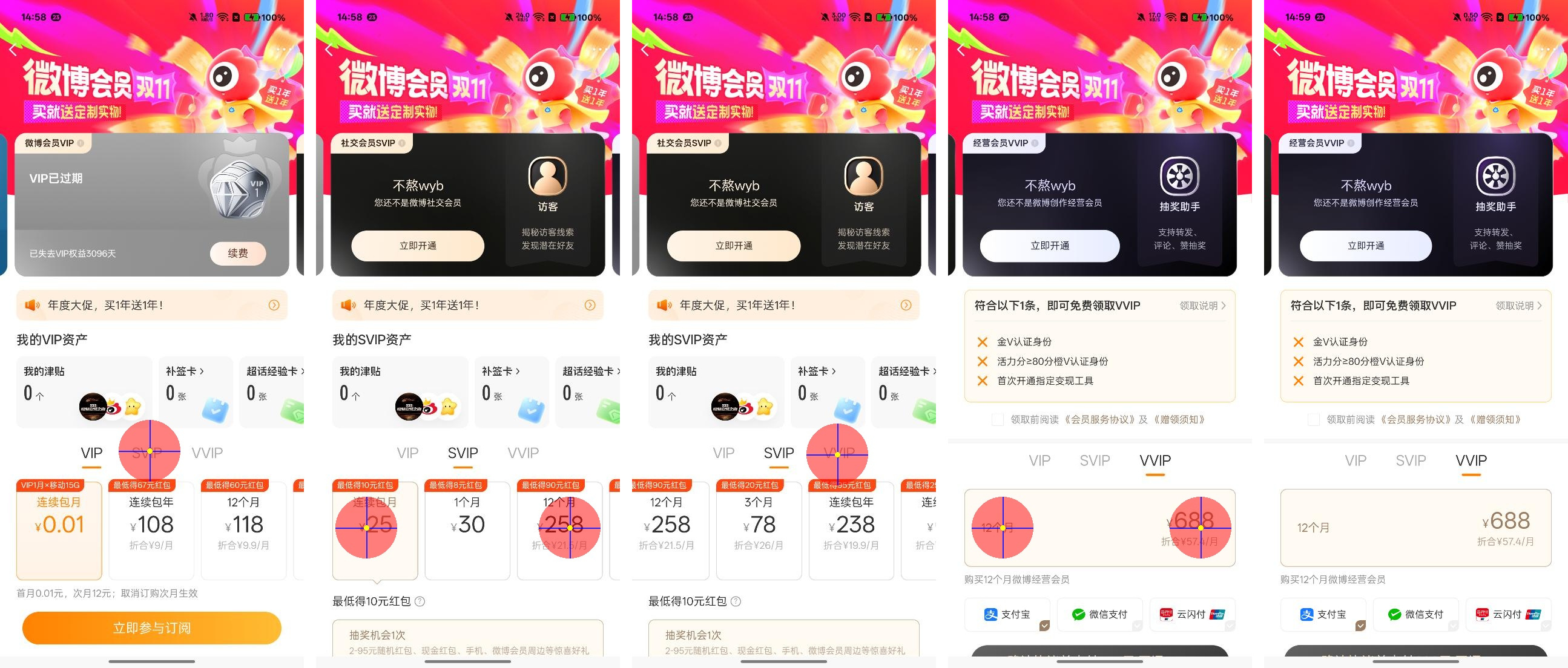}
\caption{SOP-guided execution of the Weibo membership-price query.
The agent identifies auto-renewing annual plans for VIP and SVIP, but finds only a non-renewing 12-month plan for VVIP.}
\label{fig:framework-sop-weibo-execution}
\end{figure}

Figure~\ref{fig:framework-sop-weibo-execution} illustrates the execution guided by the generated SOP.
The agent switches among the membership tabs and swipes through the price cards, identifying auto-renewing annual prices of CNY~108 for VIP and CNY~238 for SVIP.
The displayed VVIP price of CNY~688 corresponds to a fixed 12-month package, leaving its auto-renewing annual price unconfirmed.

% !TeX root = ../main.tex

% \section{Examples of Annotations}
% \label{sec:Post-training Data Construction}

% \label{sec:annotation-examples}

% The accompanying \textit{Annotation and Evaluation Trajectory Examples}, under \textit{Examples of Annotations}, presents unreachable and nearly reachable tasks, reference trajectories, and human-annotated cases with their observations.

% !TeX root = ../main.tex
% \section{Examples of test trajectories}
% \label{sec:Internal Evaluation Benchmark}
% \label{sec:test-trajectory-examples}

% The accompanying \textit{Annotation and Evaluation Trajectory Examples}, under \textit{Examples of Test Trajectories}, illustrates early and late stopping, an action loop, missing user interaction, and an incomplete answer.
% \input{sections/084_prompts} % Compiled separately via prompts.tex
\end{document}